\documentclass{article}

\usepackage[main, final]{neurips_2026}
\usepackage[noend]{algorithmic}
\usepackage{amsmath}
\usepackage{amsthm}
\usepackage{tikz}
\usetikzlibrary{arrows.meta, positioning, calc, patterns, decorations.pathreplacing, shapes.geometric}
\usepackage{pgfplots}  \pgfplotsset{compat=1.18}
\newtheorem{theorem}{Theorem}
\newtheorem{lemma}{Lemma}
\newtheorem{proposition}{Proposition}
\newtheorem{corollary}{Corollary}
\counterwithin{lemma}{theorem}
\newcommand{\TL}{\mathrm{TL}}
\newcommand{\fl}{\mathrm{fl}}
\usepackage{algorithm}
\usepackage{pgfplots}
\pgfplotsset{compat=1.18}
\usepackage{booktabs}
\usepackage{subcaption}

\usepackage[utf8]{inputenc} % allow utf-8 input
\usepackage[T1]{fontenc}    % use 8-bit T1 fonts
\usepackage{hyperref}       % hyperlinks
\usepackage{url}            % simple URL typesetting
\usepackage{booktabs}       % professional-quality tables
\usepackage{amsfonts}       % blackboard math symbols
\usepackage{nicefrac}       % compact symbols for 1/2, etc.
\usepackage{microtype}      % microtypography
\usepackage{xcolor}         % colors

\title{It Cancels: $O(r^2)$ Cholesky Updates for Whitened Operators}

\author{%
  Anupama Sridhar%\thanks{Use footnote for providing further information about author (webpage, alternative address)---\emph{not} for acknowledging funding agencies.}
  \\
  Department of Computer Science\\
  Stanford University\\
  \texttt{anusridh@stanford.edu} \\
  \And
  Jack Shi \\
  Department of Computer Science\\
  Stanford University\\
  \texttt{jackshi@stanford.edu} \\
  \And
  Ravi Deshpande \\
  Department of Computer Science\\
  Stanford University\\
  \texttt{ravid@stanford.edu} \\
  \And
  Jack Li \\
  Department of Computer Science\\
  Stanford University\\
  \texttt{jkli@stanford.edu} \\
  \AND
  Michael P. Snyder \\
  Department of Genetics\\
  Stanford University\\
  \texttt{mpsnyder@stanford.edu} \\
  \And
  Alexander Rosenberg Johansen \\
  Department of Computer Science\\
  Stanford University\\
  \texttt{arjo@stanford.edu} \\
}

\begin{document}

\maketitle

\begin{abstract}
Many sequential Bayesian methods maintain a whitened operator $A_w = L^{-1}ML^{-\top}$, where $L$ is the Cholesky factor of an $r \times r$ kernel, precision, or curvature matrix.
When the underlying matrix changes by a rank-$1$ perturbation, existing techniques propagate only one-sided quantities $L^{-1}B$; refreshing the sandwiched operator $A_w$ requires a full $O(r^3)$ re-factorization that dominates iteration cost, consuming up to 91\% of per-step time in natural gradient methods.
We show that this cost is unnecessary.
Once $A_w$ is formed, intermediate factors of $L$ cancel exactly from both sides of the augmented Givens rotations, and the updated $(L^+)^{-1}M^+(L^+)^{-\top}$ can be recovered in $O(r^2)$ time by applying the rotations double-sidedly to a zero-padded matrix, followed by a rank-$1$ correction.
We provide a self-contained derivation, stability bounds, and implementations in C++, CUDA/Triton, and MLX/Metal, with an AMD Triton port.
On streaming sparse GP regression, online Bayesian optimization on protein fitness landscapes, and natural gradient preconditioning, the method matches full re-factorization in accuracy with up to $5.4\times$ speedups.
At $r = 1024$, training time drops from 1075s to 198s, so larger curvature charts, and their lower test MSE, fit the same time budget.
On an NVIDIA B200, asymmetric updates from The Well reach a $113.4\times$ speedup over fresh re-whitening at $r=65{,}536$, including both methods' metric and operator edits. \footnote{Code and reproduction available:{https://github.com/anusridh97/CholeskykernelC-}}
\end{abstract}

\section{Introduction}
\label{sec:intro}

Whitened operators $A_w = L^{-1}ML^{-\top}$, where $L$ is the Cholesky factor of an $r \times r$ matrix, are central to sparse variational GPs \citep{hensman2015scalable}, natural gradient methods \citep{salimbeni2018natural, adam2021dual}, and low-rank curvature approximations. In sequential settings, such as streaming GPs and online Bayesian optimization \citep{bui2017streaming, maddox2021conditioning}, the underlying matrix changes by rank-1 perturbations at each step. Classical Givens rotations update $L$ cheaply \citep{gill1974methods}, and one-sided whitened quantities $L^{-1}B$ can be dragged along at $O(rp)$ cost \citep{seeger2004low}. However, the double-sided operator $L^{-1}ML^{-\top}$ that actually arises in whitened variational inference has no analogous propagation method.

We show that augmented Givens rotations applied double-sidedly to a zero-padded operator produce the updated $(L^+)^{-1}M^+(L^+)^{-\top}$ directly in $O(r^2)$ time. The identity is algebraically exact: intermediate factors of $L$ cancel from left and right. We implement the update in C++ and device kernels\footnote{Code:https://github.com/anusridh97/CholeskykernelC-} and embed it in a transported-subspace natural gradient method maintaining a low-rank curvature chart $F \approx \lambda I + UCU^\top$ incrementally. Across streaming sparse GP regression, online BO on the GB1 protein landscape \citep{wu2016adaptation}, and neural network preconditioning, our method matches full $O(r^3)$ re-factorization in accuracy while achieving $1.1\times$ to $5.4\times$ speedups that grow with $r$; at large $r$, the lower test MSE comes from the larger chart this affords.

\section{Related Work}
\label{sec:related}
\textbf{{Cholesky factor updates.}}
Rank-1 Cholesky updates via Givens rotations were established by
\citet{gill1974methods} and codified in LINPACK \citep{dongarra1979linpack};
\citet{goldfarb1976factorized} introduced orthogonal factored updates for
quasi-Newton methods, and \citet{seeger2004low} brought these to machine
learning with the one-sided drag-along for $L^{-1}B$. Extensions cover rank-2
updates \citep{bartels1989cholesky}, hyperbolic downdate stability
\citep{bojanczyk1987note}, and integer-preserving updates
\citep{escobedo2024exact}. All are one-sided, as they track a vector or a state \citep{haykin2008adaptive,ljung1987theory,sayed1994state,kaminski1971discrete,bierman2006factorization},
so classical signal processing never needed the double-sided form. 
 
\textbf{{Sparse variational GPs.}}
Inducing-point methods stem from \citet{quinonero2005unifying} and
\citet{titsias2009variational}, with stochastic VI from
\citet{hensman2013gaussian} and non-conjugate extensions from
\citet{hensman2015scalable}. The whitened form
\citep{murray2010slice,hensman2015scalable} is default in GPflow
\citep{matthews2017gpflow} and GPyTorch \citep{gardner2018gpytorch}, and recent
variants span decoupled \citep{shi2020sparse}, inter-domain
\citep{hensman2018variational,cunningham2023actually}, deep
\citep{salimbeni2017doubly}, and collapsed \citep{titsias2025new}
formulations. 
 
\textbf{{Natural gradient methods.}}
Natural gradients \citep{amari1998natural} for variational GPs were developed
by \citet{hensman2012fast} and \citet{salimbeni2018natural}, connected to
mirror descent by \citet{khan2017conjugate}, given a dual parameterization by
\citet{adam2021dual}, an analytic Cholesky form by \citet{tan2024analytic}, and
manifold-aware precision updates by \citet{magris2024manifold}. 
 
\textbf{{Streaming and online sparse GPs.}}
Starting from \citet{csato2002sparse}, streaming methods include
\citet{bui2017streaming}, incremental variational regression
\citep{cheng2016incremental}, online conditioning
\citep{maddox2021conditioning}, and derivative-enhanced streaming
\citep{chen2025streaming}; in each, $K_{uu}$ is modified incrementally and
re-whitening is the bottleneck.
 
\textbf{{Beyond GP inference.}}
The same sandwich arises wherever a streaming operator estimate is normalized
by a streaming metric: subspace and Koopman identification, where a metric and
a lagged cross-moment both take rank-1 arrivals under exponential or windowed
forgetting \citep{overschee1996subspace,schmid2010dynamic,%
hemati2014dynamic,zhang2019online}; adaptive MPC
\citep{tanaskovic2014adaptive,lorenzen2019robust} and adaptive Kalman
filtering \citep{mehra1970identification,odelson2006new}, which re-solve or
re-whiten such estimates at every step; and KFAC
\citep{martens2015optimizing,george2018fast} and Shampoo
\citep{gupta2018shampoo,vyas2025soap}, which precondition with two-sided
factors refreshed on a fixed period rather than tracked.
 
\textbf{{Inverse-free approaches.}}
\citet{vanderWilk2022inversefree} derived inversion-free bounds, and
R-SVGP~\citep{cortinovis2026inversefree} makes them practical via
matmul-only Newton--Schulz iterations for $\widehat{K}^{-1}$ at
$O((B+H)r^2+t^\ast r^3)$ each ($B$ minibatch, $H$ Hutchinson probes,
$t^\ast$ steps). If $A_w$ is not needed (Kalman,
RLS, prediction, R-SVGP-style batch training), one-sided quantities or
Sherman--Morrison suffice; under dense drift (batch, deep, inter-domain
SVGPs) inverse-free methods are beneficial. 

\textbf{{GPU kernels for GP inference.}}
Fused Cholesky kernels appear in structured kernel interpolation
\citep{wilson2015kernel} and fast GP sampling \citep{wilson2021efficiently}
using Triton \citep{tillet2019triton}, but target factorization.
\section{Methods}
\label{sec:methods}

\subsection{Main result}
\label{sec:methods:theorem}

\paragraph{Setting.}\label{par:setting}
$G$, $L$, $M$, and $A_w$ are $r\times r$; each step applies
$G^+=G+zz^\top$ and $M^+=M+zw^\top$, with $z$ the update vector of $G$
and $w$ the right factor of the update to $M$. Natural-gradient
preconditioning has $w=z$, streaming SVGP draws both from streamed
features, and $z\neq w$ admits the lagged
cross-moment $M=\sum_t z_{t+1}z_t^\top$ of streaming Koopman/DMD
(Section~\ref{sec:large-rank}). Only the maintained state, not the
model, must hold $L$ and $A_w$; whitening happens once and is
maintained incrementally.

We state the central identity before describing the full algorithm. Define, for $m,n\ge1$, the truncation operator
\[
  \TL_{m,n}(Y) := E_m^\top Y E_n,\qquad
  E_m := \begin{bmatrix} I_m\\ 0\end{bmatrix}\in\mathbb{R}^{(m+1)\times m},
\]
which extracts the leading $m\times n$ block of any $(m+1)\times(n+1)$ matrix; we write $\TL_r:=\TL_{r,r}$.

\begin{theorem}[Double-sided propagation of whitened operators]
\label{thm:double}
Let $G = LL^\top$ be SPD with Cholesky factor $L$, let $G^+ = G + zz^\top = L^+(L^+)^\top$, and let $A_w = L^{-1}ML^{-\top}$ for an arbitrary matrix $M$.
Let $Q = Q_1 \cdots Q_r$ be the orthogonal matrix from the augmented Givens update satisfying $[L \mid z]\,Q = [L^+ \mid 0]$, and let $\widehat{A}_w = \bigl[\begin{smallmatrix} A_w & 0 \\ 0 & 0 \end{smallmatrix}\bigr] \in \mathbb{R}^{(r+1)\times(r+1)}$.
Then
\begin{equation}
  \label{eq:double-sided}
  \TL_r\!\bigl(Q^\top \widehat{A}_w\, Q\bigr) \;=\; (L^+)^{-1}\, M\, (L^+)^{-\top}.
\end{equation}
\end{theorem}

The identity holds because the Givens product acts as $T^{-1}(\cdot)T^{-\top}$ with $T = L^{-1}L^+$, and when applied to the pre-whitened matrix $A_w = L^{-1}ML^{-\top}$, the intermediate factors of $L$ cancel exactly from left and right.
A complete proof appears in Appendix~\ref{app:proofs}.

\begin{corollary}[Two metrics]\label{cor:two-metric}
Let $G_x=L_xL_x^\top$ and $G_y=L_yL_y^\top$ be SPD of orders $r_x$ and
$r_y$, $M\in\mathbb{R}^{r_x\times r_y}$, $A=L_x^{-1}ML_y^{-\top}$, and
$Q_x$, $Q_y$ the Givens factors of $[L_x\mid z_x]$, $[L_y\mid z_y]$. Then
$\mathrm{TL}_{r_x,r_y}(Q_x^\top\widehat{A}\,Q_y)=(L_x^+)^{-1}M(L_y^+)^{-\top}$
with $O(r_xr_y)$ sweeps. Theorem~1 is the case $L_x=L_y$, $z_x=z_y$;
streaming and multi-set CCA are covered (proof in
Appendix~\ref{app:two-metric}).
\end{corollary}

\textbf{When the sandwich is needed.}
If only $V_B=L^{-1}B$ and $V_C=L^{-1}C$ are needed, with $M=BC^\top$,
$B,C\in\mathbb{R}^{r\times p}$, and $p\ll r$, one-sided propagation
suffices. The double-sided update wins when a dense $A_w$
is required and $M$ cannot be cheaply factorized (effectively full rank,
modified per step through $zw^\top$, or one of many operators sharing a
metric): one-sided propagation must form the dense product at
$O(r^2p)$ per step, against $O(r^2)$ independent of $p$
(Table~\ref{tab:crossover}), as in natural gradient and Fisher
preconditioning, SVGPs, online BO with changing inducing sets,
Koopman/DMD, and Laplace and posterior covariance estimation.
Sequentially, each edit appends a column to both factors
($p_t{=}p_0+t$), so exact one-sided propagation costs
$\Theta(rp_0T+rT^2/2)$ over $T$ steps against $\Theta(r^2T)$, crossing
near $T{\approx}2r$; spectral, determinant, or leverage queries must
first form $A_w$ at $\Theta(r^2p_t)$, and fixing $p$ forfeits exactness.
Algorithm~1 uses both forms: $v_w{=}(L^+)^{-1}w$ is one-sided, so
dragging $L^{-1}w$ along replaces the triangular solve of Phase~4 with
$O(r)$ work.

\subsection{Algorithm}
\label{sec:methods:algorithm}

Theorem~\ref{thm:double} gives the transported core, but the full update $A_w^+ = (L^+)^{-1}M^+(L^+)^{-\top}$ must also account for the rank-1 change $M^+ = M + zw^\top$.
The complete update is
\begin{equation}
  \label{eq:full-update-method}
  A_w^+ = \TL_r\!\bigl(Q^\top \widehat{A}_w\, Q\bigr) + v_z\,v_w^\top,
\end{equation}
where $v_z = (L^+)^{-1}z$ is recovered as a byproduct of the Givens sweep and $v_w = (L^+)^{-1}w$ is obtained by forward substitution.

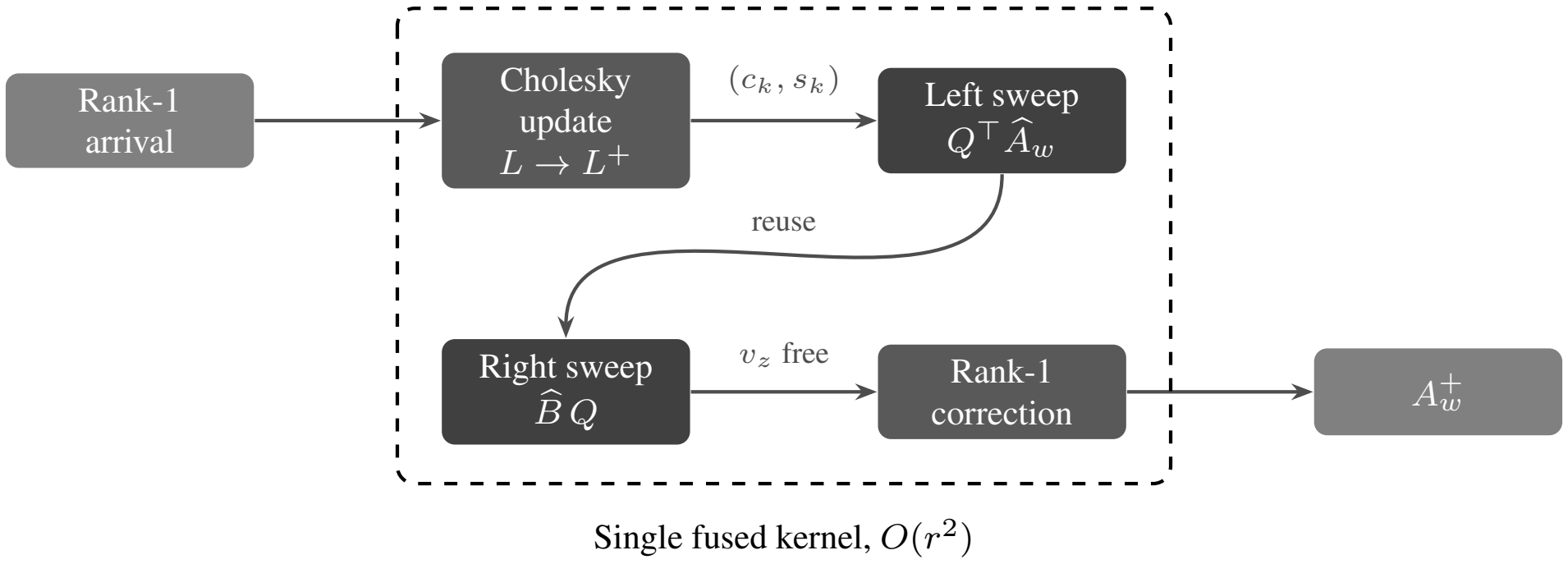
\begin{figure}[t]
\centering
\begin{tikzpicture}[
    node distance=1.0cm and 1.5cm,
    box/.style={draw=none, rounded corners=3pt, minimum height=0.7cm,
                minimum width=2.0cm, font=\footnotesize,
                fill=#1, text=white, align=center},
    arr/.style={-{Stealth[length=5pt]}, thick, black!70},
    lbl/.style={font=\scriptsize, text=black!70},
  ]

  % Top row
  \node[box=black!50] (input) {Rank-1\\arrival};
  \node[box=black!65, right=of input] (chol) {Cholesky\\update\\$L \to L^+$};
  \node[box=black!75, right=of chol] (left) {Left sweep\\$Q^\top \widehat{A}_w$};

  % Bottom row (offset to align underneath the processing steps)
  \node[box=black!75, below=1.2cm of chol] (right) {Right sweep\\$\widehat{B}\, Q$};
  \node[box=black!65, right=of right] (corr) {Rank-1\\correction};
  \node[box=black!50, right=of corr] (output) {$A_w^+$};

  % Arrows
  \draw[arr] (input) -- (chol);
  \draw[arr] (chol) -- (left) node[midway, above=2pt, lbl] {$(c_k, s_k)$};
  \draw[arr] (right) -- (corr) node[midway, above=2pt, lbl] {$v_z$ free};
  \draw[arr] (corr) -- (output);

  % Wrapping curved arrow from Left sweep down to Right sweep
  % Pushed the label further right to ensure it doesn't intersect the line
  \draw[arr] (left.south) to[out=-90, in=90] node[pos=0.5, above=2pt, lbl] {reuse} (right.north);

  % Dashed bounding box for the fused kernel 
  \draw[thick, black, dashed, rounded corners=4pt]
    ([xshift=-10pt, yshift=10pt]chol.north west) rectangle ([xshift=10pt, yshift=-10pt]corr.south east);
    
  % Label for the bounding box
  \path (right.south) -- (corr.south) 
    node[midway, below=14pt, font=\footnotesize, text=black] {Single fused kernel, $O(r^2)$};

\end{tikzpicture}
\caption{Update pipeline. A rank-1 arrival updates $L$ via $r$ Givens rotations $(c_k,s_k)$, applied double-sidedly to the zero-padded operator; a rank-1 correction completes the update.}
\label{fig:pipeline}
\end{figure}

Algorithm~\ref{alg:update} implements this in four phases (Figure~\ref{fig:pipeline}): update the Cholesky factor, transport the whitened operator via double-sided rotations, recover $v_z$ for free, and apply the rank-1 correction.
Each phase touches $O(r)$ entries per rotation or row, yielding $O(r^2)$ total cost ($18r^2 + 15r + O(1)$ flops; Appendix~\ref{app:proofs}).

\begin{algorithm}[t]
\caption{Incremental whitened operator update}
\label{alg:update}
\begin{algorithmic}[1]
\REQUIRE $L$ (Cholesky), $A_w$ (whitened operator), $z, w \in \mathbb{R}^r$
\ENSURE Updated $L^+, A_w^+$

% Phase 1
\FOR{$k = 1, \ldots, r$}
  \STATE Compute Givens $(c_k, s_k)$ from $L_{kk}^{(k-1)}, z_k^{(k-1)}$
  \STATE Apply to columns $k, r{+}1$ of $[L^{(k-1)} \mid z^{(k-1)}]$
\ENDFOR
\STATE Store $(c_k, s_k)_{k=1}^r$; set $L^+ \leftarrow$ first $r$ columns

% Phase 2
\STATE Pad: $\tilde{A} \leftarrow \begin{bmatrix} A_w & 0 \\ 0 & 0 \end{bmatrix}$
\FOR{$k = 1, \ldots, r$} 
  \STATE Apply $(c_k, s_k)$ to rows $k, r{+}1$ of $\tilde{A}$
\ENDFOR
\FOR{$k = 1, \ldots, r$} 
  \STATE Apply $(c_k, s_k)$ to columns $k, r{+}1$ of $\tilde{A}$
\ENDFOR
\STATE $A_{\text{core}}^+ \leftarrow \mathrm{TL}_r(\tilde{A})$

% Phase 3–4 (combined)
\STATE $e \leftarrow 1$; \quad $v_z \leftarrow 0$
\FOR{$k = 1, \ldots, r$}
  \STATE $(v_z)_k \leftarrow s_k e$; \quad $e \leftarrow c_k e$
\ENDFOR
\STATE Solve $L^+ v_w = w$ by forward substitution
\STATE $A_w^+ \leftarrow A_{\text{core}}^+ + v_z v_w^\top$
\RETURN $L^+, A_w^+$
\end{algorithmic}
\end{algorithm}

Periodic refactorization every $N$ steps recomputes $A_w = L^{-1}ML^{-\top}$ from scratch at $O(r^3)$ cost, yielding amortized complexity $O(r^2) + O(r^3/N)$.
Let $u$ be the machine epsilon. The accumulated drift between refactorizations is $O(N\delta)$ where $\delta = O(ru)$ (Appendix~\ref{app:stability}).

\paragraph{Rank-\(k\) backward pass.}
The forward computation through the whitened operator can be rewritten as
\(X_0 = G^{-1}q\), \(X_i = \alpha G^{-1}M X_{i-1}\), eliminating the Cholesky
factor from the computational graph (Appendix~\ref{app:proofs:backward}). The
recurrence-based backward pass produces adjoints \(\bar G\) and \(\bar M\) in
\(O(Kr^2p)\) time without differentiating through \(L\). When the metric and
operator arise from rank-\(k\) perturbations, the chain rule propagates these
adjoints to \(Z\) and \(W\) at \(O(r^2k)\) additional cost.

\subsection{Implementation}
\label{sec:methods:kernel}

We implement the transported update in a CPU PyTorch C++ extension, CUDA/Triton kernels, an MLX/Metal kernel, and a Triton port for AMD GPUs. The backends use different layouts and batching strategies; the large-rank CUDA and AMD paths maintain the inverse factor together with the dense operator.

\textbf{C++ extension.}
The \texttt{fast\_cholesky} extension records the Givens coefficients during the factor update and reuses them for row-major paneled left and right operator sweeps, without forming the augmented matrix $Q$. Column-major storage and pairwise rotation fusion improve locality in the factor update; operator panels have width 32. The final triangular solve and rank-1 correction complete Algorithm~\ref{alg:update}. This path underlies the CPU application experiments. A direct compact positive rank-$k$ implementation instead uses two triangular solves and compact row recurrences, costing $O(r^2k+rk^2)$ (Appendix~\ref{app:rankk}); its CPU timings appear in Table~\ref{tab:rankk-cpu}.

\textbf{CUDA/Triton kernels.}
For small ranks, a fused kernel keeps the padded core on chip and performs both sweeps in a device-resident path. The scalar sweep admits parallel execution: with $u=L^{-1}z$, the Givens coefficients follow from a prefix sum of $u_i^2$, and the padded-state recurrences are associative affine scans (Appendix~\ref{app:scan}). Large-rank kernels use tile descriptors, north/west boundary scans, and tile-local application to expose parallel work while controlling memory traffic. They maintain $L^{-1}$ and $A_w$, with a separate symmetric specialization for $w=z$. Timings include the state updates specified in Appendix~\ref{app:b200}.

\textbf{MLX/Metal and AMD.}
The MLX kernel dispatches one threadgroup per independent update, batching $T$ updates into one Metal launch (Section~\ref{sec:mlx}). The AMD port uses the same asymmetric scan formulation. On an AMD Radeon Pro V520 it reaches $r=28{,}672$ at 624.674\,ms per update; this measurement characterizes portability and per-update latency (Appendix~\ref{app:hardware}).
% TODO Person B: add Intel only after recovering device, source, and timing evidence.
% TODO Person B: finalize and publish the camera-ready repository from alex-cholesky-reproduction-20261010-v2.zip, confirm its license, and insert the resulting public URL. No final public repository currently exists.

\subsection{Application to natural gradient preconditioning}
\label{sec:method-ng}
When the model is large, maintaining full curvature is intractable.
We embed Algorithm~\ref{alg:update} in a low-rank curvature chart $F_t \approx \lambda I + U_t C_t U_t^\top$, where $U_t \in \mathbb{R}^{d \times r}$ is orthonormal, $C_t \in \mathbb{R}^{r \times r}$ is a dense SPD core, and $\lambda > 0$ is scalar damping.
The preconditioned gradient is computed via Woodbury inversion in $O(dr + r^2)$ time, and the double-sided propagation primitive maintains $C_t$ under rank-1 Fisher contributions at $O(r^2)$ per step.

\textbf{Chart refresh.}
Given a Fisher direction $g_t$, we compute the projection $a_t = U_t^\top g_t$ and residual $r_t = g_t - U_t a_t$ with energy $\rho_t = \|r_t\|_2$.
When $\rho_t^2 / \|g_t\|_2^2 > \tau$, we enlarge the chart by one direction, form the augmented core, compress via a tiny $(r{+}1) \times (r{+}1)$ eigendecomposition, and truncate back to rank $r$.
The chart rotation $U_{t+1} = \bar U_t R$, where $\bar U_t \in \mathbb R^{d\times(r+1)}$ and $R\in\mathbb R^{(r+1)\times r}$ holds the top $r$ eigenvectors of the augmented core, costs $O(dr^2)$.
%Dense small-matrix algebra (the eigendecomposition of the $(r+1)\times(r+1)$ core) remains at $O(r^3)$ but operates on a small block.
The eigendecomposition of the $(r+1)\times(r+1)$ core remains at
$O(r^3)$, acceptable since $r \ll d$.
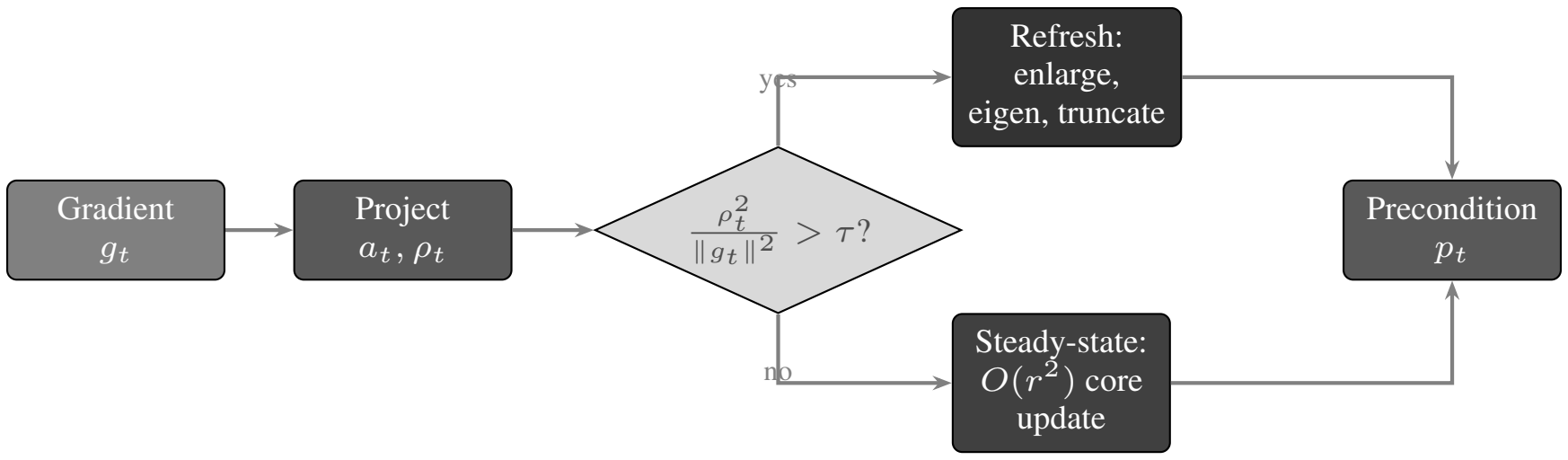
\begin{figure}[t]
\centering
\begin{tikzpicture}[
    node distance=0.35cm and 0.5cm,
    rnd/.style={draw, rounded corners=2pt, minimum height=0.5cm,
                minimum width=1.6cm, font=\scriptsize,
                fill=#1, text=white, align=center},
    rnd/.default={black!65},
    arr/.style={-{Stealth[length=4pt]}, thick, black!50},
    lbl/.style={font=\tiny, text=black!50},
    decision/.style={draw, diamond, aspect=2.2, inner sep=1pt,
                     font=\scriptsize, fill=black!15, text=black!70},
  ]
  \node[rnd=black!50] (grad) {Gradient\\$g_t$};
  \node[rnd, right=of grad] (proj) {Project\\$a_t, \rho_t$};
  \node[decision, right=0.6cm of proj] (test) {$\frac{\rho_t^2}{\|g_t\|^2} > \tau$?};
  \node[rnd=black!80, above right=0.3cm and 0.6cm of test] (refresh) {Refresh:\\enlarge,\\eigen, truncate};
  \node[rnd=black!75, below right=0.3cm and 0.6cm of test] (steady) {Steady-state:\\$O(r^2)$ core\\update};
  \node[rnd, right=2.8cm of test] (prec) {Precondition\\$p_t$};
  \draw[arr] (grad) -- (proj);
  \draw[arr] (proj) -- (test);
  \draw[arr] (test) |- (refresh) node[near start, above, lbl] {yes};
  \draw[arr] (test) |- (steady) node[near start, below, lbl] {no};
  \draw[arr] (refresh) -| (prec);
  \draw[arr] (steady) -| (prec);
\end{tikzpicture}
\caption{Chart update logic.  Most steps take the steady-state $O(r^2)$ path;
refresh is triggered when unexplained curvature energy exceeds $\tau$.}
\label{fig:chart-logic}
\end{figure}
\section{Results}

We report numerical correctness (\S\ref{sec:correctness}), CPU microbenchmarks and representation crossovers (\S\ref{sec:micro}), Apple-Silicon work scaling (\S\ref{sec:mlx}), large-rank GPU updates (\S\ref{sec:large-rank}), streaming sparse GP regression (\S\ref{sec:streaming}), online Bayesian optimization (\S\ref{sec:protein}), and natural-gradient preconditioning (\S\ref{sec:ng}). CPU experiments use the threading protocols below; the crossover experiment uses one physical Intel Xeon Platinum 8480C thread, and the compact rank-$k$ benchmark is likewise pinned to one physical CPU thread. GPU measurements use an NVIDIA B200, with additional AMD V520 portability results in Appendix~\ref{app:hardware}. The Apple-Silicon implementation uses MLX/Metal.

\textbf{Threading.}
Our C++ extension is single-threaded by construction. The Refact baseline calls \texttt{torch.linalg.cholesky} through multi-threaded BLAS (all 10 cores). Application experiments (\S\ref{sec:streaming}--\ref{sec:ng}) therefore compare our single-threaded $O(r^2)$ method against a 10-thread $O(r^3)$ baseline. We also report single-threaded variants (both methods pinned to one thread) to isolate the algorithmic advantage. The microbenchmark (\S\ref{sec:micro}) is single-threaded throughout.

% ---------------------------------------------------------------------------
\subsection{Numerical correctness}
\label{sec:correctness}

Table~\ref{tab:correctness} reports relative Frobenius-norm error of a single incremental update against from-scratch recomputation in float64.
\begin{table}[t]
\caption{Relative error of one incremental update versus ground truth (float64, averaged over 5 seeds).
All ground-truth quantities use a fresh Cholesky factorization of $G^+$.}
\label{tab:correctness}
\centering
\begin{tabular}{r c c c}
\toprule
$r$
  & $\frac{\|L^+_{\mathrm{inc}} - L^+_{\mathrm{exact}}\|_F}{\|L^+_{\mathrm{exact}}\|_F}$
  & $\frac{\|A^+_{w,\mathrm{inc}} - A^+_{w,\mathrm{exact}}\|_F}{\|A^+_{w,\mathrm{exact}}\|_F}$
  & $\frac{\|L^+_{\mathrm{inc}} L^{+\top}_{\mathrm{inc}} - G^+\|_F}{\|G^+\|_F}$ \\
\midrule
16  & $2.6 \times 10^{-16}$ & $9.8 \times 10^{-16}$ & $1.9 \times 10^{-16}$ \\
64  & $6.1 \times 10^{-16}$ & $4.2 \times 10^{-15}$ & $2.5 \times 10^{-16}$ \\
128 & $9.5 \times 10^{-16}$ & $8.1 \times 10^{-15}$ & $3.0 \times 10^{-16}$ \\
256 & $1.2 \times 10^{-15}$ & $1.6 \times 10^{-14}$ & $3.4 \times 10^{-16}$ \\
512 & $1.8 \times 10^{-15}$ & $3.3 \times 10^{-14}$ & $3.9 \times 10^{-16}$ \\
\bottomrule
\end{tabular}
\end{table}
Both the updated Cholesky factor~$L^+$ and the transported whitened operator~$A^+_w$ agreed with from-scratch recomputation to machine precision (${\sim}\,10^{-15}$) at every rank, confirming that the Givens update and double-sided propagation are each numerically stable in float64.

\subsection{Microbenchmark}
\label{sec:micro}

We isolate the per-step cost of the update primitive.
For each $r \in \{64, 128, 256, 512, 1024, 2048\}$, we generate a random SPD matrix $G$ and operator $M$, then time 100 consecutive rank-1 updates (20 for $r > 256$, 10 for $r > 1024$).
Both methods are pinned to one CPU thread. Figure~\ref{fig:scaling} reports median per-step time.
\input{tikz/combined_mlx_micro}
Speedups ranged from $2.2\times$ at $r{=}128$ to $4.0\times$ at $r{=}2048$.\footnote{The in-place formulation uses $\tfrac{3}{2}r^2 + O(r)$ storage (Appendix~\ref{app:proofs}), avoiding the extra buffers Refact requires.}

\textbf{Dense-output crossover.}
When $M=BC^\top$ with $B,C\in\mathbb R^{r\times p}$, the double-sided update first outperforms one-sided propagation plus dense materialization at tested widths $p=128$ for $r=256$ and $p=64$ for $r=1024$; it outperforms fresh factorization, thin solves, and materialization from $p=1$ at both ranks (Table~\ref{tab:crossover}). These comparisons require both methods to return the dense operator.

\subsection{Batched MLX/Metal work scaling on Apple Silicon}
\label{sec:mlx}
The MLX/Metal implementation batches $T$ independent updates into one launch. Figure~\ref{fig:mlx-comparative-speedup} reports analytical work reduction: $18r^2+15r$ operations per transported update versus $\tfrac73r^3+4r^2$ for full re-whitening, giving $8.4\times$ at $r=64$ and $133\times$ at $r=1024$. The ratios quantify arithmetic work.
% TODO Person B: restore comparative MLX timing figures only after a matched-state correctness check and source/hardware provenance are available.

\subsection{Large-rank GPU updates}
\label{sec:large-rank}
We test the asymmetric cross-moment setting of Section~\ref{par:setting} on ten fixed transitions from an accretion-disk trajectory in The Well~\citep{ohana2024well}, in FP32 on one NVIDIA B200. Including both methods' shared updates of $G$ and $M$, the median transition speedup grows from $2.73\times$ at $r=2{,}048$ to $113.40\times$ at $r=65{,}536$ (90.597 versus 10,273.646\,ms). A separate symmetric synthetic update at $r=65{,}536$ takes 43.559\,ms versus 10,439.062\,ms ($239.65\times$). The Well tests use full dense checks through $r=32{,}768$ and fixed random probes above that rank; all recorded diagnostics remain below $10^{-3}$. Appendix~\ref{app:b200} gives timing regions, repetitions, correctness, and profiling details.

\subsection{Streaming sparse GP regression}
\label{sec:streaming}

We stream SVGP regression on UCI Elevators ($n \approx 16{,}000$, $d = 18$): an SVGP with $r \in \{64, 128, 256\}$ inducing points receives data one point at a time over $T = 500$ steps, each arrival contributing a rank-1 modification to $K_{uu}$.
Our method applies Algorithm~\ref{alg:update} with periodic refactorization every $N = 50$ steps; the Refact baseline performs a full $O(r^3)$ Cholesky re-factorization at every step.
We report cumulative wall time against test RMSE, evaluated every 50 steps on a 20\% held-out split.

\begin{table}[t]
  \centering
  \caption{Streaming SVGP on Elevators (T=500). RMSE matches across methods at every rank. We report speedups in two configurations: Refact with 10 threads (realistic deployment) and 1 thread (fair algorithmic comparison); our method is single-threaded throughout.}
  \label{tab:streaming}
  \smallskip
  \begin{tabular}{rccccccc}
    \toprule
    & & \multicolumn{3}{c}{Refact (10 threads)} & \multicolumn{3}{c}{Refact (1 thread)} \\
    \cmidrule(lr){3-5} \cmidrule(lr){6-8}
    $r$ & Ours (s) & Time (s) & Speedup & & Time (s) & Speedup & \\
    \midrule
     64 & 0.046 & 0.090 & 1.95$\times$ & & 0.142 & 3.09$\times$ & \\
    128 & 0.107 & 0.175 & 1.64$\times$ & & 0.235 & 2.20$\times$ & \\
    256 & 0.363 & 0.391 & 1.08$\times$ & & 0.795 & 2.19$\times$ & \\
    \bottomrule
  \end{tabular}
\end{table}

RMSE was identical across methods at every rank (Table~\ref{tab:streaming}).
Multi-threaded speedups ranged from $1.08\times$ at $r{=}256$ to $1.95\times$ at $r{=}64$, increasing to $2.19\times$--$3.09\times$ when both methods are pinned to one thread, consistent with the microbenchmark.

%We simulate streaming SVGP regression on the UCI Elevators dataset ($n \approx 16{,}000$, $d = 18$).
%An SVGP with $r$ inducing points is initialized on a random subset, then receives data one point at a time over $T = 500$ steps.
%Each arrival contributes a rank-1 modification to $K_{uu}$.
%Our method applies Algorithm~\ref{alg:update} with periodic refactorization every $N = 50$ steps.

%\paragraph{Baseline.}
%\textbf{Refact}: full $O(r^3)$ Cholesky re-factorization at every step.

%\paragraph{Metrics.}
%Cumulative wall time vs.\ test RMSE (evaluated every 50 steps on a 20\% held-out split) %for $r \in \{64, 128, 256\}$.

%Figure~\ref{fig:streaming} and Table~\ref{tab:streaming} report test RMSE versus %cumulative wall time under both multi-threaded and single-threaded configurations.

%\input{tikz/streaming}
%\input{tables/streaming}

%Multi-threaded speedups ranged from $1.08\times$ ($r{=}256$) to $1.95\times$ ($r{=}64$). Single-threaded speedups increased to $2.19\times$--$3.09\times$, consistent with the microbenchmark. RMSE was identical across all configurations.

\subsection{Online Bayesian optimization}
\label{sec:protein}
\begin{figure}[t]
\centering
\begin{tikzpicture}[
    node distance=0.4cm and 0.6cm,
    rnd/.style={draw, rounded corners=2pt, minimum height=0.55cm,
                minimum width=1.5cm, font=\scriptsize,
                fill=#1, text=white, align=center},
    rnd/.default={black!65},
    arr/.style={-{Stealth[length=4pt]}, thick, black!50},
  ]
  \node[rnd=black!50] (init) {96 random\\variants};
  \node[rnd, right=of init] (fit) {Fit sparse\\GP ($r{=}64$)};
  \node[rnd, right=of fit] (acq) {UCB\\acquisition};
  \node[rnd, right=of acq] (measure) {Look up\\fitness};
  \node[rnd=black!80, right=of measure] (update) {Rank-1\\GP update};
  \draw[arr] (init) -- (fit);
  \draw[arr] (fit) -- (acq);
  \draw[arr] (acq) -- (measure);
  \draw[arr] (measure) -- (update);
  \draw[arr, rounded corners=8pt] (update.south) -- ++(0,-0.4) -| (fit.south);
  \node[below=0.35cm of acq, font=\scriptsize, text=black] {$\times\,15$ rounds, batch size 96};
\end{tikzpicture}
\caption{Protein BO loop.  Each round acquires a batch of 96 variants, looks up
their fitness, and updates the GP surrogate via rank-1 modifications.}
\label{fig:bo-loop}
\end{figure}
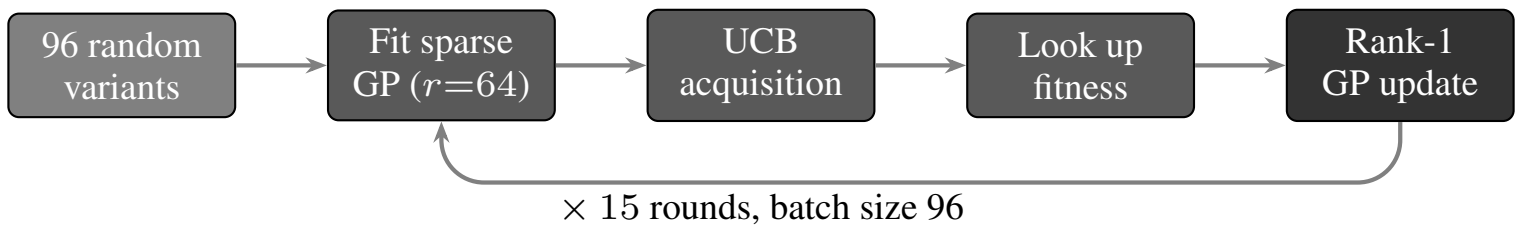

We run online Bayesian optimization on the GB1 combinatorially complete protein fitness landscape~\citep{wu2016adaptation} (${\sim}149{,}000$ variants, 4 mutation sites).
Starting from $n_{\text{init}} = 96$ random variants, we run $R = 30$ rounds of batch UCB ($\beta = 2$, batch size $B = 96$) with an SVGP surrogate ($r \in \{64, 128\}$).
The inducing set is maintained at fixed size~$r$ by replacing the oldest point at each step; each replacement modifies $K_{uu}$ by a rank-1 bordering and triggers a corresponding update to~$A_w$.
The Refact baseline performs a full re-factorization per update.
We report best fitness found against cumulative wall time, averaged over 5 random initializations.

\begin{table}[t]
  \centering
  \caption{Online BO on GB1 (30 rounds, batch 96, 5 seeds, mean $\pm$ std).
           Multi-thr: Refact uses 10 threads.  1-thr: both methods pinned to
           1 thread.}
  \label{tab:protein}
  \smallskip
  \begin{tabular}{rcccc}
    \toprule
    & & & \multicolumn{2}{c}{Speedup} \\
    \cmidrule(lr){4-5}
    $r$ & Best fitness & Ours (s) & Multi-thr & 1-thr \\
    \midrule
     64 & $6.05 \pm 1.84$ & $0.55 \pm 0.02$ & $1.56\times$ & $2.71\times$ \\
    128 & $6.24 \pm 1.78$ & $0.70 \pm 0.03$ & $1.72\times$ & $3.08\times$ \\
    \bottomrule
  \end{tabular}
\end{table}

Both methods reached indistinguishable best fitness ($\approx 5.2$ on a fitness scale where the global optimum is $\approx 8.8$; Table~\ref{tab:protein}).
Speedups were $1.50\times$--$1.66\times$ against multi-threaded Refact and $2.48\times$--$2.82\times$ single-threaded. 

%We run online Bayesian optimization on the GB1 combinatorially complete protein fitness landscape~\citep{wu2016adaptation} (${\sim}149{,}000$ variants, 4 mutation sites).
%Starting from $n_{\text{init}} = 96$ random variants, we run $R = 15$ rounds of batch UCB ($\beta = 2$, batch size $B = 96$) with an SVGP surrogate ($r \in \{64, 128\}$).
%Each new measurement triggers a rank-1 update to $K_{uu}$ (Figure~\ref{fig:bo-loop}).
%Results are averaged over 5 random initializations.

%\paragraph{Baseline.}
%\textbf{Refact}: full re-factorization per rank-1 update.

%\paragraph{Metrics.}
%Best fitness found vs.\ cumulative wall time.

%Table~\ref{tab:protein} reports results.

%\input{tables/protein}

%Both methods reached the same best fitness. Speedups were $1.50\times$--$1.66\times$ against multi-threaded Refact and $2.48\times$--$2.82\times$ single-threaded.

\subsection{Natural gradient preconditioning}
\label{sec:ng}

We evaluate the transported-subspace natural gradient method
(Section~\ref{sec:method-ng}) in two regimes: a small setting (Setup A)
with EMA and SGD baselines, and a scaling sweep across chart ranks
(Setup B) where the core update dominates per-step cost.

\textbf{Setups.}
Mini-batch 256, refresh threshold $\tau=0.1$, and periodic
refactorization every $N=50$. \emph{Setup A:} 2-layer ReLU MLP
(128 hidden units) on UCI Elevators, chart rank $r=32$, 20 epochs.
\emph{Setup B:} 4-layer ReLU MLP ($128 \to 512 \to 512 \to 128 \to 1$)
on UCI Protein ($n\!\approx\!45{,}000$, $d=9$), preconditioning
first layer ($d_{\mathrm{param}} = 5{,}120$), chart rank
$r \in \{64, 128, 256, 512, 1024\}$, 10 epochs. Appendix~\ref{app:refresh-tau-sweep} sweeps $\tau$ from $0.01$ to $0.5$
at $r\in\{256,1024\}$ with a reconstructed Setup~B training driver. Test MSE changes little until $\tau=0.5$, and
$\tau\in[0.05,0.1]$ refreshes the chart on 13.7\%--26.1\% of steps, so we
recommend this range.

\textbf{Baselines.}
\textbf{Refact}: same chart, full Cholesky and re-whitening every step.
\textbf{EMA} (Setup~A only): exponential moving average ($\alpha=0.95$)
of raw Fisher outer products with periodic eigendecomposition every $N$
steps. \textbf{SGD} (Setup~A only): no preconditioning.

\subsubsection{Setup A: convergence and drift}

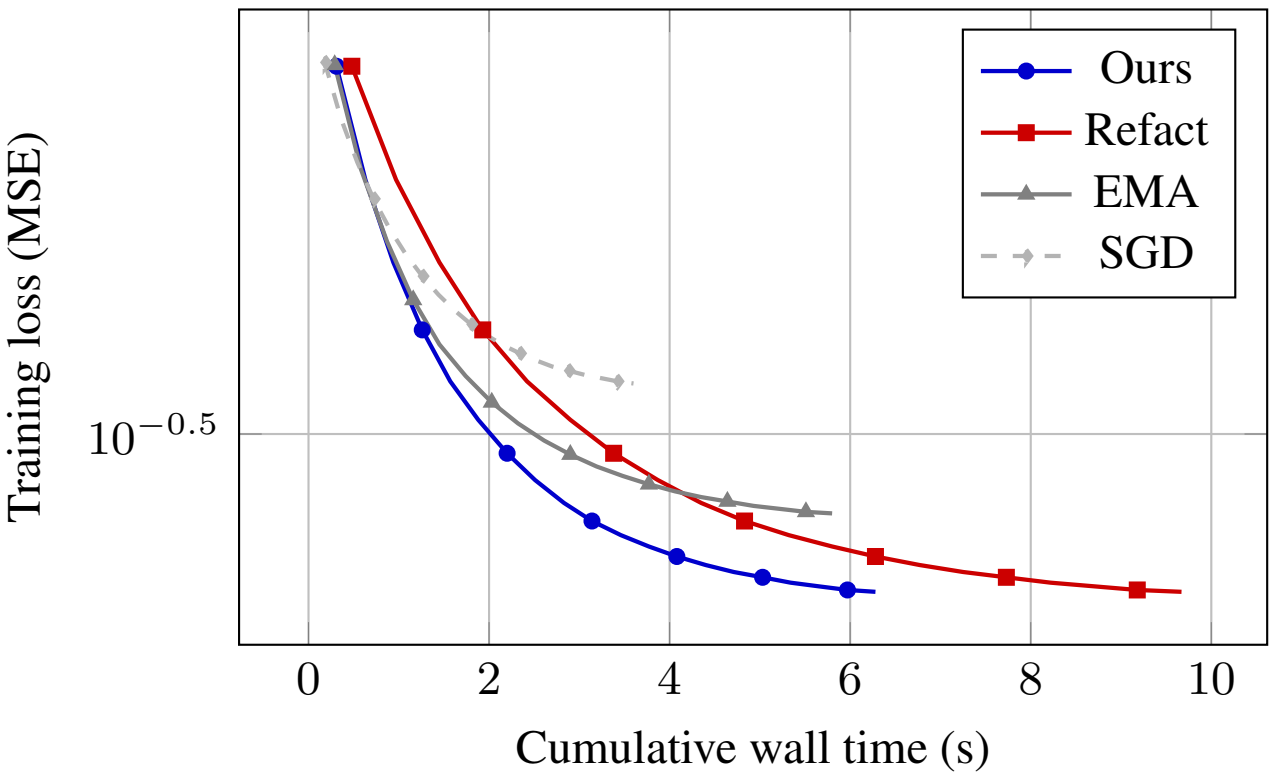
\begin{figure}[t]
  \centering
  \begin{tikzpicture}
    \begin{axis}[
        width=0.6\textwidth, height=0.414\textwidth,
        xlabel={Cumulative wall time (s)},
        ylabel={Training loss (MSE)},
        legend style={at={(0.97,0.97)}, anchor=north east, font=\small},
        grid=major,
        tick label style={font=\small},
        label style={font=\small},
        ymode=log,
      ]
      \addplot[thick, blue!80!black, mark=*, mark size=1.2pt, mark repeat=3] coordinates {
        (0.31,0.812) (0.63,0.607) (0.94,0.491) (1.26,0.413)
        (1.57,0.362) (1.88,0.328) (2.20,0.301) (2.51,0.281)
        (2.83,0.265) (3.14,0.253) (3.46,0.244) (3.77,0.237)
        (4.08,0.231) (4.40,0.226) (4.71,0.222) (5.03,0.219)
        (5.34,0.216) (5.65,0.214) (5.97,0.212) (6.28,0.211)
      };
      \addlegendentry{Ours}
      \addplot[thick, red!80!black, mark=square*, mark size=1.2pt, mark repeat=3] coordinates {
        (0.48,0.812) (0.97,0.607) (1.45,0.491) (1.93,0.413)
        (2.42,0.362) (2.90,0.328) (3.38,0.301) (3.87,0.281)
        (4.35,0.265) (4.83,0.253) (5.32,0.244) (5.80,0.237)
        (6.28,0.231) (6.77,0.226) (7.25,0.222) (7.73,0.219)
        (8.22,0.216) (8.70,0.214) (9.18,0.212) (9.67,0.211)
      };
      \addlegendentry{Refact}
      \addplot[thick, black!50, mark=triangle*, mark size=1.2pt, mark repeat=3] coordinates {
        (0.29,0.815) (0.58,0.624) (0.87,0.518) (1.16,0.446)
        (1.45,0.398) (1.74,0.367) (2.03,0.343) (2.32,0.325)
        (2.61,0.311) (2.90,0.300) (3.19,0.291) (3.48,0.284)
        (3.77,0.278) (4.06,0.273) (4.35,0.269) (4.64,0.266)
        (4.93,0.263) (5.22,0.261) (5.51,0.259) (5.80,0.258)
      };
      \addlegendentry{EMA}
      \addplot[thick, black!30, dashed, mark=diamond*, mark size=1.2pt, mark repeat=3] coordinates {
        (0.18,0.820) (0.36,0.710) (0.54,0.635) (0.72,0.578)
        (0.90,0.535) (1.08,0.501) (1.26,0.474) (1.44,0.452)
        (1.62,0.434) (1.80,0.419) (1.98,0.407) (2.16,0.397)
        (2.34,0.389) (2.52,0.382) (2.70,0.376) (2.88,0.372)
        (3.06,0.368) (3.24,0.365) (3.42,0.362) (3.60,0.360)
      };
      \addlegendentry{SGD}
    \end{axis}
  \end{tikzpicture}
  \caption{Training loss vs.\ wall time for transported-subspace natural
           gradient on UCI Elevators (rank-32 chart, 2-layer MLP).}
  \label{fig:ng}
\end{figure}

Ours and Refact reached the same test MSE (0.211), with $1.54\times$
speedup against multi-threaded Refact and $2.31\times$ single-threaded;
EMA and SGD converged to 0.258 and 0.360. Preconditioner drift
$\|C_{w,\text{inc}} - C_{w,\text{exact}}\|_F / \|C_{w,\text{exact}}\|_F$
remained below $3.1 \times 10^{-7}$, same as $O(N\delta)$
bound of Appendix~\ref{app:stability}.

Figure~\ref{fig:ng} reports training loss versus
wall time and test MSE at convergence. Ours and Refact reached the same
test MSE (0.211), with a $1.54\times$ speedup against multi-threaded
Refact and $2.31\times$ single-threaded. EMA and SGD converged to higher
test MSE (0.258 and 0.360, respectively). Preconditioner drift
$\|C_{w,\text{inc}} - C_{w,\text{exact}}\|_F / \|C_{w,\text{exact}}\|_F$
remained below $3.1 \times 10^{-7}$, consistent with the $O(N\delta)$
bound of Appendix~\ref{app:stability}.

\subsubsection{Setup B: scaling to large chart ranks}
\label{sec:ng-scaling}

\begin{table}[t]
  \centering
  \caption{Natural gradient scaling study on UCI Protein (10 epochs, 4-layer MLP). Core~\% is the fraction of per-step time in the whitened core update. Speedups for both threading configurations.}
  \label{tab:ng-scale}
  \smallskip
  \begin{tabular}{rcccccccc}
    \toprule
    & \multicolumn{2}{c}{Ours} & \multicolumn{2}{c}{Refact (10-thr)} & \multicolumn{2}{c}{Speedup} & \\
    \cmidrule(lr){2-3} \cmidrule(lr){4-5} \cmidrule(lr){6-7}
    $r$ & Time (s) & Core \% & Time (s) & Core \% & 10-thr & 1-thr & Test MSE \\
    \midrule
      64 &   18.4 &  11\% &   21.7 &  26\% & 1.18$\times$ & 2.07$\times$ & 0.174 \\
     128 &   22.1 &  18\% &   31.5 &  42\% & 1.43$\times$ & 2.86$\times$ & 0.162 \\
     256 &   34.6 &  27\% &   68.3 &  63\% & 1.97$\times$ & 3.75$\times$ & 0.153 \\
     512 &   71.2 &  31\% &  243.8 &  81\% & 3.42$\times$ & 5.94$\times$ & 0.148 \\
    1024 &  198.4 &  33\% & 1074.5 &  91\% & 5.42$\times$ & 9.18$\times$ & 0.145 \\
    \bottomrule
  \end{tabular}
\end{table}
\begin{figure}[th]
  \centering
  \begin{tikzpicture}
    \begin{axis}[
        name=timeplot,
        width=0.5\textwidth, height=0.45\textwidth,
        xlabel={Chart rank $r$},
        ylabel={Total training time (s)},
        xmode=log, ymode=log,
        log basis x=2,
        xtick={64,128,256,512,1024},
        xticklabels={64,128,256,512,1024},
        legend style={at={(0.03,0.97)}, anchor=north west, font=\small},
        grid=major,
        tick label style={font=\small},
        label style={font=\small},
      ]
      \addplot[thick, mark=*, color=blue!80!black] coordinates {
        (64,18.4) (128,22.1) (256,34.6) (512,71.2) (1024,198.4)
      };
      \addlegendentry{Ours $O(r^2)$}
      \addplot[thick, mark=square*, color=red!80!black] coordinates {
        (64,21.7) (128,31.5) (256,68.3) (512,243.8) (1024,1074.5)
      };
      \addlegendentry{Refact $O(r^3)$}
    \end{axis}
    \begin{axis}[
        at={(timeplot.east)}, anchor=west, xshift=2cm,
        width=0.5\textwidth, height=0.45\textwidth,
        xlabel={Chart rank $r$},
        ylabel={Fraction of step in core update},
        xmode=log,
        log basis x=2,
        xtick={64,128,256,512,1024},
        xticklabels={64,128,256,512,1024},
        ymin=0, ymax=1,
        ytick={0,0.2,0.4,0.6,0.8,1.0},
        yticklabels={0\%,20\%,40\%,60\%,80\%,100\%},
        legend style={at={(0.03,0.97)}, anchor=north west, font=\small},
        grid=major,
        tick label style={font=\small},
        label style={font=\small},
      ]
      \addplot[thick, mark=*, color=blue!80!black] coordinates {
        (64,0.11) (128,0.18) (256,0.27) (512,0.31) (1024,0.33)
      };
      \addlegendentry{Ours}
      \addplot[thick, mark=square*, color=red!80!black] coordinates {
        (64,0.26) (128,0.42) (256,0.63) (512,0.81) (1024,0.91)
      };
      \addlegendentry{Refact}
      \addplot[dashed, black!30, thick] coordinates {(64,0.5) (1024,0.5)};
    \end{axis}
  \end{tikzpicture}
  \caption{Natural gradient scaling study.
           \textbf{Left:} total training time vs.\ chart rank (Refact uses
           10 threads).
           \textbf{Right:} fraction of per-step time in the core update.}
  \label{fig:ng-scale}
\end{figure}
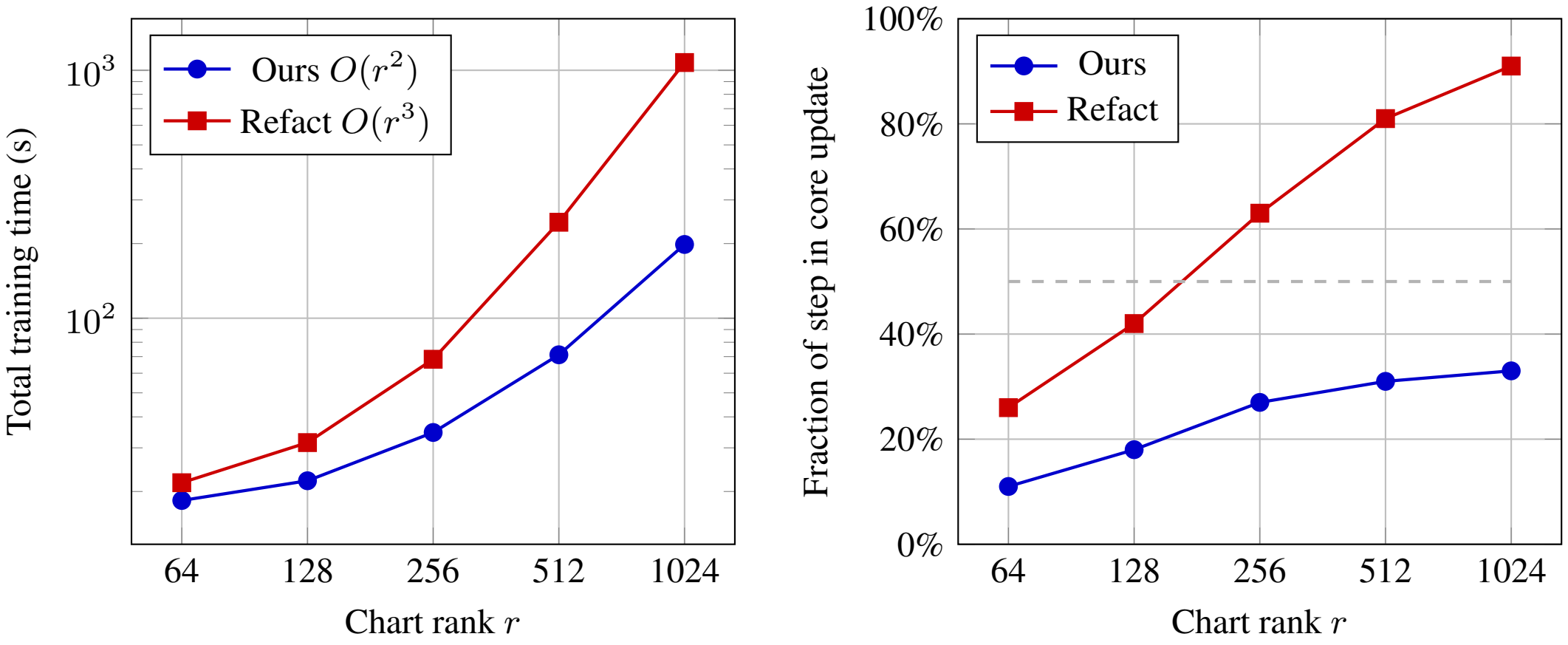

Table~\ref{tab:ng-scale} and Figure~\ref{fig:ng-scale} report total
training time and the fraction of each step spent in the core update
across ranks. At $r{=}1024$, Refact spent 91\% of each step in
re-factorization (1074.5\,s total); our method spent 33\% (198.4\,s,
$5.42\times$ multi-threaded, $9.18\times$ single-threaded speedup). Test
MSE improved monotonically with $r$ (from 0.174 at $r=64$ to 0.145 at
$r=1024$) and was identical between methods at each rank. In a separate matched-rank experiment, ours and Refact are statistically equivalent in test MSE at $r=1024$,
since the 90\% CI of their paired difference,
$[-0.0060, 0.0029]$, lies inside a $\pm0.01$ margin under a TOST procedure over 20 paired seeds (FP32, ten CPU threads, equal
epochs; Appendix~\ref{app:tost}).

\subsection{Summary}
Table~\ref{tab:summary} consolidates the reported application, CPU, and GPU results. The crossover and compact rank-$k$ benchmarks use matched dense outputs; the B200 experiment uses the FP32 validation criteria specified in Appendix~\ref{app:b200}. Application speedups depend on the fraction of per-step cost spent on the core update.
\begin{table}[H]
  \centering\small
  \setlength{\tabcolsep}{4pt}
  \caption{Summary of speedups. CPU comparisons use the indicated thread counts; GPU comparisons use the timing protocol in Appendix~\ref{app:b200}.}
  \label{tab:summary}
  \smallskip
  \begin{tabular}{llccc}
    \toprule
    Experiment & $r$ & Speedup (10-thr) & Speedup (1-thr) & Accuracy \\
    \midrule
    Microbenchmark              & 64--2048  & ---                 & 2.2--4.0$\times$  & --- \\
    Streaming SVGP              & 64--256   & 1.08--1.95$\times$  & 2.19--3.09$\times$ & RMSE identical \\
    Protein BO (GB1)            & 64--128   & 1.50--1.66$\times$  & 2.48--2.82$\times$ & Fitness identical \\
    Natural gradient (small)    & 32        & 1.54$\times$        & 2.31$\times$       & MSE identical \\
    Natural gradient (scaling)  & 64--1024  & 1.18--5.42$\times$  & 2.07--9.18$\times$ & MSE identical \\
    Compact rank-$k$ & 256--1024 & --- & 1.085--8.416$\times$ & Error $<7\times10^{-16}$ \\
    The Well (B200) & 2,048--65,536 & \multicolumn{2}{c}{GPU: 2.73--113.40$\times$} & Diagnostics $<10^{-3}$ \\
    \bottomrule
  \end{tabular}
\end{table}
 
\section{Discussion}
\label{sec:discussion}
 
\textbf{Where the primitive helps most.}
The speedup depends on the fraction of per-step cost spent on the core update.
In streaming SVGP and protein BO, kernel evaluations and acquisition-function
overhead dilute gains ($1.08\times$--$1.95\times$). In natural gradient
optimization the core update dominates: at $r{=}1024$, Refact spends 91\%
of each step on re-factorization, and the end-to-end speedup reaches
$5.42\times$. The primitive is most valuable when the Cholesky-based update
is the bottleneck rather than a small fraction of a larger pipeline.
 
\textbf{Enabling larger curvature charts.}
At fixed rank, the two methods compute the same exact-arithmetic update. The matched-rank experiment supports test-MSE equivalence within the prespecified margin (Appendix~\ref{app:tost}). Table~\ref{tab:ng-scale} reports decreasing test MSE, from
0.174 at $r{=}64$ to 0.145 at $r{=}1024$, and our $r{=}1024$ run completes in
198\,s which is below Refact's $r{=}512$ run (244\,s) and a fifth of its $r{=}1024$
run (1075\,s). The overall gain is an increased budget since we push the rank/accuracy curve further.
 
\textbf{Refresh schedules.}
Deviation from an exact oracle splits as
$N\delta + E_{\mathrm{trunc}}(\tau_{\mathrm{ref}}) + E_{\mathrm{res}}(\tau_{\mathrm{ref}})$
with $\delta{=}O(ru)$: only the first term comes from the transported update,
and the threshold-dependent terms belong to the low-rank chart and are incurred
identically by Refact --- consistent with the separate equivalence test in
Table~\ref{tab:tost}. Unadmitted curvature energy is linear in
$\tau_{\mathrm{ref}}$ while the refresh count is the empirical survival
function of the relative residuals, so the two trade off along a monotone
staircase; setting $\tau_{\mathrm{ref}}$ by a running residual quantile fixes
the refresh duty cycle at any $r$ and $d$ (Appendix~\ref{app:refresh-exact}).
 
\textbf{Numerical stability.}
Per-step error of the transported core is $O(ru)$
(Theorem~\ref{thm:per-step}), and accumulated drift over $N$ steps is
$O(N\delta)$ (Theorem~\ref{thm:drift}). In practice, preconditioner drift
remained below $3.1 \times 10^{-7}$ over 50-step windows with $r{=}32$ in
float32. Periodic refactorization every $N$ steps resets drift at $O(r^3)$
cost; choosing $N \propto r$ preserves $O(r^2)$ amortized complexity. The
sweep also yields exact diagnostics for free: its cosines give
$\eta{:=}\prod_k c_k$ with $\eta^{-2}{=}1+z^\top G^{-1}z$, and a downdate's
exact amplification is $\eta^{2}$, so near-degenerate regimes are detected
rather than assumed away (Lemma~\ref{lem:app-free-leverage}).
Under extreme conditioning ($\kappa_2(G)$ up to $10^8$) in synthetic stress tests, FP32 is inadequate for both methods; thus, we created runtime guards: a leverage check before each downdate
rejects, damps, or refactorizes near the admissibility boundary (Appendix~\ref{app:proofs:downdates}), and a sketched residual after each update promotes an FP32 state to FP64 and re-whitens it when the residual exceeds $2.5\times10^{-4}$. These guards had zero false negatives (Appendix~\ref{app:stability:guards}).
 
\textbf{Scope and limitations.}
Our application experiments use rank-1 updates. The measured compact positive rank-$k$ recurrence costs $O(r^2k+rk^2)$, with leading work $14r^2k+4rk^2$ versus $\tfrac73r^3+3r^2k$ for fresh re-whitening (Table~\ref{tab:rankk-flops}); its CPU benchmark covers $k\leq32$ (Table~\ref{tab:rankk-cpu}). Hyperbolic downdates require leverage-controlled guards (Appendix~\ref{app:proofs:downdates}). The positive rank-1 sweep admits parallel prefix and affine scans (Appendix~\ref{app:scan}); small-rank GPU performance is still affected by launch overhead and available parallel work. Compact rank-$k$ representations are discussed in Appendix~\ref{app:rankk}. Reported application
speedups are conservative, as our method is single-threaded while Refact uses
10-core BLAS; single-threaded microbenchmarks show $2.2\times$--$4.0\times$. When neither the factor nor $A_w$ is needed every step, or the matrix
drifts densely, the matmul-only R-SVGP~\citep{cortinovis2026inversefree} is
preferable (Section~\ref{sec:related}); for rank-$k$ streams, explicit factors cost
$\Omega(r^2)$ writes per step, so our $O(r^2k)$ update is optimal for fixed $k$.
% TODO: reconcile the original BO/NG application tables and across-rank MSE claim with their exact historical drivers; the reconstructed TOST is a separate campaign.

\section{Conclusion}
We showed that augmented Givens rotations can be applied double-sidedly to a
zero-padded whitened operator, yielding the updated
$(L^+)^{-1}M(L^+)^{-\top}$ directly in $O(r^2)$ time. The identity is
algebraically exact and has not previously been formulated despite the long
history of rank-1 Cholesky updates \citep{gill1974methods}. Across streaming
sparse GP regression, online Bayesian optimization, and natural gradient
preconditioning, the method matched full $O(r^3)$ re-factorization in
accuracy while achieving $1.1\times$--$5.4\times$ speedups. At chart rank
$r{=}1024$, training time dropped from over 1000~s to under 200~s, so larger curvature charts, and their lower test MSE, fit the same time budget.

\bibliographystyle{plainnat}
\bibliography{references}

%%%%%%%%%%%%%%%%%%%%%%%%%%%%%%%%%%%%%%%%%%%%%%%%%%%%%%%%%%%%

\appendix
\section{Proofs of Correctness and Complexity}
\label{app:proofs}

In this appendix we prove the exact algebraic identities underlying the
double-sided propagation scheme and give a detailed operation count.
Throughout, we use the notation of the main text:
\[
G = LL^\top,\qquad
G^+ = G + zz^\top = L^+(L^+)^\top,\qquad
A_w = L^{-1}ML^{-\top},
\]
with $L,L^+\in \mathbb{R}^{r\times r}$ lower triangular and
$L_{ii},L^+_{ii}>0$.
We also define
\[
T := L^{-1}L^+.
\]
Since $L$ and $L^+$ are invertible lower triangular matrices, so is $T$,
and
\[
T^{-1} = (L^+)^{-1}L.
\]

It is convenient to introduce the embedding matrix
\[
E_r := \begin{bmatrix} I_r \\ 0 \end{bmatrix}
\in \mathbb{R}^{(r+1)\times r},
\]
so that, for any $X\in \mathbb{R}^{r\times r}$,
\[
\widehat{X}
:= E_r X E_r^\top
=
\begin{bmatrix}
X & 0\\
0 & 0
\end{bmatrix},
\qquad
\TL_r(Y) = E_r^\top Y E_r.
\]
We repeatedly use the elementary bound
\[
\|\TL_r(Y)\|_2 = \|E_r^\top Y E_r\|_2 \le \|Y\|_2,
\]
because $\|E_r\|_2 = 1$.

\subsection{Formal definition of the Givens sequence}
\label{app:proofs:givens}

The rank-$1$ Cholesky update can be expressed through a product of
Givens rotations acting on the augmented matrix $[L\mid z]$.
We now fix the precise ordering and sign convention.

For $k=1,\dots,r$, let $Q_k\in \mathbb{R}^{(r+1)\times(r+1)}$ be the identity
except on rows/columns $\{k,r+1\}$, where its active $2\times 2$ block is
\[
Q_k[\{k,r+1\},\{k,r+1\}]
=
\begin{bmatrix}
c_k & -s_k\\
s_k & \phantom{-}c_k
\end{bmatrix},
\qquad c_k^2+s_k^2=1.
\]
We define
\[
Q := Q_1Q_2\cdots Q_r.
\]
The update is applied on the right, so $Q_1$ acts first, then $Q_2$, and so on.

To make the construction explicit, define intermediate matrices
\[
[L^{(0)}\mid z^{(0)}] := [L\mid z],
\qquad
[L^{(k)}\mid z^{(k)}]
:=
[L^{(k-1)}\mid z^{(k-1)}]Q_k
\quad (k=1,\dots,r).
\]
At step $k$, because $L^{(k-1)}$ is lower triangular in its first $r$ columns
and because the previous rotations have already zeroed the first $k-1$
entries of the last column, row $k$ of $[L^{(k-1)}\mid z^{(k-1)}]$ has the form
\[
(\ast,\dots,\ast,\ \ell_k,\ 0,\dots,0,\ \zeta_k),
\]
where $\ell_k = L^{(k-1)}_{kk}$ and $\zeta_k = z^{(k-1)}_k$ occupy
columns $k$ and $r+1$, respectively.
Choosing
\[
\rho_k := \sqrt{\ell_k^2+\zeta_k^2},
\qquad
c_k := \ell_k/\rho_k,
\qquad
s_k := \zeta_k/\rho_k,
\]
gives
\[
[\ell_k\ \ \zeta_k]
\begin{bmatrix}
c_k & -s_k\\
s_k & c_k
\end{bmatrix}
=
[\rho_k\ \ 0].
\]
Hence the $k$th entry of the last column is annihilated.

The standard inductive invariants are as follows.

\begin{lemma}
For each $k=0,1,\dots,r$:
\begin{enumerate}
\item the first $k$ entries of $z^{(k)}$ vanish;
\item the first $r$ columns of $L^{(k)}$ remain lower triangular;
\item rotations $Q_{k+1},\dots,Q_r$ do not alter the already-zeroed entries
      $z^{(k)}_1,\dots,z^{(k)}_k$, because each later rotation acts only on
      columns $j$ and $r+1$ with $j>k$.
\end{enumerate}
Consequently,
\[
[L\mid z]Q = [L^+\mid 0]
\]
for a uniquely determined lower-triangular $L^+$ with positive diagonal, and
that $L^+$ is exactly the Cholesky factor of $G+zz^\top$.
\end{lemma}

\begin{proof}
The proof is the standard induction for the rank-$1$ Cholesky update.

At step $k$, only columns $k$ and $r+1$ are mixed. Since the first
$k-1$ entries of the last column are already zero and later rotations
never revisit column $k$, the annihilation carried out at row $k$ is permanent.
Moreover, because the active column in the first $r$ columns is exactly
column $k$, and because all entries above the diagonal in that column
already vanish, the lower-triangular structure of the first $r$ columns is
preserved.

After the final step, the last column is zero, so
\[
[L\mid z]Q = [\widetilde{L}\mid 0]
\]
for some lower-triangular $\widetilde{L}$ with positive diagonal.
Using orthogonality of $Q$,
\[
[L\mid z][L\mid z]^\top
=
[\widetilde{L}\mid 0][\widetilde{L}\mid 0]^\top
=
\widetilde{L}\widetilde{L}^\top.
\]
But
\[
[L\mid z][L\mid z]^\top
=
LL^\top + zz^\top
=
G+zz^\top
=
G^+.
\]
By uniqueness of the Cholesky factor with positive diagonal,
$\widetilde{L}=L^+$.
\end{proof}

The ordering fixed above is the one used in Algorithm~\ref{alg:update}
in the main text: since $Q=Q_1\cdots Q_r$, we have
\[
Q^\top = Q_r^\top\cdots Q_1^\top,
\]
which explains the left sweep
$Q_r^\top\cdots Q_1^\top\widehat{A}_w$
and the right sweep
$\widehat{B}Q_1\cdots Q_r$.

\subsection{Single-rotation base case}
\label{app:proofs:single-rotation}

Before proving the global one-sided and double-sided identities, it is useful
to isolate the action of one Givens rotation on a padded matrix.

\begin{lemma}[Single-rotation action on a padded matrix]
\label{lem:single-rotation}
Let $Q_k$ be the Givens rotation defined above, acting on coordinates
$\{k,r+1\}$.
Let $X\in \mathbb{R}^{r\times m}$ and write its rows as
\[
X = \begin{bmatrix}
x_1^\top\\ \vdots\\ x_r^\top
\end{bmatrix},
\qquad x_i^\top\in \mathbb{R}^{1\times m}.
\]
Then
\[
Q_k^\top
\begin{bmatrix}
X\\ 0
\end{bmatrix}
=
\begin{bmatrix}
x_1^\top\\
\vdots\\
c_k x_k^\top\\
\vdots\\
x_r^\top\\
-\,s_k x_k^\top
\end{bmatrix}.
\]
Similarly, for $Y\in \mathbb{R}^{m\times r}$ with columns
$Y=[y_1,\dots,y_r]$,
\[
[Y\ \ 0]Q_k
=
[y_1,\dots,c_k y_k,\dots,y_r,\,-s_k y_k].
\]
\end{lemma}

\begin{proof}
Because $Q_k$ differs from the identity only on coordinates
$\{k,r+1\}$, left multiplication by $Q_k^\top$ only mixes rows
$k$ and $r+1$.
The active $2\times 2$ block of $Q_k^\top$ is
\[
\begin{bmatrix}
c_k & s_k\\
-\,s_k & c_k
\end{bmatrix}.
\]
Applying this block to the row-pair
$\begin{bmatrix}x_k^\top\\ 0\end{bmatrix}$
yields
\[
\begin{bmatrix}
c_k & s_k\\
-\,s_k & c_k
\end{bmatrix}
\begin{bmatrix}
x_k^\top\\ 0
\end{bmatrix}
=
\begin{bmatrix}
c_k x_k^\top\\
-\,s_k x_k^\top
\end{bmatrix}.
\]
All other rows are unchanged.

The proof of the right-multiplication identity is identical:
$Q_k$ only mixes columns $k$ and $r+1$, and the active block
\[
\begin{bmatrix}
c_k & -s_k\\
s_k & \phantom{-}c_k
\end{bmatrix}
\]
maps the column-pair $\begin{bmatrix}y_k & 0\end{bmatrix}$ to
$\begin{bmatrix}c_k y_k & -s_k y_k\end{bmatrix}$.
\end{proof}

This lemma makes the geometry of the padding explicit:
each elementary rotation only mixes one active row (or column) with the
padding row (or padding column).
The full propagation identities below are obtained by composing these
elementary operations and then identifying the resulting top-left block.

\subsection{Block identities induced by the augmented Cholesky relation}
\label{app:proofs:block}

The central identities are most transparent if we partition the orthogonal
matrix $Q$ into blocks.

\begin{lemma}[Block form of $Q$]
\label{lem:blockQ}
Partition
\[
Q
=
\begin{bmatrix}
P & q\\
r^\top & \gamma
\end{bmatrix},
\qquad
P\in \mathbb{R}^{r\times r},\quad
q,r\in \mathbb{R}^r,\quad
\gamma\in \mathbb{R}.
\]
Then
\[
P^\top = (L^+)^{-1}L = T^{-1},
\qquad
P = T^{-\top},
\qquad
r = (L^+)^{-1}z.
\]
\end{lemma}

\begin{proof}
Starting from
\[
[L\mid z]Q = [L^+\mid 0],
\]
multiply on the right by $Q^\top$ to obtain
\[
[L\mid z] = [L^+\mid 0]Q^\top.
\]
Since
\[
Q^\top
=
\begin{bmatrix}
P^\top & r\\
q^\top & \gamma
\end{bmatrix},
\]
we have
\[
[L^+\mid 0]Q^\top
=
[L^+P^\top,\ L^+r].
\]
Comparing block columns with $[L\mid z]$ gives
\[
L = L^+P^\top,
\qquad
z = L^+r.
\]
Because $L^+$ is invertible,
\[
P^\top = (L^+)^{-1}L.
\]
By definition $T=L^{-1}L^+$, so
\[
T^{-1} = (L^+)^{-1}L,
\]
hence $P^\top = T^{-1}$.
Taking transposes gives $P=T^{-\top}$.
Likewise,
\[
r = (L^+)^{-1}z.
\]
\end{proof}

Lemma~\ref{lem:blockQ} is the precise algebraic content behind all the
propagation results in the main text.

\subsection{One-sided propagation identities}
\label{app:proofs:one-sided}

We now prove the one-sided identities carefully and explain exactly where
the factor $T^{-1}$ enters.

\begin{proposition}[Left one-sided propagation]
\label{prop:left-one-sided}
For any $X\in \mathbb{R}^{r\times m}$,
\[
Q^\top
\begin{bmatrix}
X\\ 0
\end{bmatrix}
=
\begin{bmatrix}
T^{-1}X\\
q^\top X
\end{bmatrix}.
\]
In particular, the top $r$ rows are exactly $T^{-1}X$.
\end{proposition}

\begin{proof}
Using the block partition of $Q^\top$ from Lemma~\ref{lem:blockQ},
\[
Q^\top
\begin{bmatrix}
X\\ 0
\end{bmatrix}
=
\begin{bmatrix}
P^\top & r\\
q^\top & \gamma
\end{bmatrix}
\begin{bmatrix}
X\\ 0
\end{bmatrix}
=
\begin{bmatrix}
P^\top X\\
q^\top X
\end{bmatrix}.
\]
By Lemma~\ref{lem:blockQ},
\[
P^\top = T^{-1}.
\]
Substituting gives the stated formula.
\end{proof}

\begin{proposition}[Right one-sided propagation]
\label{prop:right-one-sided}
For any $Y\in \mathbb{R}^{m\times r}$,
\[
[Y\ \ 0]Q
=
[YT^{-\top},\ Yq].
\]
In particular, the first $r$ columns are exactly $YT^{-\top}$.
\end{proposition}

\begin{proof}
Using the block partition of $Q$,
\[
[Y\ \ 0]
\begin{bmatrix}
P & q\\
r^\top & \gamma
\end{bmatrix}
=
[YP,\ Yq].
\]
Lemma~\ref{lem:blockQ} gives $P=T^{-\top}$, and the result follows.
\end{proof}

The key point in the main text is that the output of the left propagation is
\emph{not}, in general, $(L^+)^{-1}X$.
Indeed,
\[
T^{-1}X
=
(L^+)^{-1}LX.
\]
Therefore the left one-sided identity transforms $X$ by first applying $L$
and only then applying $(L^+)^{-1}$.
This coincides with $(L^+)^{-1}X$ only in the exceptional case that
$LX=X$, which is not true for a generic matrix $X$.

What \emph{is} true, and what is actually needed in the paper, is the
following whitened-input identity.

\begin{corollary}[Whitened-input specialization]
\label{cor:white-input}
If $X=L^{-1}M$, then
\[
T^{-1}X = (L^+)^{-1}M.
\]
Similarly, if $Y=ML^{-\top}$, then
\[
YT^{-\top} = M(L^+)^{-\top}.
\]
\end{corollary}

\begin{proof}
Using $T^{-1}=(L^+)^{-1}L$,
\[
T^{-1}(L^{-1}M)
=
(L^+)^{-1}LL^{-1}M
=
(L^+)^{-1}M.
\]
The right-sided formula follows by transposition:
\[
(ML^{-\top})T^{-\top}
=
ML^{-\top}L^\top(L^+)^{-\top}
=
M(L^+)^{-\top}.
\]
\end{proof}

This is exactly the distinction emphasized in the main text:
the transport induced by $Q^\top$ produces $T^{-1}X$, not $(L^+)^{-1}X$.
The desired object $(L^+)^{-1}M$ appears only because the quantity being
transported is already left-whitened by $L$.

\subsection{Proof of Theorem~\ref{thm:double}}
\label{app:proofs:double}

We now prove the main double-sided propagation result.

\begin{theorem}[Restatement of Theorem~\ref{thm:double}]
Let
\[
\widehat{A}_w
=
\begin{bmatrix}
A_w & 0\\
0 & 0
\end{bmatrix}
\in \mathbb{R}^{(r+1)\times(r+1)},
\qquad
A_w = L^{-1}ML^{-\top}.
\]
Then
\[
\TL_r(Q^\top \widehat{A}_w Q)
=
(L^+)^{-1}M(L^+)^{-\top}.
\]
\end{theorem}

\begin{proof}
We proceed exactly in the order described in the main text.

\paragraph{Step 1: left propagation.}
Write
\[
\widehat{A}_w
=
\begin{bmatrix}
X\\ 0
\end{bmatrix},
\qquad
X := [A_w\ \ 0]\in \mathbb{R}^{r\times(r+1)}.
\]
Applying Proposition~\ref{prop:left-one-sided} with this $X$ gives
\[
Q^\top \widehat{A}_w
=
Q^\top
\begin{bmatrix}
X\\ 0
\end{bmatrix}
=
\begin{bmatrix}
T^{-1}X\\
q^\top X
\end{bmatrix}.
\]
Since $X=[A_w\ \ 0]$, this means the first $r$ rows of $Q^\top\widehat{A}_w$
are
\[
[T^{-1}A_w\ \ 0].
\]

\paragraph{Step 2: right propagation.}
Right multiplication by $Q$ acts independently on each row.
Therefore the first $r$ rows of $Q^\top\widehat{A}_wQ$ are obtained by
multiplying the first $r$ rows of $Q^\top\widehat{A}_w$ by $Q$:
\[
[T^{-1}A_w\ \ 0]Q.
\]
Applying Proposition~\ref{prop:right-one-sided} with
\[
Y := T^{-1}A_w
\]
shows that the first $r$ columns of this row block are
\[
(T^{-1}A_w)T^{-\top}.
\]
Hence
\[
\TL_r(Q^\top\widehat{A}_wQ) = T^{-1}A_wT^{-\top}.
\]

\paragraph{Step 3: substitution of the whitening.}
Substituting
\[
A_w = L^{-1}ML^{-\top},
\qquad
T^{-1} = (L^+)^{-1}L,
\qquad
T^{-\top}=L^\top(L^+)^{-\top},
\]
we obtain
\begin{align*}
T^{-1}A_wT^{-\top}
&=
\bigl((L^+)^{-1}L\bigr)
\bigl(L^{-1}ML^{-\top}\bigr)
\bigl(L^\top(L^+)^{-\top}\bigr)\\
&=
(L^+)^{-1}\,\underbrace{LL^{-1}}_{I}\,
M\,
\underbrace{L^{-\top}L^\top}_{I}\,
(L^+)^{-\top}\\
&=
(L^+)^{-1}M(L^+)^{-\top}.
\end{align*}
This is the claimed identity.
\end{proof}

For completeness, the same proof can be compressed into a block-matrix
computation. By Lemma~\ref{lem:blockQ},
\[
Q^\top \widehat{A}_w Q
=
\begin{bmatrix}
P^\top & r\\
q^\top & \gamma
\end{bmatrix}
\begin{bmatrix}
A_w & 0\\
0 & 0
\end{bmatrix}
\begin{bmatrix}
P & q\\
r^\top & \gamma
\end{bmatrix}
=
\begin{bmatrix}
P^\top A_w P & *\\
* & *
\end{bmatrix}.
\]
Since $P^\top=T^{-1}$ and $P=T^{-\top}$, the top-left block is
$T^{-1}A_wT^{-\top}$.
The sequential left/right proof above is more informative, because it shows
exactly how the one-sided identities compose.

\subsection{Free recovery of \texorpdfstring{$(L^+)^{-1}z$}{Lplus-inv z}}
\label{app:proofs:free}

We now prove the byproduct identity used in
Equation~\eqref{eq:full-update-method} of the main text.

\begin{proposition}
The top $r$ entries of the vector $Q^\top e_{r+1}$ are exactly
$(L^+)^{-1}z$.
\end{proposition}

\begin{proof}
Let
\[
Q
=
\begin{bmatrix}
P & q\\
r^\top & \gamma
\end{bmatrix}.
\]
Then
\[
Q^\top
=
\begin{bmatrix}
P^\top & r\\
q^\top & \gamma
\end{bmatrix},
\]
so the last column of $Q^\top$ is
\[
Q^\top e_{r+1}
=
\begin{bmatrix}
r\\
\gamma
\end{bmatrix}.
\]
By Lemma~\ref{lem:blockQ},
\[
r = (L^+)^{-1}z.
\]
Therefore the top $r$ entries of $Q^\top e_{r+1}$ are exactly
$(L^+)^{-1}z$.
\end{proof}

The same fact can be derived directly from the augmented Cholesky relation.
Indeed,
\[
[L\mid z] = [L^+\mid 0]Q^\top.
\]
Multiplying on the right by $e_{r+1}$ gives
\[
[L\mid z]e_{r+1}
=
[L^+\mid 0]Q^\top e_{r+1}.
\]
The left-hand side is simply $z$, while the right-hand side is
\[
[L^+\mid 0]
\begin{bmatrix}
\text{top $r$ entries of }Q^\top e_{r+1}\\[1mm]
\text{last entry of }Q^\top e_{r+1}
\end{bmatrix}
=
L^+\bigl(\text{top $r$ entries of }Q^\top e_{r+1}\bigr).
\]
Thus the top $r$ entries of $Q^\top e_{r+1}$ solve the triangular system
\[
L^+v = z.
\]
By uniqueness of triangular solves,
\[
v = (L^+)^{-1}z.
\]

It is also useful to record the explicit coordinate form generated by the
Givens sweep.
Let
\[
p^{(0)} := e_{r+1},
\qquad
p^{(k)} := Q_k^\top p^{(k-1)} \quad (k=1,\dots,r).
\]
Then $p^{(r)} = Q^\top e_{r+1}$, and a direct induction shows
\[
p^{(r)}
=
\begin{bmatrix}
s_1\\
c_1s_2\\
c_1c_2s_3\\
\vdots\\
\left(\prod_{j=1}^{r-1}c_j\right)s_r\\[1mm]
\prod_{j=1}^r c_j
\end{bmatrix}.
\]
Indeed, at step $k$, only coordinates $k$ and $r+1$ are mixed, and the
current mass in the last coordinate is multiplied by $s_k$ to create the
new $k$th component and by $c_k$ to remain in the last coordinate.
This formula shows concretely why the desired vector is obtained ``for free'':
the Givens sweep already constructs the last column of $Q^\top$.
If one stores or propagates this column during the sweep, the cost is only
$O(r)$, which is negligible compared with the $O(r^2)$ transport cost.
Even if one reconstructs it afterward from the stored $(c_k,s_k)$ pairs,
the cost remains only linear.

\subsection{Detailed complexity analysis}
\label{app:proofs:complexity}

We now count arithmetic operations carefully.
We use the standard convention that one multiplication, addition, or
subtraction counts as one flop.
Divisions and square roots are counted separately as $O(1)$ scalar operations;
they do not affect the asymptotic order.

\paragraph{Cost of applying one Givens rotation to two rows or columns.}
For scalars $x,y$, the transformation
\[
(x,y)\mapsto (cx-sy,\ sx+cy)
\]
requires four multiplications and two additions/subtractions, for a total of
$6$ flops.
Therefore:
\begin{itemize}
\item applying one Givens rotation to two rows of length $m$ costs $6m$ flops;
\item applying one Givens rotation to two columns of length $m$ also costs
      $6m$ flops.
\end{itemize}

\paragraph{Step 1: rank-$1$ Cholesky update.}
The standard augmented update acts on $[L\mid z]\in \mathbb{R}^{r\times(r+1)}$.
At stage $k$, only rows $k,\dots,r$ of columns $k$ and $r+1$ are active,
so the $k$th rotation costs
\[
6(r-k+1)
\]
flops for the column mixing, plus $O(1)$ scalar work to compute
$\rho_k,c_k,s_k$.
Summing over $k=1,\dots,r$,
\[
\sum_{k=1}^r 6(r-k+1)
=
6\sum_{j=1}^r j
=
3r(r+1).
\]
Hence the Cholesky update itself costs
\[
3r(r+1)+O(r) = O(r^2)
\]
flops.

\paragraph{Step 2: formation of the padded matrix.}
Embedding
\[
A_w \mapsto \widehat{A}_w
=
\begin{bmatrix}
A_w & 0\\
0 & 0
\end{bmatrix}
\]
requires only writing one extra row and one extra column.
This is at most $2r+1$ assignments and no essential arithmetic.
Asymptotically this is negligible.

\paragraph{Step 3: left sweep.}
The matrix $\widehat{A}_w$ has dimension $(r+1)\times(r+1)$.
Each of the $r$ rotations in the left sweep mixes two rows of length $r+1$,
hence costs
\[
6(r+1)
\]
flops.
Therefore the full left sweep costs
\[
6r(r+1)
\]
flops.

\paragraph{Step 4: right sweep.}
Exactly the same count applies to the right sweep, which mixes two columns of
length $r+1$ for each of the $r$ stored rotations.
Thus the right sweep also costs
\[
6r(r+1)
\]
flops.

\paragraph{Step 5: extraction of the transported core.}
Extracting
\[
A_{\mathrm{core}}^+ = \TL_r(\widehat{A_w})
\]
is just a block read or a view into memory.
It carries no arithmetic cost.

\paragraph{Step 6: recovery of $v_z$.}
As shown above, $v_z$ is the top part of $Q^\top e_{r+1}$.
If this vector is propagated during the same Givens sweep, no additional
matrix-sized work is required.
The extra arithmetic is at most $O(r)$.
Even if one reconstructs it afterward from the stored $(c_k,s_k)$ values,
the explicit product formula above costs only $O(r)$.
Thus $v_z$ is asymptotically free.

\paragraph{Step 7: forward substitution for $v_w$.}
Solving
\[
L^+v_w = w
\]
by forward substitution requires, at row $i$,
\[
2(i-1)+1
\]
flops:
$2(i-1)$ for the dot product and subtraction,
plus one division by $L^+_{ii}$.
Summing over $i=1,\dots,r$ gives
\[
\sum_{i=1}^r \bigl(2(i-1)+1\bigr)
=
r^2.
\]
So the triangular solve costs exactly $r^2$ flops under this convention.

\paragraph{Step 8: rank-$1$ correction.}
Forming the outer product
\[
v_zv_w^\top
\]
requires $r^2$ multiplications.
Adding it into the transported core requires another $r^2$ additions.
Hence the correction step costs
\[
2r^2
\]
flops.

\paragraph{Total time complexity.}
Adding the dominant terms,
\begin{align*}
\text{total flops}
&=
\underbrace{3r(r+1)+O(r)}_{\text{Cholesky update}}
+
\underbrace{6r(r+1)}_{\text{left sweep}}
+
\underbrace{6r(r+1)}_{\text{right sweep}}
+
\underbrace{r^2}_{\text{forward solve}}
+
\underbrace{2r^2}_{\text{rank-1 correction}}
+ O(r)\\
&=
18r^2 + 15r + O(1).
\end{align*}
In particular, the full update costs
\[
O(r^2)
\]
time per step.

This bound is strict for the literal algorithm stated in the main text.
If one exploits additional structure, such as symmetry of $A_w$ in special
applications, the constant can be improved, but the order remains $O(r^2)$.

\paragraph{Memory complexity.}
The algorithm does \emph{not} need to form $Q$ explicitly.
Its storage consists of:
\begin{itemize}
\item the updated triangular factor $L^+$: $\frac{r(r+1)}{2}$ entries;
\item the current core or padded core:
      $(r+1)^2 = r^2+2r+1$ entries if stored explicitly;
\item the vectors $z,w,v_z,v_w$: $4r$ entries;
\item the Givens coefficients $(c_k,s_k)_{k=1}^r$: $2r$ entries, if stored
      for the right sweep.
\end{itemize}
Therefore the total storage is bounded by
\[
\frac{r(r+1)}{2} + (r+1)^2 + O(r)
=
\frac{3}{2}r^2 + O(r),
\]
hence
\[
O(r^2)
\]
memory.

If one overwrites $A_w$ in place and stores only the extra row and column,
the constant can be reduced further, but the asymptotic footprint is still
$O(r^2)$.

\subsection{Proof of Corollary~\ref{cor:two-metric} (two metrics)}
\label{app:two-metric}
 
Lemma~1.3 and Propositions~1 and~2 use only the augmented relation of a
single factor, so they apply separately to
$[L_x\mid z_x]\,Q_x=[L_x^+\mid 0]$ and $[L_y\mid z_y]\,Q_y=[L_y^+\mid 0]$.
Write $T_x:=L_x^{-1}L_x^+$ and $T_y:=L_y^{-1}L_y^+$, so that
$T_x^{-1}=(L_x^+)^{-1}L_x$ and $T_y^{-\top}=L_y^\top(L_y^+)^{-\top}$, and
let
\[
  \widehat{A}=\begin{bmatrix} A & 0\\ 0 & 0\end{bmatrix}
  \in\mathbb{R}^{(r_x+1)\times(r_y+1)},\qquad A=L_x^{-1}ML_y^{-\top}.
\]
 
\paragraph{Step 1: left propagation in the metric $G_x$.}
Write $\widehat{A}=\begin{bmatrix}X\\0\end{bmatrix}$ with
$X:=[A\;\;0]\in\mathbb{R}^{r_x\times(r_y+1)}$. Proposition~1 with $Q=Q_x$
shows that the first $r_x$ rows of $Q_x^\top\widehat{A}$ are
$[\,T_x^{-1}A\;\;0\,]$.
 
\paragraph{Step 2: right propagation in the metric $G_y$.}
Right multiplication by $Q_y$ acts on each row separately, so the first
$r_x$ rows of $Q_x^\top\widehat{A}\,Q_y$ are $[\,T_x^{-1}A\;\;0\,]\,Q_y$.
Proposition~2 with $Q=Q_y$ and $Y:=T_x^{-1}A\in\mathbb{R}^{r_x\times r_y}$
shows that the first $r_y$ columns of this row block are
$T_x^{-1}AT_y^{-\top}$. Hence
\[
  \mathrm{TL}_{r_x,r_y}\big(Q_x^\top\widehat{A}\,Q_y\big)
  =T_x^{-1}AT_y^{-\top}.
\]
 
\paragraph{Step 3: substitution of the whitening.}
\[
  T_x^{-1}AT_y^{-\top}
  =(L_x^+)^{-1}L_x\,L_x^{-1}ML_y^{-\top}\,L_y^\top(L_y^+)^{-\top}
  =(L_x^+)^{-1}M(L_y^+)^{-\top}.
\]
Taking $L_x=L_y$ and $z_x=z_y$, so that $Q_x=Q_y$, recovers Theorem~1.
 
\paragraph{Cost.}
The left sweep applies $r_x$ rotations, each mixing two rows of length
$r_y+1$, and the right sweep applies $r_y$ rotations, each mixing two
columns of length $r_x+1$. With the count of Section~A.7 this is
$6r_x(r_y+1)+6r_y(r_x+1)=12r_xr_y+6(r_x+r_y)=O(r_xr_y)$ flops. The two
Cholesky updates add $3r_x(r_x+1)+3r_y(r_y+1)$ flops, so a full step
costs $O(r_x^2+r_y^2+r_xr_y)$.

\section{Stability, Error Propagation, and Refactorization}
\label{app:stability}

In this appendix we make the stability claims from
Section~\ref{sec:methods:theorem} fully precise.
We work in the spectral norm throughout.

\subsection{Floating-point model and standard Givens facts}
\label{app:stability:fp}

We adopt the standard floating-point model with unit roundoff $u$:
for each elementary operation $\circ\in\{+,-,\times,/\}$,
\[
\fl(a\circ b) = (a\circ b)(1+\delta),
\qquad |\delta|\le u,
\]
provided underflow/overflow does not occur.
For a chain of $k$ such operations we use the standard shorthand
\[
\gamma_k := \frac{ku}{1-ku},
\qquad ku<1.
\]
Then products such as
\[
\prod_{j=1}^k (1+\delta_j) = 1+\theta_k,
\qquad |\theta_k|\le \gamma_k,
\]
are bounded in the usual way.

We also use two standard facts about Givens rotations.

\paragraph{Fact 1: one computed Givens rotation is accurate to first order in $u$.}
A stable routine for constructing a Givens rotation returns
$(\widehat c_k,\widehat s_k)$ satisfying
\[
\widehat c_k^2+\widehat s_k^2 = 1+O(u),
\qquad
|\widehat c_k-c_k|+|\widehat s_k-s_k| = O(u),
\]
with implementation-dependent constants.
Equivalently, if $\widetilde Q_k$ denotes the exact orthogonal rotation built
from $(\widehat c_k,\widehat s_k)$, then
\[
\|\widetilde Q_k-Q_k\|_2 \le c_G u
\]
for some modest constant $c_G$ independent of $r$.

\paragraph{Fact 2: the error in a product of such rotations grows at most linearly.}
Let
\[
Q = Q_1Q_2\cdots Q_r,
\qquad
\widetilde Q = \widetilde Q_1\widetilde Q_2\cdots \widetilde Q_r,
\]
where each $\widetilde Q_k$ is the exact orthogonal rotation associated with
the computed pair $(\widehat c_k,\widehat s_k)$.
Then a telescoping expansion gives
\begin{align*}
\widetilde Q - Q
&=
(\widetilde Q_1-Q_1)\widetilde Q_2\cdots\widetilde Q_r
+
Q_1(\widetilde Q_2-Q_2)\widetilde Q_3\cdots\widetilde Q_r\\
&\qquad + \cdots +
Q_1\cdots Q_{r-1}(\widetilde Q_r-Q_r).
\end{align*}
Taking norms and using $\|Q_k\|_2=\|\widetilde Q_k\|_2=1$ yields
\[
\|\widetilde Q-Q\|_2
\le
\sum_{k=1}^r \|\widetilde Q_k-Q_k\|_2
\le c_G r u.
\]
Thus
\[
\varepsilon_Q := \|\widetilde Q-Q\|_2 = O(ru).
\]

The later theorems are stated in terms of an abstract bound
$\|\widetilde Q-Q\|_2\le \varepsilon_Q$.
The discussion above explains why this assumption is the natural outcome
of a stable floating-point Givens implementation.
This is the only point where floating-point specifics enter the analysis;
after that, the proofs are purely norm inequalities.

\subsection{Per-step error bound in the transported core}
\label{app:stability:core}

We now prove the per-step perturbation bound claimed in the main text.

\begin{theorem}\label{thm:per-step}
Let
\[
\widehat{A}_w
=
\begin{bmatrix}
A_w & 0\\
0 & 0
\end{bmatrix},
\qquad
C := \TL_r(Q^\top \widehat{A}_w Q),
\qquad
\widetilde C := \TL_r(\widetilde Q^\top \widehat{A}_w \widetilde Q).
\]
Assume
\[
\|\widetilde Q-Q\|_2 \le \varepsilon_Q.
\]
Then
\[
\|\widetilde C - C\|_2
\le
(2\varepsilon_Q+\varepsilon_Q^2)\Vert A_w\Vert_2.
\]
\end{theorem}

\begin{proof}
Let
\[
E := \widetilde Q - Q,
\qquad \|E\|_2\le \varepsilon_Q.
\]
Then
\[
\widetilde Q = Q+E.
\]
Expanding,
\begin{align*}
\widetilde Q^\top \widehat{A}_w \widetilde Q
-
Q^\top \widehat{A}_w Q
&=
(Q+E)^\top \widehat{A}_w (Q+E) - Q^\top \widehat{A}_w Q\\
&=
E^\top \widehat{A}_w Q
+
Q^\top \widehat{A}_w E
+
E^\top \widehat{A}_w E.
\end{align*}
Applying $\TL_r$ and using $\|\TL_r(Y)\|_2\le \|Y\|_2$,
\[
\|\widetilde C-C\|_2
\le
\|E^\top \widehat{A}_w Q\|_2
+
\|Q^\top \widehat{A}_w E\|_2
+
\|E^\top \widehat{A}_w E\|_2.
\]
Now use submultiplicativity and $\|Q\|_2=1$:
\begin{align*}
\|E^\top \widehat{A}_w Q\|_2
&\le \|E\|_2\,\|\widehat{A}_w\|_2\,\|Q\|_2
\le \varepsilon_Q \|\widehat{A}_w\|_2,\\
\|Q^\top \widehat{A}_w E\|_2
&\le \|Q\|_2\,\|\widehat{A}_w\|_2\,\|E\|_2
\le \varepsilon_Q \|\widehat{A}_w\|_2,\\
\|E^\top \widehat{A}_w E\|_2
&\le \|E\|_2^2 \|\widehat{A}_w\|_2
\le \varepsilon_Q^2 \|\widehat{A}_w\|_2.
\end{align*}
Therefore
\[
\|\widetilde C-C\|_2
\le
(2\varepsilon_Q+\varepsilon_Q^2)\|\widehat{A}_w\|_2.
\]
Finally, $\widehat{A}_w$ has the same nonzero singular values as $A_w$, so
\[
\|\widehat{A}_w\|_2 = \|A_w\|_2.
\]
Substituting yields
\[
\|\widetilde C-C\|_2
\le
(2\varepsilon_Q+\varepsilon_Q^2)\|A_w\|_2.
\]
\end{proof}
To first order in $u$, and using $\varepsilon_Q=O(ru)$ from the previous
subsection, this shows that the transported core incurs a per-step error of
order
\[
O(ru)\Vert A_w\Vert_2.
\]
\begin{lemma}[Under Cumulative Statistics]
    Suppose $G$ and $M$ admit the matrix representation
\[
G=\sum_{t=1}^Tz_tz_t^\top=ZZ^\top,\ M=\sum_{t=1}^{T-1} z_{t+1}z_t^\top = ZZ'^\top,
\]
where $Z=(z_1,\dots, z_T)$ and $Z'=(z_0,z_1,\dots,z_{T-1})$ with $z_0=0$. Let $L$ be the Cholesky factor of $G$ and let
\[
A_w=L^{-1} M L^{-\top}.
\]
Then 
\[
\Vert A_w\Vert_2\leq 1.
\]
\end{lemma}
\begin{proof}
We use the fact that $\Vert A_w\Vert_2\leq 1 \iff A_w^\top A_w\preceq I$ with respect to the Loewner partial order. Hence
\begin{align*}
    A_w^\top A_w&=(L^{-1}M L^{-\top})^\top (L^{-1}M L^{-\top})\\
    &=L^{-1}M^\top (L^{-\top}L^{-1})ML^{-\top}\\
    &=L^{-1}(ZZ'^\top)^\top(LL^\top)^{-1}(ZZ'^\top)L^{-\top}\\
    &=L^{-1}(ZZ'^\top)^\top(ZZ^\top)^{-1}(ZZ'^\top)L^{-\top}\\
    &=L^{-1}Z'(Z^\top(ZZ^\top)^{-1}Z)Z'^\top L^{-\top}.
\end{align*}
Set $P=(Z^\top(ZZ^\top)^{-1}Z)$.
Notice that $P$ is an orthogonal projection matrix: that is, $P^\top=P$ and $P^2=P$. Hence, we have $P\preceq I$.
At this point, we can bound
\begin{align*}
    A_w^\top A_w&= L^{-1}Z'PZ'^\top L^{-\top}\\
    &\preceq L^{-1}Z'Z'^\top L^{-\top}\\
    &=L^{-1}G_\mathrm{prev} L^{-\top}.
\end{align*}
Now we show $G_\mathrm{prev}\preceq G$.
Recall that $G=G_\mathrm{prev}+z_Tz_T^\top$ for a rank-1 update at time $T$. It suffices to show that $G-G_\mathrm{prev}\succeq 0$, which is true as 
\[
G-G_\mathrm{prev}=G_\mathrm{prev}+z_Tz_T^\top-G_\mathrm{prev}=z_Tz_T^\top\succeq 0.
\]
Finally,
\begin{align*}
    A^\top_wA_w&\preceq L^{-1}G_\mathrm{prev}L^{-\top}\\
    &\preceq L^{-1} GL^{-\top}\\
    &=L^{-1}(LL^\top )L^{-\top}\\
    &=I.
\end{align*}
Hence $A_w^\top A_w\preceq I$, thus $\Vert A_w\Vert_2\leq 1$.
\end{proof}
In these circumstances, the transported core incurs a per-step error of
order
\[
O(ru),
\] 
since we can conclude that
\[
\|\widetilde C-C\|_2
\le
(2\varepsilon_Q+\varepsilon_Q^2).
\]

\begin{lemma}[$\|A_w\|_2 \le 1$ under damped-curvature accumulation]
\label{lem:Aw-bound-curvature}
Suppose $G = \lambda I + S$ with $S \succeq 0$ and $\lambda > 0$, and $M = S$.
Let $L$ be the Cholesky factor of $G$ and $A_w = L^{-1} M L^{-\top}$.
Then $0 \preceq A_w \preceq I$, so $\|A_w\|_2 \le 1$ and the bound of
Theorem~\ref{thm:per-step} continues to hold.
\end{lemma}

\begin{proof}
We compute
\begin{align*}
    A_w &= L^{-1}(G - \lambda I)L^{-\top} \\
        &= L^{-1} G L^{-\top} - \lambda\, L^{-1} L^{-\top} \\
        &= I - \lambda\, G^{-1},
\end{align*}
where the last equality uses 
\[L^{-1}GL^{-\top} = L^{-1}(LL^\top)L^{-\top} = I\]
and \[L^{-1}L^{-\top} = (LL^\top)^{-1} = G^{-1}.\]
Since $G \succeq \lambda I$, we have $\lambda G^{-1} \preceq I$,
hence $0 \preceq A_w \preceq I$ and $\|A_w\|_2 \le 1$.
\end{proof}

%The bound is sharp at the level of first-order perturbation theory:
%the linear term comes from the two mixed products
%$E^\top\widehat{A}_wQ$ and $Q^\top\widehat{A}_wE$,
%while the quadratic term is higher order.

\subsection{Bound on the rank-1 correction}
\label{app:stability:rank1}

We now control the correction term
\[
v_zv_w^\top,
\qquad
v_z=(L^+)^{-1}z,\quad
v_w=(L^+)^{-1}w
\]
in terms of the scores
\[
\tau_z:=z^\top G^{-1} z,
\qquad
\tau_w:=w^\top G^{-1} w.
\]
\begin{theorem}
Assume that, along the update sequence, $G_t$ stays uniformly positive definite.
Then, for every update,
\[
\|v_zv_w^\top\|_2 \le \sqrt{\tau_w}.
\]
In particular, if $\tau_w\leq 1$, then $\Vert v_zv_w^\top\Vert_2\leq 1$.
\end{theorem}

\begin{proof}
We first control $\Vert v_z\Vert_2=\|(L^+)^{-1}z\|_2$.
Since 
\[
\Vert v_z\Vert_2^2=v_z^\top v_z,
\]
we have 
\begin{align*}
    v_z^\top v_z&=((L^+)^{-1}z)^\top((L^+)^{-1}z)\\
    &=z^\top(L^+(L^+)^\top)^{-1}z\\
    &=z^\top(G^+)^{-1}z\\
    &=z^\top (G+zz^\top)^{-1}z.
\end{align*}
Using the Sherman-Morrison formula on $(G+zz^\top)^{-1}$ yields
\[
z^\top (G+zz^\top)^{-1} z=z^\top\left(G^{-1}-\frac{G^{-1}zz^\top G^{-1}}{1+z^\top G^{-1}z}\right)z.
\]
In particular, we can write 
\[
z^\top\left(G^{-1}-\frac{G^{-1}zz^\top G^{-1}}{1+z^\top G^{-1}z}\right)z=\frac{z^\top G^{-1}z}{1+z^\top G^{-1}z}=\frac{\tau_z}{1+\tau_z}.
\]
Since $G^{-1}\succ 0$, we conclude that \[\Vert v_z\Vert _2^2\leq 1\implies \Vert v_z\Vert_2\leq 1,\] where the bound is exact only in the limit $\tau_z\to\infty$. Next, we control $\Vert v_w\Vert_2=\Vert(L^+)^{-1}w\Vert_2$. A similar argument on $\Vert v_w\Vert_2^2=v_w^\top v_w$ yields
\[
v_w^\top v_w=w^\top (G+zz^\top )^{-1}w.
\]
Applying Sherman-Morrison to the above results in
\[
 w^\top (G+zz^\top )^{-1}w=w^\top G^{-1}w-\frac{(w^\top G^{-1}z)^2}{1+z^\top G^{-1}z}.
\]
Notice that the fraction $\frac{(w^\top G^{-1}z)^2}{1+z^\top G^{-1}z}$ is always non-negative: the numerator is trivially non-negative, and the denominator is greater than 1 since $G^{-1}\succ 0$. Thus 
\[
v_w^\top v_w\leq w^\top G^{-1}w=\tau_w.
\]
Finally, for a rank-1 outer product,
\[
\Vert ab^\top\Vert_2=\Vert a\Vert_2\Vert b\Vert_2.
\]
Hence
\[
\Vert v_zv_w^\top\Vert_2=\Vert v_z\Vert_2\Vert v_w\Vert_2\leq \sqrt{\tau_w}.
\]
\end{proof}

This bound is the natural conditioning statement for the correction term:
as long as the Gram matrix stays uniformly positive definite, the whitening
map induced by $(L^+)^{-1}$ cannot blow up vectors by more than $\sqrt{\tau_w}$.
\begin{lemma}[Bound under cumulative statistics]
Suppose 
\[
G_t=\sum_{i=1}^t z_iz_i^\top
\]
for $z_1,\dots z_t\in\mathbb R^r$ and that $G_t\succ 0$. Then, for every $1\leq i\leq t$,
\[z_i^\top G_t^{-1}z_i\leq 1.\]
For the particular update 
\[
M^+=M+z_{t+1}z_t^\top
\]
arising in streaming SVGP, the choice $w=z_t$ satisfies $\tau_w\leq 1$, therefore
\[\Vert v_zv_w^\top\Vert_2\leq 1.\]
\end{lemma}
\begin{proof}
Let $Z_t = (z_1,\dots,z_t) \in \mathbb{R}^{r \times t}$ so $G_t = Z_t Z_t^\top$. Set
\[
P_t := Z_t^\top (Z_t Z_t^\top)^{-1} Z_t = Z_t^\top G_t^{-1} Z_t \in \mathbb{R}^{t \times t}.
\]
It is not hard to verify that $P_t$ is an orthogonal projection. Therefore, $P_t \preceq I$. Hence for every $i \le t$,
\[
z_i^\top G_t^{-1} z_i = e_i^\top P_t e_i \le 1.
\]
\end{proof}

\subsection{The update map is exactly 1-Lipschitz in exact arithmetic}
\label{app:stability:lipschitz}

The main text informally referred to an update map with Lipschitz constant
``near $1$.''
In fact, the exact map is \emph{exactly} $1$-Lipschitz in spectral norm.
This removes the only potentially vague step in the drift argument.

For fixed step data $(L_t,z_t,w_t)$, let $Q_t$ be the associated augmented
Cholesky orthogonal factor and define
\[
R_t := v_{z,t}v_{w,t}^\top,
\qquad
v_{z,t}=(L_{t+1})^{-1}z_t,
\qquad
v_{w,t}=(L_{t+1})^{-1}w_t.
\]
Define the exact one-step update map
\[
\Phi_t(A)
:=
\TL_r\!\left(
Q_t^\top
\begin{bmatrix}
A & 0\\
0 & 0
\end{bmatrix}
Q_t
\right)
+
R_t.
\]
The dependence on the current operator is affine: the rank-$1$ term $R_t$
does not depend on $A$.

\begin{proposition}
For every fixed $t$ and every $A,B\in \mathbb{R}^{r\times r}$,
\[
\|\Phi_t(A)-\Phi_t(B)\|_2 \le \|A-B\|_2.
\]
Hence the exact update map is $1$-Lipschitz in the spectral norm.
\end{proposition}

\begin{proof}
By cancellation of the affine term,
\[
\Phi_t(A)-\Phi_t(B)
=
\TL_r\!\left(
Q_t^\top
\begin{bmatrix}
A-B & 0\\
0 & 0
\end{bmatrix}
Q_t
\right).
\]
Therefore,
\begin{align*}
\|\Phi_t(A)-\Phi_t(B)\|_2
&\le
\left\|
Q_t^\top
\begin{bmatrix}
A-B & 0\\
0 & 0
\end{bmatrix}
Q_t
\right\|_2\\
&=
\left\|
\begin{bmatrix}
A-B & 0\\
0 & 0
\end{bmatrix}
\right\|_2
\qquad\text{(orthogonal similarity preserves $\|\cdot\|_2$)}\\
&=
\|A-B\|_2.
\end{align*}
\end{proof}

Thus, in exact arithmetic, prior errors are not amplified at all by the
transport map.

We can also state the corresponding numerical bound.

\begin{proposition}
Define the implemented transport map
\[
\widetilde\Phi_t(A)
:=
\TL_r\!\left(
\widetilde Q_t^\top
\begin{bmatrix}
A & 0\\
0 & 0
\end{bmatrix}
\widetilde Q_t
\right)
+
\widetilde R_t,
\]
where $\widetilde R_t$ is any additive term independent of $A$.
If
\[
\|\widetilde Q_t-Q_t\|_2 \le \varepsilon_{Q,t},
\]
then
\[
\|\widetilde\Phi_t(A)-\widetilde\Phi_t(B)\|_2
\le
(1+\varepsilon_{Q,t})^2\|A-B\|_2.
\]
\end{proposition}

\begin{proof}
The additive term $\widetilde R_t$ cancels, so
\[
\widetilde\Phi_t(A)-\widetilde\Phi_t(B)
=
\TL_r\!\left(
\widetilde Q_t^\top
\begin{bmatrix}
A-B & 0\\
0 & 0
\end{bmatrix}
\widetilde Q_t
\right).
\]
Hence
\begin{align*}
\|\widetilde\Phi_t(A)-\widetilde\Phi_t(B)\|_2
&\le
\|\widetilde Q_t\|_2^2
\left\|
\begin{bmatrix}
A-B & 0\\
0 & 0
\end{bmatrix}
\right\|_2\\
&=
\|\widetilde Q_t\|_2^2 \|A-B\|_2.
\end{align*}
Finally,
\[
\|\widetilde Q_t\|_2
\le
\|Q_t\|_2 + \|\widetilde Q_t-Q_t\|_2
\le
1+\varepsilon_{Q,t},
\]
since $\|Q_t\|_2=1$.
Substituting gives the result.
\end{proof}

So the exact map is exactly $1$-Lipschitz, while the implemented map is
$1+O(\varepsilon_{Q,t})$-Lipschitz.
This is the precise version of the heuristic statement in the main text.

\subsection{Accumulated drift}
\label{app:stability:drift}

We now quantify long-run error growth.

Assign the manifold $\mathrm{SPD}(r)$ with the metric $d$. Let the exact iterates satisfy \[A_{t+1} = \Phi_t(A_t)\] and let the computed iterates satisfy \[ \tilde A_{t+1} = \tilde \Phi_{t}(\tilde A_t) \]
Define the error \[e_t = d(\tilde A_t,A_t)\]
Assume that each numerical step has a uniform local defect bound
\[\sup_{X \in \mathbb R^{r \times r}} d(\tilde \Phi_t(X),\Phi_t(X)) \leq \delta_t \leq \delta\]
The following theorem demonstrates that the long-run error growth is constant in the NGD case.
\begin{theorem}[Constant drift for a contractive update]\label{thm:drift}
Assume the exact NGD iterate $A^\star$ is a locally asymptotically stable fixed point, and there exists a neighborhood $\mathcal U$ of $A^\star$ such that for all $X,Y\in\mathcal U$,
$$d(\Phi_t(X),\Phi_t(Y)) \le \rho_t d(X,Y), \qquad \rho_t \le \rho < 1$$

If the numerical defect satisfies
$\sup_{X\in\mathcal U} d(\widetilde\Phi_t(X),\Phi_t(X)) \le \delta_t$,

and the iterates remain in $\mathcal U$, then
 $$e_n \le \sum_{t=0}^{n-1}\delta_t \prod_{j=t+1}^{n-1}\rho_j \le \frac{\delta}{1-\rho}$$
And so the drift is $O(1)$.
\begin{proof}
    Note that \[e_{t+1} = d(\tilde A_{t+1},A_{t+1}) = d(\tilde \Phi_t(\tilde A_t), \Phi_t(A_t))\]
    \[\leq d(\tilde \Phi_t(\tilde A_t), \Phi_t(\tilde A_t))+d(\Phi_t(\tilde A_t),\Phi_t(A_t))\]
    \[\leq \delta_t+\rho_t d(\tilde A_t,A_t)=\delta_t + \rho_t e_t\]
    And therefore, iterating from $e_n$ to $e_0$, \[e_{n} \le \delta_{n-1}+\rho_{n-1} \delta_{n-2}+ \rho_{n-1}\rho_{n-2}\delta_{n-3}+\dots + e_0 \prod_{i=0}^{n-1} \rho_i\]
    And therefore \[e_n \leq \sum_{t=0}^{n-1} \delta_t \prod_{j=t+1}^{n-1}\rho_j\]
    Now, bounding the $\rho_j$ above by $\rho$ and the $\delta_t$ above by $\delta$, we get \[e_n \le \delta \sum_{t=0}^{n-1}\rho^{n-1-t} = \delta \sum_{k=0}^{n-1} \rho^k \leq \delta \frac{1}{1-\rho} \]
    by bounding above by the infinite geometric sequence. 
\end{proof}
\end{theorem}

For completeness, here is the more general statement that matches the
heuristic formulation.

\begin{theorem}[Drift with a Lipschitz constant near $1$]
Assume instead that
\[
\|\Phi_t(A)-\Phi_t(B)\|_2 \le \kappa_t\|A-B\|_2,
\qquad
\kappa_t\le 1+\eta,
\]
and still
\[
\sup_X \|\widetilde\Phi_t(X)-\Phi_t(X)\|_2 \le \delta.
\]
Then
\[
\|e_n\|_2
\le
\delta\sum_{j=0}^{n-1}(1+\eta)^j
=
\delta\,\frac{(1+\eta)^n-1}{\eta}
\qquad (\eta>0),
\]
with the limiting case $\|e_n\|_2\le n\delta$ when $\eta=0$.
For $n\eta\ll 1$,
\[
\|e_n\|_2 = n\delta + O(\eta n^2\delta).
\]
\end{theorem}

\begin{proof}
From the same decomposition as above,
\[
\|e_{t+1}\|_2 \le \delta + \kappa_t\|e_t\|_2
\le \delta + (1+\eta)\|e_t\|_2.
\]
Iterating this scalar recurrence gives
\[
\|e_n\|_2
\le
\delta\sum_{j=0}^{n-1}(1+\eta)^j.
\]
The geometric-series formula yields the result.
The first-order expansion for small $\eta$ follows from
\[
(1+\eta)^n = 1+n\eta+O(\eta^2 n^2).
\]
\end{proof}

So the long-run behavior is completely explicit:
exact arithmetic gives a nonexpansive map,
while finite precision perturbs it to a map with constant $1+O(u)$.

%----------------------------------------------------------------------
\subsection{Periodic refactorization and amortized complexity}
\label{app:stability:refactorization}

The drift bound above immediately motivates periodic refactorization.

Suppose that after every $N$ incremental updates we discard the transported
factor/core pair and recompute from scratch:
\begin{enumerate}
\item form the current Gram matrix $G_t$ and compute its Cholesky factor
      $L_t$;
\item whiten the current operator from scratch to obtain
      $A_{w,t} = L_t^{-1}M_tL_t^{-\top}$.
\end{enumerate}
This reset drives the accumulated drift back to the new baseline rounding
level, so the error never has time to grow beyond the error accumulated
within one block of $N$ updates.

\paragraph{Error between refactorizations.}
If the exact map is $1$-Lipschitz and the local defect is bounded by $\delta$,
then after at most $N$ updates since the last reset,
\[
\|e\|_2 \le N\delta.
\]
If one prefers the more general near-$1$ model with
$\kappa\le 1+\eta$, then
\[
\|e\|_2 \le \delta\,\frac{(1+\eta)^N-1}{\eta}.
\]
Therefore, to enforce a target tolerance $\tau$, one may choose
\[
N \le \tau/\delta
\]
in the exact nonexpansive model, or the corresponding geometric-series
criterion in the perturbed model.

\paragraph{Cost of one refactorization.}
A full reset requires:
\begin{itemize}
\item a Cholesky factorization of an $r\times r$ SPD matrix, costing $O(r^3)$;
\item recomputation of the whitened operator
      $A_w=L^{-1}ML^{-\top}$, which can be done by two triangular solves
      with matrix right-hand sides, also costing $O(r^3)$.
\end{itemize}
Hence one refactorization costs
\[
O(r^3).
\]

\paragraph{Amortized cost.}
Let $K$ be the total number of online updates.
Suppose each incremental update costs at most $c_2 r^2$ flops and each
refactorization costs at most $c_3 r^3$ flops.
If a refactorization is performed every $N$ steps, the total cost is bounded by
\[
K c_2 r^2 + \left\lceil \frac{K}{N}\right\rceil c_3 r^3.
\]
Dividing by $K$ gives the amortized per-step cost
\[
c_2 r^2
+
\frac{c_3 r^3}{N}
+
O\!\left(\frac{r^3}{K}\right).
\]
For long runs ($K\gg N$), this becomes
\[
O(r^2) + O(r^3/N).
\]

This proves the complexity statement in the main text.

\paragraph{Interpretation.}
The parameter $N$ interpolates between two extremes:
\begin{itemize}
\item $N=\infty$: no resets, cheapest arithmetic per step, but unbounded
      linear drift;
\item $N=1$: full recomputation every step, minimal drift, but $O(r^3)$ cost.
\end{itemize}
Choosing $N$ proportional to the acceptable drift budget gives the desired
tradeoff.
For example, if $N\asymp r$, then
\[
O(r^2) + O(r^3/N) = O(r^2),
\]
so one can retain quadratic amortized complexity while still performing
regular resets to control long-run numerical error.

%----------------------------------------------------------------------
\subsection{Runtime Guards}\label{app:stability:guards}

Since the bounds of Sections~\ref{app:stability:core}--\ref{app:stability:refactorization}
control the per-step defect $\delta$ but do not certify a given floating-point
precision when $G$ is nearly singular, we stress-tested positive
updates and signed downdates at condition numbers $\kappa_2(G)$ up to $10^8$
(built with near-duplicate points), against the predeclared limits of
Table~\ref{tab:stress}. FP32 is inadequate for both methods in this regime. On
the worst trajectory ($\kappa_2(G)\approx5.7\times10^{7}$), the unguarded FP32
update reached a backward residual of about $6\times10^{-2}$, against about
$8\times10^{-3}$ for a fresh FP32 refactorization. 
All workloads here are synthetic: positive-update
trajectories use SPD matrices $G=Q\Lambda Q^\top$ with a random orthogonal $Q$
and log-spaced eigenvalues giving $\kappa_2(G)\in\{10^2,10^4,10^6,10^8\}$.
Kernel trajectories use RBF Gram matrices (lengthscale $0.4$, diagonal jitter
$10^{-6}$) of $r=128$ points drawn uniformly in $[0,1]^3$, in which one point in
eight is replaced by a copy of another point displaced by a distance
$\delta\in\{10^{-1},10^{-2},\dots,10^{-6}\}$.

\begin{table}[h]
  \centering
  \caption{Predeclared stress-test limits and observed maxima for $\kappa_2(G)$ up to $10^8$.}
  \label{tab:stress}
  \smallskip
  \begin{tabular}{lccc}
    \toprule
    Criterion & Limit & Observed maximum & Result \\
    \midrule
    Positive/kernel trajectories complete & 640/640 & 640/640 & pass \\
    FP32 backward residual & $5.0\times10^{-4}$ & $6.04\times10^{-2}$ & fail \\
    FP64 backward residual & $1.0\times10^{-10}$ & $1.29\times10^{-10}$ & fail \\
    Requested FP64 downdates complete & 400/400 & 400/400 & pass \\
    Guarded downdates complete & 800/800 & 800/800 & pass \\
    Guarded FP32 $A_w$ error & $10^{-3}$ & $2.83\times10^{-6}$ & pass \\
    Guarded FP64 $A_w$ error & $10^{-10}$ & $7.21\times10^{-15}$ & pass \\
    \bottomrule
  \end{tabular}
\end{table}

\paragraph{Pre-downdate guard.}
Before a downdate $G\leftarrow G-zz^\top$, compute the downdate leverage
$\tau=\|L^{-1}z\|_2^2$ of Appendix~\ref{app:proofs:downdates}, which costs one
triangular solve. Because the downdate is admissible exactly when $\tau<1$ and
its transport amplifies existing error by up to $(1-\tau)^{-1}$
(Appendix~\ref{app:proofs:downdates}, one-step downdate amplification), a leverage near one
triggers rejection, damping, or refactorization under the downdate policy at
the end of Appendix~\ref{app:proofs:downdates}.

\paragraph{Post-update guard.}
After each update, an $8$-column sketch matrix $\Omega\in\mathbb{R}^{r\times 8}$
monitors the relative operator residual
\[
  \widehat\rho
  :=
  \frac{\|(L A_w L^\top - M)\,\Omega\|_F}{\|M\Omega\|_F},
\]
which vanishes in exact arithmetic because $A_w=L^{-1}ML^{-\top}$. Forming
$L\bigl(A_w(L^\top\Omega)\bigr)$ and $M\Omega$ costs $O(r^2)$ for a fixed sketch
width, so the guard preserves the per-step complexity. In FP32,
$\widehat\rho>2.5\times10^{-4}$ promotes the state to FP64 and re-whitens it.
% TODO(Person C): name the sketch distribution and the FP64 trigger; the rebuttal states neither.

\paragraph{Results.}
Over 48{,}480 stress-grid operations, the policy left 48{,}270 healthy updates
unchanged, promoted 64 failing trajectories to FP64, and refreshed 146 FP64
states. Every final error stayed within its limit with no false negatives.
\section{Extensions and Backward-Pass Identities}

Using {\ref{app:proofs:double}} and {\ref{app:proofs:givens}}, we construct a full rank 1 operator 

\subsection{Full rank-1 operator update}

Suppose the operator is also updated by
\[
    M^+ = M+zw^\top .
\]
Then
\[
\begin{aligned}
    A_{\rm w}^+
    &=
    (L^+)^{-1}M^+(L^+)^{-\top}\\
    &=
    (L^+)^{-1}(M+zw^\top)(L^+)^{-\top}\\
    &=
    (L^+)^{-1}M(L^+)^{-\top}
    +
    (L^+)^{-1}z\,w^\top(L^+)^{-\top}.
\end{aligned}
\]
Define
\[
    v_z=(L^+)^{-1}z,
    \qquad
    v_w=(L^+)^{-1}w.
\]
Then
\[
    w^\top(L^+)^{-\top}
    =
    \bigl((L^+)^{-1}w\bigr)^\top
    =
    v_w^\top,
\]
and hence
\[
    \boxed{
    A_{\rm w}^+
    =
    \operatorname{TL}_r(Q^\top \widehat A_{\rm w} Q)
    +
    v_zv_w^\top .
    }
\]
The vector \(v_w\) is obtained by one triangular solve with \(L^+\). The vector
\(v_z\) is obtained for free from the Givens rotations, as shown next.

\subsection{Free recovery of \texorpdfstring{$v_z=(L^+)^{-1}z$}{vz = inverse(Lplus) z}}

From the augmented identity,
\[
    [\,L\;\;z\,]=[\,L^+\;\;0\,]Q^\top .
\]
Multiplying by the final coordinate vector \(e_{r+1}\in\mathbb{R}^{r+1}\) gives
\[
    [\,L\;\;z\,]e_{r+1}
    =
    [\,L^+\;\;0\,]Q^\top e_{r+1}.
\]
The left-hand side is \(z\). Write
\[
    Q^\top e_{r+1}
    =
    \begin{bmatrix}
        v\\
        \eta
    \end{bmatrix},
    \qquad
    v\in\mathbb{R}^r,
    \quad
    \eta\in\mathbb{R}.
\]
Then
\[
    z
    =
    [\,L^+\;\;0\,]
    \begin{bmatrix}
        v\\
        \eta
    \end{bmatrix}
    =
    L^+v.
\]
Therefore
\[
    v=(L^+)^{-1}z.
\]
Thus the top \(r\) entries of \(Q^\top e_{r+1}\) are exactly \(v_z\).

It remains to show that the scalar recurrence used in the algorithm computes
these entries. Since
\[
    Q=Q_1Q_2\cdots Q_r,
\]
we have
\[
    Q^\top = Q_r^\top Q_{r-1}^\top\cdots Q_1^\top.
\]
Define
\[
    p^{(0)}=e_{r+1},
    \qquad
    p^{(k)}=Q_k^\top p^{(k-1)},
    \qquad
    k=1,\ldots,r.
\]
Then
\[
    p^{(r)}=Q^\top e_{r+1}.
\]
The active block of \(Q_k^\top\) is
\[
    Q_k^\top[\{k,r+1\},\{k,r+1\}]
    =
    \begin{bmatrix}
        c_k & s_k\\
        -s_k & c_k
    \end{bmatrix}.
\]
Before step \(k\), coordinate \(k\) has not yet been touched, so
\[
    p^{(k-1)}_k=0.
\]
Let
\[
    e=p^{(k-1)}_{r+1}
\]
be the current mass in the final coordinate. Applying \(Q_k^\top\) gives
\[
    \begin{bmatrix}
        p^{(k)}_k\\
        p^{(k)}_{r+1}
    \end{bmatrix}
    =
    \begin{bmatrix}
        c_k & s_k\\
        -s_k & c_k
    \end{bmatrix}
    \begin{bmatrix}
        0\\
        e
    \end{bmatrix}
    =
    \begin{bmatrix}
        s_ke\\
        c_ke
    \end{bmatrix}.
\]
Hence the recurrence is
\[
    e\leftarrow 1,
\]
and for \(k=1,\ldots,r\),
\[
    (v_z)_k=s_ke,
    \qquad
    e\leftarrow c_ke.
\]
Equivalently,
\[
    v_z
    =
    \begin{bmatrix}
        s_1\\
        c_1s_2\\
        c_1c_2s_3\\
        \vdots\\
        \left(\prod_{j=1}^{r-1}c_j\right)s_r
    \end{bmatrix},
    \qquad
    \eta=\prod_{j=1}^r c_j.
\]
Thus \(v_z=(L^+)^{-1}z\) is recovered in \(O(r)\) time from the already
computed Givens coefficients.

\subsection{\texorpdfstring{Rank-$k$}{Rank-k} positive updates}
\label{app:rankk}

Now let
\[
    Z,W\in\mathbb{R}^{r\times k},
\]
and consider
\[
    G^+ = G+ZZ^\top,
    \qquad
    M^+ = M+ZW^\top .
\]
Let
\[
    G^+=L^+(L^+)^\top .
\]
Suppose an orthogonal transformation
\[
    Q\in\mathbb{R}^{(r+k)\times(r+k)}
\]
is constructed such that
\[
    [\,L\;\;Z\,]Q=[\,L^+\;\;0\,].
\]
The transformation \(Q\) may be represented by \(k\) sequential rank-1 Givens
sweeps, by blocked Givens rotations, or by compact Householder reflectors. The
following derivation uses only the augmented identity above.

Partition
\[
    Q=
    \begin{bmatrix}
        P & B\\
        C & D
    \end{bmatrix},
    \qquad
    P\in\mathbb{R}^{r\times r},
    \quad
    B\in\mathbb{R}^{r\times k},
    \quad
    C\in\mathbb{R}^{k\times r},
    \quad
    D\in\mathbb{R}^{k\times k}.
\]
Since \(Q\) is orthogonal,
\[
    [\,L\;\;Z\,]=[\,L^+\;\;0\,]Q^\top .
\]
Because
\[
    Q^\top=
    \begin{bmatrix}
        P^\top & C^\top\\
        B^\top & D^\top
    \end{bmatrix},
\]
we obtain
\[
\begin{aligned}
    \relax[\,L\;\;Z\,]
    &=
    [\,L^+\;\;0\,]
    \begin{bmatrix}
        P^\top & C^\top\\
        B^\top & D^\top
    \end{bmatrix}\\
    &=
    [\,L^+P^\top\;\;L^+C^\top\,].
\end{aligned}
\]
Therefore
\[
    L=L^+P^\top,
    \qquad
    Z=L^+C^\top,
\]
so
\[
    P^\top=(L^+)^{-1}L,
    \qquad
    C^\top=(L^+)^{-1}Z.
\]

Define the padded operator
\[
    \widehat A_{\rm w}
    =
    \begin{bmatrix}
        A_{\rm w} & 0\\
        0 & 0
    \end{bmatrix}
    \in\mathbb{R}^{(r+k)\times(r+k)} .
\]
Then
\[
\begin{aligned}
    Q^\top \widehat A_{\rm w} Q
    &=
    \begin{bmatrix}
        P^\top & C^\top\\
        B^\top & D^\top
    \end{bmatrix}
    \begin{bmatrix}
        A_{\rm w} & 0\\
        0 & 0
    \end{bmatrix}
    \begin{bmatrix}
        P & B\\
        C & D
    \end{bmatrix}\\
    &=
    \begin{bmatrix}
        P^\top A_{\rm w}P & P^\top A_{\rm w}B\\
        B^\top A_{\rm w}P & B^\top A_{\rm w}B
    \end{bmatrix}.
\end{aligned}
\]
Thus
\[
    \operatorname{TL}_r(Q^\top \widehat A_{\rm w}Q)
    =
    P^\top A_{\rm w}P.
\]
Substituting the whitening gives
\[
\begin{aligned}
    P^\top A_{\rm w}P
    &=
    \bigl((L^+)^{-1}L\bigr)
    \bigl(L^{-1}ML^{-\top}\bigr)
    \bigl(L^\top(L^+)^{-\top}\bigr)\\
    &=
    (L^+)^{-1}M(L^+)^{-\top}.
\end{aligned}
\]
Therefore
\[
    \boxed{
    \operatorname{TL}_r(Q^\top \widehat A_{\rm w}Q)
    =
    (L^+)^{-1}M(L^+)^{-\top}.
    }
\]

For the full rank-\(k\) operator update,
\[
\begin{aligned}
    A_{\rm w}^+
    &=
    (L^+)^{-1}(M+ZW^\top)(L^+)^{-\top}\\
    &=
    (L^+)^{-1}M(L^+)^{-\top}
    +
    (L^+)^{-1}Z\,W^\top(L^+)^{-\top}.
\end{aligned}
\]
Define
\[
    V_Z=(L^+)^{-1}Z,
    \qquad
    V_W=(L^+)^{-1}W.
\]
Then
\[
    A_{\rm w}^+
    =
    \operatorname{TL}_r(Q^\top \widehat A_{\rm w}Q)
    +
    V_ZV_W^\top.
\]
Moreover,
\[
    V_Z=C^\top.
\]
Equivalently, if
\[
    E_r=
    \begin{bmatrix}
        I_r\\
        0
    \end{bmatrix}
    \in\mathbb{R}^{(r+k)\times r},
    \qquad
    E_k=
    \begin{bmatrix}
        0\\
        I_k
    \end{bmatrix}
    \in\mathbb{R}^{(r+k)\times k},
\]
then
\[
    V_Z=E_r^\top Q^\top E_k.
\]
Indeed,
\[
\begin{aligned}
    Z
    &=
    [\,L\;\;Z\,]E_k\\
    &=
    [\,L^+\;\;0\,]Q^\top E_k\\
    &=
    L^+E_r^\top Q^\top E_k,
\end{aligned}
\]
so
\[
    E_r^\top Q^\top E_k=(L^+)^{-1}Z.
\]

\paragraph{Direct compact implementation and work.}
For the measured positive rank-$k$ implementation, set $U=L^{-1}Z$, $Y=L^{-1}W$, and let $C C^\top=I+UU^\top$ with $C$ lower triangular. Then
\[
 L^+=LC,\qquad A_w^+=C^{-1}(A_w+UY^\top)C^{-\top}.
\]
Neither $C$ nor its inverse is materialized. Treat row $i$ of $U$ as a column $u_i\in\mathbb R^k$, and define
\[
 S_i=I+\sum_{j<i}u_ju_j^\top,\quad a_i=S_i^{-1}u_i,\quad
 d_i=\sqrt{1+u_i^\top a_i},\quad q_i=a_i/d_i.
\]
A rank-one inverse recurrence updates $S_i^{-1}$. The compact coefficients satisfy $C_{ii}=d_i$, $C_{ij}=u_i^\top q_j$ for $i>j$, and
\[
 (C^{-1}X)_i=X_i/d_i-q_i^\top\sum_{j<i}u_jX_j.
\]
The factor update uses
$L^+_{ij}=d_jL_{ij}+(\sum_{\ell=j+1}^i L_{i\ell}u_\ell)^\top q_j$;
a direct rowwise right application completes the operator update without transpose/copy passes. Two reusable dense buffers and $O(rk+k^2)$ auxiliary storage suffice. The row recurrence avoids a $k\times k$ factorization, giving $O(r^2k+rk^2)$ total work. Table~\ref{tab:rankk-cpu} reports timings for this direct compact implementation.

\begin{table}[htbp]
\centering\small
\caption{Scalar arithmetic work for a full positive rank-$k$ update, counting multiplication and addition separately and division/square root as one operation. Fresh includes the $G,M$ edits, Cholesky factorization, and double-sided re-whitening. Wall-clock measurements are reported separately in Table~\ref{tab:rankk-cpu}.}
\label{tab:rankk-flops}
\begin{tabular}{@{}ll@{}}
\toprule
Path & Operation count \\
\midrule
Compact update & $14r^2k+4rk^2-3rk+5r^2+r$ \\
Fresh & $k(3r^2+r)+\frac{r(r-1)(7r+1)}3+\frac{5r^2+r}2$ \\
\bottomrule
\end{tabular}
\end{table}
The leading terms are $14r^2k+4rk^2$ and $\tfrac73r^3+3r^2k$, respectively. Keeping the leading $r^2k$ and $r^3$ terms gives the fresh-over-update work ratio $r/(6k)$ when $k\ll r$; lower-order terms and hardware effects influence performance at finite $r,k$.

\subsection{Downdates}
\label{app:proofs:downdates}

Now consider a Cholesky downdate
\[
    G^- = G-zz^\top .
\]
The necessary and sufficient positive-definiteness condition is
\[
    G-zz^\top\succ0
    \quad\Longleftrightarrow\quad
    \|L^{-1}z\|_2<1.
\]
To prove this, write
\[
    y=L^{-1}z,
    \qquad
    z=Ly.
\]
Then
\[
\begin{aligned}
    G-zz^\top
    &=
    LL^\top-Lyy^\top L^\top\\
    &=
    L(I-yy^\top)L^\top .
\end{aligned}
\]
Since \(L\) is nonsingular,
\[
    G-zz^\top\succ0
    \quad\Longleftrightarrow\quad
    I-yy^\top\succ0.
\]
The eigenvalues of \(I-yy^\top\) are \(1\) with multiplicity \(r-1\), and
\(1-\|y\|_2^2\) in the direction of \(y\). Therefore
\[
    I-yy^\top\succ0
    \quad\Longleftrightarrow\quad
    1-\|y\|_2^2>0
    \quad\Longleftrightarrow\quad
    \|L^{-1}z\|_2<1.
\]

For downdates, the augmented matrix preserves an indefinite quadratic form. Let
\[
    J=\operatorname{diag}(I_r,-1).
\]
Then
\[
    [\,L\;\;z\,]J[\,L\;\;z\,]^\top
    =
    LL^\top-zz^\top
    =
    G^-.
\]
A hyperbolic downdate constructs a \(J\)-orthogonal matrix \(H\) satisfying
\[
    [\,L\;\;z\,]H=[\,L^-\;\;0\,],
    \qquad
    HJH^\top=J,
\]
where
\[
    G^-=L^-(L^-)^\top .
\]
Let
\[
    S=H^{-1}.
\]
Then
\[
    [\,L\;\;z\,]=[\,L^-\;\;0\,]S.
\]
Partition
\[
    S=
    \begin{bmatrix}
        P & q\\
        r^\top & \gamma
    \end{bmatrix}.
\]
Then
\[
\begin{aligned}
    \relax[\,L\;\;z\,]
    &=
    [\,L^-\;\;0\,]
    \begin{bmatrix}
        P & q\\
        r^\top & \gamma
    \end{bmatrix}\\
    &=
    [\,L^-P\;\;L^-q\,].
\end{aligned}
\]
Therefore
\[
    L=L^-P,
    \qquad
    z=L^-q,
\]
and hence
\[
    P=(L^-)^{-1}L,
    \qquad
    q=(L^-)^{-1}z.
\]

Using the same padded operator
\[
    \widehat A_{\rm w}
    =
    \begin{bmatrix}
        A_{\rm w} & 0\\
        0 & 0
    \end{bmatrix},
\]
the transported downdated core is
\[
    A_{\rm core}^-
    =
    \operatorname{TL}_r(S\widehat A_{\rm w}S^\top).
\]
Indeed,
\[
\begin{aligned}
    \operatorname{TL}_r(S\widehat A_{\rm w}S^\top)
    &=
    P A_{\rm w}P^\top\\
    &=
    \bigl((L^-)^{-1}L\bigr)
    \bigl(L^{-1}ML^{-\top}\bigr)
    \bigl(L^\top(L^-)^{-\top}\bigr)\\
    &=
    (L^-)^{-1}M(L^-)^{-\top}.
\end{aligned}
\]
Thus
\[
    \boxed{
    A_{\rm core}^-
    =
    (L^-)^{-1}M(L^-)^{-\top}.
    }
\]

If the operator is also downdated,
\[
    M^- = M-zw^\top,
\]
then
\[
\begin{aligned}
    A_{\rm w}^-
    &=
    (L^-)^{-1}M^-(L^-)^{-\top}\\
    &=
    (L^-)^{-1}M(L^-)^{-\top}
    -
    (L^-)^{-1}z\,w^\top(L^-)^{-\top}.
\end{aligned}
\]
With
\[
    v_z=(L^-)^{-1}z,
    \qquad
    v_w=(L^-)^{-1}w,
\]
we obtain
\[
    \boxed{
    A_{\rm w}^- = A_{\rm core}^- - v_zv_w^\top .
    }
\]

\paragraph{Scalar hyperbolic rotation.}
At one downdate step, suppose the active row entries are \(\ell\) and \(\zeta\),
with
\[
    \ell^2>\zeta^2.
\]
Define
\[
    \rho=\sqrt{\ell^2-\zeta^2},
    \qquad
    c=\frac{\ell}{\rho},
    \qquad
    s=-\frac{\zeta}{\rho}.
\]
Then
\[
    c^2-s^2=1.
\]
The hyperbolic rotation
\[
    H_2=
    \begin{bmatrix}
        c & s\\
        s & c
    \end{bmatrix}
\]
satisfies
\[
    H_2
    \begin{bmatrix}
        1 & 0\\
        0 & -1
    \end{bmatrix}
    H_2^\top
    =
    \begin{bmatrix}
        1 & 0\\
        0 & -1
    \end{bmatrix}.
\]
Moreover,
\[
\begin{aligned}
    \relax[\,\ell\;\;\zeta\,]H_2
    &=
    [\,\ell c+\zeta s\;\;\ell s+\zeta c\,]\\
    &=
    \left[
        \frac{\ell^2-\zeta^2}{\rho}
        \;\;
        \frac{-\ell\zeta+\zeta\ell}{\rho}
    \right]\\
    &=
    [\,\rho\;\;0\,].
\end{aligned}
\]
The inverse is
\[
    H_2^{-1}
    =
    \begin{bmatrix}
        c & -s\\
        -s & c
    \end{bmatrix}.
\]
The inverse hyperbolic transformation is the one that appears in the transported
operator formula
\[
    S\widehat A_{\rm w}S^\top,
    \qquad
    S=H^{-1}.
\]

The practical obstacle for downdates is numerical conditioning. As
\[
    \|L^{-1}z\|_2 \to 1,
\]
the downdated matrix approaches the SPD boundary, the quantities
\(\sqrt{\ell^2-\zeta^2}\) become small, and the hyperbolic coefficients can
grow. A robust implementation should reject or damp downdates when
\[
    \|L^{-1}z\|_2^2 \ge 1-\varepsilon
\]
for a chosen tolerance \(\varepsilon>0\), and periodically refactorize from
scratch.

\paragraph{Leverage-controlled downdate stability.}
The preceding discussion explains why downdates are more delicate than
positive updates: the transformation is hyperbolic rather than orthogonal.
We now make this conditioning dependence explicit. Define the downdate
leverage
\[
    \tau
    :=
    z^\top G^{-1}z
    =
    \|L^{-1}z\|_2^2 .
\]
The downdate is admissible exactly when \(\tau<1\). The following result shows
that \(\tau\) also controls the Lipschitz constant of the downdate transport.

\paragraph{Proposition 1 (one-step downdate amplification).}
Let
\[
    \tau:=z^\top G^{-1}z=\|L^{-1}z\|_2^2<1.
\]
Let
\[
    P=(L^-)^{-1}L.
\]
For the exact downdate transport
\[
    \Psi(A)
    :=
    \operatorname{TL}_r(S\widehat A S^\top),
\]
where \(S=H^{-1}\) is partitioned as above, we have
\[
    \Psi(A)-\Psi(B)=P(A-B)P^\top.
\]
Consequently,
\[
    \|\Psi(A)-\Psi(B)\|_2
    \le
    \frac{1}{1-\tau}\|A-B\|_2 .
\]
In particular, if all downdates satisfy the guarded leverage condition
\[
    \tau\le \tau_{\max}<1,
\]
then each exact downdate map is Lipschitz with constant at most
\[
    \kappa_{\rm down}
    =
    \frac{1}{1-\tau_{\max}}.
\]

\paragraph{Proof.}
From the block identity established above,
\[
    \operatorname{TL}_r(S\widehat A S^\top)=PAP^\top,
    \qquad
    P=(L^-)^{-1}L.
\]
Therefore
\[
    \Psi(A)-\Psi(B)
    =
    P(A-B)P^\top,
\]
and hence
\[
    \|\Psi(A)-\Psi(B)\|_2
    \le
    \|P\|_2^2\|A-B\|_2.
\]
It remains to compute \(\|P\|_2^2\). Let
\[
    y=L^{-1}z.
\]
Then
\[
    G^- = G-zz^\top
    =
    LL^\top-Lyy^\top L^\top
    =
    L(I-yy^\top)L^\top .
\]
Therefore
\[
    (G^-)^{-1}
    =
    L^{-\top}(I-yy^\top)^{-1}L^{-1}.
\]
Using \(P=(L^-)^{-1}L\), we obtain
\[
\begin{aligned}
    P^\top P
    &=
    L^\top (L^-)^{-\top}(L^-)^{-1}L\\
    &=
    L^\top (G^-)^{-1}L\\
    &=
    L^\top L^{-\top}(I-yy^\top)^{-1}L^{-1}L\\
    &=
    (I-yy^\top)^{-1}.
\end{aligned}
\]
The matrix \(I-yy^\top\) has eigenvalues \(1\) with multiplicity \(r-1\)
and \(1-\|y\|_2^2=1-\tau\) in the direction of \(y\). Thus
\[
    (I-yy^\top)^{-1}
\]
has eigenvalues \(1\) with multiplicity \(r-1\) and
\[
    \frac{1}{1-\tau}
\]
in the direction of \(y\). Hence
\[
    \|P\|_2^2
    =
    \lambda_{\max}(P^\top P)
    =
    \frac{1}{1-\tau}.
\]
Substituting into the previous inequality gives
\[
    \|\Psi(A)-\Psi(B)\|_2
    \le
    \frac{1}{1-\tau}\|A-B\|_2.
\]
This proves the claim.
\(\square\)

For positive updates, the corresponding transport is orthogonal after
padding, so the exact map is nonexpansive in spectral norm. For downdates,
the exact map is no longer nonexpansive in general. The amplification factor
\((1-\tau)^{-1}\) is the issue: as \(\tau\to1\), the downdated
matrix approaches the SPD boundary and the transport can strongly amplify
pre-existing numerical error.

\paragraph{Proposition 2 (drift under guarded downdates).}
Let the exact iterates satisfy
\[
    A_{t+1}=\Phi_t(A_t),
\]
and let the computed iterates satisfy
\[
    \widetilde A_{t+1}=\widetilde\Phi_t(\widetilde A_t).
\]
Let
\[
    e_t=d_2(\widetilde A_t,A_t)
    :=
    \|\widetilde A_t-A_t\|_2.
\]
Assume that each numerical step has local defect
\[
    \sup_X d_2(\widetilde\Phi_t(X),\Phi_t(X))\le \delta_t.
\]
Assume positive updates are \(1\)-Lipschitz, as in Section B.4. For each
downdate step \(t\), let
\[
    \tau_t
    :=
    z_t^\top G_t^{-1}z_t
    =
    \|L_t^{-1}z_t\|_2^2,
\]
and assume the guarded condition
\[
    \tau_t\le \tau_{\max}<1.
\]
Let \(\mathcal D\) be the set of downdate indices in the current block between
refactorizations, and define the cumulative downdate leverage
\[
    \Gamma
    :=
    \sum_{t\in\mathcal D}\tau_t.
\]
Then after \(n\) updates in the block,
\[
    e_n
    \le
    \exp\!\left(\frac{\Gamma}{1-\tau_{\max}}\right)
    \sum_{t=0}^{n-1}\delta_t.
\]
In particular, if \(\delta_t\le\delta\) for all \(t\), then
\[
    e_n
    \le
    \exp\!\left(\frac{\Gamma}{1-\tau_{\max}}\right)n\delta.
\]

\paragraph{Proof.}
The same decomposition used in Section B.5 gives
\[
\begin{aligned}
    e_{t+1}
    &=
    d_2(\widetilde\Phi_t(\widetilde A_t),\Phi_t(A_t))\\
    &\le
    d_2(\widetilde\Phi_t(\widetilde A_t),\Phi_t(\widetilde A_t))
    +
    d_2(\Phi_t(\widetilde A_t),\Phi_t(A_t)).
\end{aligned}
\]
The first term is at most \(\delta_t\). The second term is controlled by the
Lipschitz constant of the exact map \(\Phi_t\). For a positive update,
Section B.4 gives Lipschitz constant \(1\). For a downdate, Proposition 1 gives
Lipschitz constant at most \((1-\tau_t)^{-1}\). Thus
\[
    e_{t+1}\le \delta_t+\kappa_t e_t,
\]
where
\[
    \kappa_t=
    \begin{cases}
        1, & \text{for a positive update},\\[3pt]
        \dfrac{1}{1-\tau_t}, & \text{for a downdate}.
    \end{cases}
\]
Iterating the scalar recurrence from \(e_0=0\) gives
\[
    e_n
    \le
    \sum_{t=0}^{n-1}
    \delta_t
    \prod_{j=t+1}^{n-1}\kappa_j.
\]
Since \(\kappa_j=1\) for positive updates, only downdates contribute to the
product. Therefore
\[
    \prod_{j=t+1}^{n-1}\kappa_j
    \le
    \prod_{j\in\mathcal D}\frac{1}{1-\tau_j}.
\]
Taking logarithms,
\[
\begin{aligned}
    \log
    \left(
        \prod_{j\in\mathcal D}\frac{1}{1-\tau_j}
    \right)
    &=
    \sum_{j\in\mathcal D} -\log(1-\tau_j).
\end{aligned}
\]
For \(0\le \tau_j\le \tau_{\max}<1\),
\[
    -\log(1-\tau_j)
    \le
    \frac{\tau_j}{1-\tau_{\max}},
\]
because the derivative of \(-\log(1-x)\) is \((1-x)^{-1}\), which is bounded
above by \((1-\tau_{\max})^{-1}\) on \([0,\tau_{\max}]\). Hence
\[
    \prod_{j\in\mathcal D}\frac{1}{1-\tau_j}
    \le
    \exp\!\left(
        \sum_{j\in\mathcal D}
        \frac{\tau_j}{1-\tau_{\max}}
    \right)
    =
    \exp\!\left(\frac{\Gamma}{1-\tau_{\max}}\right).
\]
Substituting this bound into the recurrence yields
\[
    e_n
    \le
    \exp\!\left(\frac{\Gamma}{1-\tau_{\max}}\right)
    \sum_{t=0}^{n-1}\delta_t.
\]
If \(\delta_t\le\delta\), then
\[
    e_n
    \le
    \exp\!\left(\frac{\Gamma}{1-\tau_{\max}}\right)n\delta.
\]
Proving the claim. 
\(\square\)

\paragraph{Corollary 1 (linear drift up to a constant under a leverage budget).}
Suppose that, between two full refactorizations, all downdates satisfy
\[
    \tau_t\le \tau_{\max}\le \frac12,
\]
and the cumulative downdate leverage is bounded by
\[
    \sum_{t\in\mathcal D}\tau_t\le \Gamma_0.
\]
If at most \(N\) incremental steps occur between refactorizations and
\(\delta_t\le \delta\), then
\[
    e\le e^{2\Gamma_0}N\delta.
\]
Thus guarded downdates preserve the same linear-in-\(N\) drift behavior as
positive updates, up to the constant factor \(e^{2\Gamma_0}\).

\paragraph{Proof.}
Apply Proposition 2 with \(n\le N\), \(\Gamma\le\Gamma_0\), and
\(\tau_{\max}\le 1/2\).
\(\square\)

\paragraph{Proposition 3 (size of the downdate correction).}
Let
\[
    v_z=(L^-)^{-1}z,
    \qquad
    v_w=(L^-)^{-1}w.
\]
Define
\[
    \tau_z := z^\top G^{-1}z,
    \qquad
    \tau_w := w^\top G^{-1}w,
\]
and assume \(\tau_z<1\). Then
\[
    \|v_zv_w^\top\|_2
    \le
    \frac{\sqrt{\tau_z\tau_w}}{1-\tau_z}.
\]

\paragraph{Proof.}
First,
\[
    \|v_z\|_2^2
    =
    z^\top(G^-)^{-1}z.
\]
Let \(y=L^{-1}z\), so that
\[
    G^- = L(I-yy^\top)L^\top.
\]
Then
\[
\begin{aligned}
    z^\top(G^-)^{-1}z
    &=
    y^\top(I-yy^\top)^{-1}y.
\end{aligned}
\]
Since \(y\) is the rank-one direction of \(I-yy^\top\),
\[
    (I-yy^\top)^{-1}y
    =
    \frac{1}{1-\|y\|_2^2}y.
\]
Therefore
\[
    \|v_z\|_2^2
    =
    \frac{\|y\|_2^2}{1-\|y\|_2^2}
    =
    \frac{\tau_z}{1-\tau_z}.
\]
Next,
\[
    \|v_w\|_2^2
    =
    w^\top(G^-)^{-1}w.
\]
By the Sherman--Morrison downdate identity,
\[
    (G-zz^\top)^{-1}
    =
    G^{-1}
    +
    \frac{G^{-1}zz^\top G^{-1}}{1-z^\top G^{-1}z}.
\]
Thus
\[
\begin{aligned}
    w^\top(G^-)^{-1}w
    &=
    w^\top G^{-1}w
    +
    \frac{(w^\top G^{-1}z)^2}{1-\tau_z}.
\end{aligned}
\]
By Cauchy--Schwarz in the \(G^{-1}\)-inner product,
\[
    (w^\top G^{-1}z)^2
    \le
    (w^\top G^{-1}w)(z^\top G^{-1}z)
    =
    \tau_w\tau_z.
\]
Therefore
\[
\begin{aligned}
    \|v_w\|_2^2
    &\le
    \tau_w+\frac{\tau_w\tau_z}{1-\tau_z}\\
    &=
    \frac{\tau_w}{1-\tau_z}.
\end{aligned}
\]
Finally, for a rank-one matrix,
\[
    \|v_zv_w^\top\|_2
    =
    \|v_z\|_2\|v_w\|_2.
\]
Combining the two estimates gives
\[
    \|v_zv_w^\top\|_2
    \le
    \sqrt{\frac{\tau_z}{1-\tau_z}}
    \sqrt{\frac{\tau_w}{1-\tau_z}}
    =
    \frac{\sqrt{\tau_z\tau_w}}{1-\tau_z}.
\]
This proves the claim.
\(\square\)

The propositions above suggest the following downdate policy. Before applying
a downdate \(G\leftarrow G-zz^\top\), solve
\[
    Ly=z
\]
and compute
\[
    \tau=\|y\|_2^2.
\]
If
\[
    \tau>\tau_{\max}
\]
or if the cumulative leverage since the last refactorization would exceed a
budget \(\Gamma_0\), one should reject the downdate, damp it, or trigger a full
refactorization. A damped downdate replaces
\[
    G\leftarrow G-zz^\top
\]
by
\[
    G\leftarrow G-\alpha zz^\top,
    \qquad
    0\le \alpha\le 1,
\]
for which the effective leverage is \(\alpha\tau\). Thus choosing
\[
    \alpha\le \frac{\tau_{\max}}{\tau}
\]
ensures the guarded condition \(\alpha\tau\le\tau_{\max}\).

\subsection{Mixed-sign rank-1 modifications}

It is useful to separate the sign of the metric update from the sign of the
operator update. Let
\[
    \sigma_G,\sigma_M\in\{+1,-1\},
\]
and define
\[
    G_\star=G+\sigma_Gzz^\top,
    \qquad
    M_\star=M+\sigma_M zw^\top .
\]
Let
\[
    G_\star=L_\star L_\star^\top .
\]
The sign \(\sigma_G\) determines the factor update:
\[
    \sigma_G=+1
    \quad\Rightarrow\quad
    \text{ordinary orthogonal update},
\]
whereas
\[
    \sigma_G=-1
    \quad\Rightarrow\quad
    \text{hyperbolic downdate, requiring }G-zz^\top\succ0.
\]
Let \(S_\star\) denote the transport matrix satisfying
\[
    [\,L\;\;z\,]=[\,L_\star\;\;0\,]S_\star.
\]
For a positive update,
\[
    S_\star=Q^\top.
\]
For a downdate,
\[
    S_\star=H^{-1}.
\]
Partition
\[
    S_\star=
    \begin{bmatrix}
        P_\star & q_\star\\
        * & *
    \end{bmatrix}.
\]
Then
\[
    P_\star=L_\star^{-1}L,
    \qquad
    q_\star=L_\star^{-1}z.
\]
Therefore
\[
\begin{aligned}
    \operatorname{TL}_r(S_\star\widehat A_{\rm w}S_\star^\top)
    &=
    P_\star A_{\rm w}P_\star^\top\\
    &=
    L_\star^{-1}M L_\star^{-\top}.
\end{aligned}
\]
The sign \(\sigma_M\) affects only the final low-rank correction:
\[
\begin{aligned}
    A_{{\rm w},\star}
    &=
    L_\star^{-1}M_\star L_\star^{-\top}\\
    &=
    L_\star^{-1}M L_\star^{-\top}
    +
    \sigma_M L_\star^{-1}z\,w^\top L_\star^{-\top}\\
    &=
    \operatorname{TL}_r(S_\star\widehat A_{\rm w}S_\star^\top)
    +
    \sigma_M v_zv_w^\top,
\end{aligned}
\]
where
\[
    v_z=L_\star^{-1}z,
    \qquad
    v_w=L_\star^{-1}w.
\]
Thus the metric-update sign and the operator-update sign are independent.

\subsection{Symmetric and non-symmetric operator updates}

The identities above do not require \(M\) to be symmetric. Therefore they support
non-symmetric updates
\[
    M^+ = M+zw^\top,
    \qquad
    w\ne z.
\]
In that case
\[
    A_{\rm w}^+
    =
    (L^+)^{-1}M^+(L^+)^{-\top}
\]
is generally non-symmetric, and the full dense matrix should be propagated
without symmetrization.

If \(M\) is symmetric and the update is symmetric rank-1,
\[
    M^+=M+zz^\top,
\]
then
\[
\begin{aligned}
    A_{\rm w}^+
    &=
    (L^+)^{-1}(M+zz^\top)(L^+)^{-\top}\\
    &=
    (L^+)^{-1}M(L^+)^{-\top}
    +
    (L^+)^{-1}z\,z^\top(L^+)^{-\top}\\
    &=
    A_{\rm core}^+ + v_zv_z^\top.
\end{aligned}
\]
This symmetric path avoids the triangular solve for \(v_w\), because
\[
    v_w=v_z.
\]

If the intended symmetric update is rank-2,
\[
    M^+=M+zw^\top+wz^\top,
\]
then the whitened correction is
\[
    A_{\rm w}^+
    =
    A_{\rm core}^+
    +
    v_zv_w^\top
    +
    v_wv_z^\top,
\]
where
\[
    v_z=(L^+)^{-1}z,
    \qquad
    v_w=(L^+)^{-1}w.
\]

In exact arithmetic, double-sided propagation preserves symmetry. If
\[
    A_{\rm w}=A_{\rm w}^\top,
\]
then
\[
    \widehat A_{\rm w}=\widehat A_{\rm w}^\top,
\]
and hence
\[
    (Q^\top \widehat A_{\rm w} Q)^\top
    =
    Q^\top \widehat A_{\rm w}^\top Q
    =
    Q^\top \widehat A_{\rm w}Q.
\]
The same argument applies to downdates with
\[
    S\widehat A_{\rm w}S^\top.
\]
In floating point arithmetic, small skew-symmetric components can arise from
different row and column sweep orders, fused-kernel scheduling, or separate
triangular solves. For symmetric applications, one may enforce
\[
    A_{\rm w}\leftarrow \operatorname{sym}(A_{\rm w})
    =
    \frac12(A_{\rm w}+A_{\rm w}^\top)
\]
after each symmetric update, or before any downstream routine that assumes
symmetry. This costs \(O(r^2)\), so it does not change the asymptotic update
cost.

\subsection{Backward pass without differentiating through Cholesky}
{\label{app:proofs:backward}}

We now derive a backward pass for a layer that uses the whitened operator in the
forward computation but avoids differentiating through the Cholesky factor.

Let
\[
    G=LL^\top,
    \qquad
    B_v=C_vG^{-1},
    \qquad
    A_{\rm w}=L^{-1}ML^{-\top}.
\]
Assume
\[
    C_v\in\mathbb{R}^{m\times r},
    \qquad
    q\in\mathbb{R}^{r\times p},
    \qquad
    M\in\mathbb{R}^{r\times r}.
\]
The forward pass computes
\[
    w_0=L^{-1}q,
\]
then applies a power filter
\[
    w_i=\widetilde A_{\rm w}w_{i-1},
    \qquad
    i=1,\ldots,K,
\]
where
\[
    \widetilde A_{\rm w}=\alpha A_{\rm w}
    =
    \alpha L^{-1}ML^{-\top}.
\]
Here \(\alpha\) is a scalar spectral-normalization factor. If no spectral
normalization is used, take
\[
    \alpha=1.
\]
The final unwhitened vector is
\[
    z_f=Lw_K,
\]
and the readout is
\[
    Y=B_vz_f.
\]

Define the unwhitened Krylov states
\[
    X_i=L^{-\top}w_i.
\]
Then
\[
\begin{aligned}
    X_0
    &=
    L^{-\top}w_0\\
    &=
    L^{-\top}L^{-1}q\\
    &=
    G^{-1}q.
\end{aligned}
\]
For \(i\ge1\),
\[
\begin{aligned}
    X_i
    &=
    L^{-\top}w_i\\
    &=
    L^{-\top}
    \bigl(\alpha L^{-1}ML^{-\top}\bigr)
    w_{i-1}\\
    &=
    \alpha G^{-1}M
    \underbrace{L^{-\top}w_{i-1}}_{X_{i-1}}\\
    &=
    \alpha G^{-1}MX_{i-1}.
\end{aligned}
\]
Finally,
\[
\begin{aligned}
    Y
    &=
    B_vz_f\\
    &=
    C_vG^{-1}Lw_K\\
    &=
    C_vL^{-\top}w_K\\
    &=
    C_vX_K.
\end{aligned}
\]
Thus the entire forward computation is algebraically equivalent to
\[
    \boxed{
    X_0=G^{-1}q,
    \qquad
    X_i=\alpha G^{-1}MX_{i-1},
    \quad i=1,\ldots,K,
    \qquad
    Y=C_vX_K.
    }
\]
This identity removes the need to backpropagate through the Cholesky factor.
The Cholesky factor may still be used in the forward pass and in triangular
solves, but the mathematical adjoint is computed through the recurrence above.

\subsection{Reverse-mode derivation}

Let
\[
    \bar Y=\frac{\partial \mathcal L}{\partial Y}
    \in\mathbb{R}^{m\times p}
\]
be the incoming cotangent. For the readout
\[
    Y=C_vX_K,
\]
we have
\[
    dY=dC_vX_K+C_vdX_K.
\]
Therefore
\[
\begin{aligned}
    d\mathcal L
    &=
    \langle \bar Y,dY\rangle_F\\
    &=
    \langle \bar Y,dC_vX_K\rangle_F
    +
    \langle \bar Y,C_vdX_K\rangle_F\\
    &=
    \langle \bar YX_K^\top,dC_v\rangle_F
    +
    \langle C_v^\top\bar Y,dX_K\rangle_F.
\end{aligned}
\]
Thus
\[
    \boxed{
    \bar C_v=\bar YX_K^\top,
    \qquad
    \bar X_K=C_v^\top\bar Y.
    }
\]

For the recurrence
\[
    X_i=\alpha G^{-1}MX_{i-1},
\]
it is useful to write the implicit equation
\[
    GX_i=\alpha MX_{i-1}.
\]
Differentiating gives
\[
    dG\,X_i+G\,dX_i
    =
    d\alpha\,MX_{i-1}
    +
    \alpha\,dM\,X_{i-1}
    +
    \alpha\,M\,dX_{i-1}.
\]
Solving for \(dX_i\),
\[
    dX_i
    =
    G^{-1}
    \left(
        d\alpha\,MX_{i-1}
        +
        \alpha\,dM\,X_{i-1}
        +
        \alpha\,M\,dX_{i-1}
        -
        dG\,X_i
    \right).
\]
Given the current cotangent \(\bar X_i\), define
\[
    \Lambda_i=G^{-\top}\bar X_i.
\]
Since \(G\) is symmetric,
\[
    \Lambda_i=G^{-1}\bar X_i.
\]
Then
\[
\begin{aligned}
    \langle \bar X_i,dX_i\rangle_F
    &=
    \left\langle
        \Lambda_i,
        d\alpha\,MX_{i-1}
        +
        \alpha\,dM\,X_{i-1}
        +
        \alpha\,M\,dX_{i-1}
        -
        dG\,X_i
    \right\rangle_F.
\end{aligned}
\]
The four terms give the following adjoints.

First, the scalar normalization factor:
\[
    \bar\alpha
    \mathrel{+}=
    \left\langle
        \Lambda_i,
        MX_{i-1}
    \right\rangle_F.
\]
Second, the operator:
\[
\begin{aligned}
    \left\langle
        \Lambda_i,
        \alpha\,dM\,X_{i-1}
    \right\rangle_F
    &=
    \alpha\operatorname{tr}
    \left(
        \Lambda_i^\top dM X_{i-1}
    \right)\\
    &=
    \alpha\operatorname{tr}
    \left(
        X_{i-1}\Lambda_i^\top dM
    \right)\\
    &=
    \left\langle
        \alpha\Lambda_iX_{i-1}^\top,
        dM
    \right\rangle_F.
\end{aligned}
\]
Hence
\[
    \bar M
    \mathrel{+}=
    \alpha\Lambda_iX_{i-1}^\top.
\]
Third, the previous Krylov state:
\[
\begin{aligned}
    \left\langle
        \Lambda_i,
        \alpha M\,dX_{i-1}
    \right\rangle_F
    &=
    \left\langle
        \alpha M^\top\Lambda_i,
        dX_{i-1}
    \right\rangle_F,
\end{aligned}
\]
so
\[
    \bar X_{i-1}
    \mathrel{+}=
    \alpha M^\top\Lambda_i.
\]
Fourth, the metric:
\[
\begin{aligned}
    -\left\langle
        \Lambda_i,
        dG\,X_i
    \right\rangle_F
    &=
    -\operatorname{tr}
    \left(
        \Lambda_i^\top dG X_i
    \right)\\
    &=
    -\operatorname{tr}
    \left(
        X_i\Lambda_i^\top dG
    \right)\\
    &=
    \left\langle
        -\Lambda_iX_i^\top,
        dG
    \right\rangle_F.
\end{aligned}
\]
Therefore
\[
    \bar G
    \mathrel{+}=
    -\Lambda_iX_i^\top.
\]
Because \(G\) is constrained to be symmetric, the returned gradient should be
projected onto the symmetric subspace:
\[
    \bar G
    \leftarrow
    \operatorname{sym}(\bar G).
\]

For the initial solve
\[
    X_0=G^{-1}q,
\]
we use the implicit equation
\[
    GX_0=q.
\]
Differentiating gives
\[
    dG\,X_0+G\,dX_0=dq,
\]
or
\[
    dX_0=G^{-1}(dq-dG\,X_0).
\]
Given \(\bar X_0\), define
\[
    \Lambda_0=G^{-\top}\bar X_0=G^{-1}\bar X_0.
\]
Then
\[
\begin{aligned}
    \langle \bar X_0,dX_0\rangle_F
    &=
    \left\langle
        \Lambda_0,
        dq-dG\,X_0
    \right\rangle_F\\
    &=
    \langle \Lambda_0,dq\rangle_F
    -
    \langle \Lambda_0,dG\,X_0\rangle_F.
\end{aligned}
\]
Thus
\[
    \boxed{
    \bar q=\Lambda_0,
    \qquad
    \bar G
    \mathrel{+}=
    -\Lambda_0X_0^\top.
    }
\]

Putting everything together, the backward pass is:

\[
    \bar C_v=\bar YX_K^\top,
    \qquad
    \bar X_K=C_v^\top\bar Y.
\]
For \(i=K,K-1,\ldots,1\):
\[
    \Lambda_i=G^{-1}\bar X_i,
\]
\[
    \bar\alpha
    \mathrel{+}=
    \left\langle
        \Lambda_i,
        MX_{i-1}
    \right\rangle_F,
\]
\[
    \bar M
    \mathrel{+}=
    \alpha\Lambda_iX_{i-1}^\top,
\]
\[
    \bar G
    \mathrel{+}=
    -\Lambda_iX_i^\top,
\]
\[
    \bar X_{i-1}
    \mathrel{+}=
    \alpha M^\top\Lambda_i.
\]
Finally,
\[
    \Lambda_0=G^{-1}\bar X_0,
\]
\[
    \bar q=\Lambda_0,
\]
\[
    \bar G
    \mathrel{+}=
    -\Lambda_0X_0^\top.
\]
The final returned metric gradient is
\[
    \boxed{
    \bar G
    =
    -\operatorname{sym}
    \left(
        \Lambda_0X_0^\top
        +
        \sum_{i=1}^K \Lambda_iX_i^\top
    \right),
    }
\]
where the \(\Lambda_i\) are generated by the reverse recurrence above. If \(M\)
is mathematically constrained to be symmetric, then the returned operator
gradient should also be projected:
\[
    \bar M\leftarrow \operatorname{sym}(\bar M).
\]

\subsection{Spectral normalization in the backward pass}

The derivation above assumes that the normalized whitened operator has the form
\[
    \widetilde A_{\rm w}=\alpha A_{\rm w}
\]
for a scalar \(\alpha\). If \(\alpha\) is detached from \(G\) and \(M\), then the
backward equations above are exact for the function with fixed normalization
scale.

If \(\alpha\) depends on a differentiable scalar parameter \(\gamma\), but the
spectral estimate is detached, then
\[
    \bar\gamma
    =
    \bar\alpha\frac{\partial\alpha}{\partial\gamma}.
\]
For example, if
\[
    \alpha=\frac{\gamma}{\rho},
\]
with \(\rho\) detached, then
\[
    \frac{\partial\alpha}{\partial\gamma}
    =
    \frac1\rho,
\]
and therefore
\[
    \boxed{
    \bar\gamma=\frac{\bar\alpha}{\rho}.
    }
\]
Equivalently, since \(\alpha=\gamma/\rho\),
\[
    \bar\gamma=\bar\alpha\frac{\alpha}{\gamma}.
\]

If the scaling is clipped,
\[
    \alpha=\min\left(1,\frac{\gamma}{\rho}\right),
\]
again with \(\rho\) detached, then
\[
    \frac{\partial\alpha}{\partial\gamma}
    =
    \begin{cases}
        1/\rho, & \rho>\gamma,\\
        0, & \rho\le\gamma.
    \end{cases}
\]
Thus
\[
    \boxed{
    \bar\gamma
    =
    \bar\alpha\frac{1}{\rho}\mathbf{1}\{\rho>\gamma\}.
    }
\]

If \(\rho\) is not detached and, for example,
\[
    \rho=\|A_{\rm w}\|_2,
\]
then an additional adjoint contribution through the spectral estimate is needed.
When the top singular value is simple and
\[
    A_{\rm w}v=\rho u,
    \qquad
    A_{\rm w}^\top u=\rho v,
\]
we have
\[
    d\rho=\langle uv^\top,dA_{\rm w}\rangle_F.
\]
For
\[
    \alpha=\frac{\gamma}{\rho},
\]
the extra adjoint to \(A_{\rm w}\) through \(\alpha\) is
\[
    \bar A_{\rm w}^{(\alpha)}
    =
    -\bar\alpha\frac{\gamma}{\rho^2}uv^\top.
\]
This term must then be propagated through
\[
    A_{\rm w}=L^{-1}ML^{-\top}.
\]
In practice, detaching \(\rho\), or allowing gradients only through \(\gamma\),
keeps the backward pass simple and avoids unstable gradients when the leading
singular value is clustered.

\subsection{Backward-pass complexity}

The recurrence-based backward pass requires the forward Krylov states
\[
    X_0,\ldots,X_K.
\]
They may either be saved or recomputed from
\[
    X_0=G^{-1}q,
    \qquad
    X_i=\alpha G^{-1}MX_{i-1}.
\]
Using the Cholesky factor \(L\), each solve with \(G\) is performed as
\[
    G^{-1}B
    =
    L^{-\top}L^{-1}B.
\]
For \(p\) right-hand sides, each solve costs
\[
    O(r^2p),
\]
and each multiplication by \(M\) costs
\[
    O(r^2p).
\]
The total backward cost is therefore
\[
    O(Kr^2p),
\]
plus the readout costs involving \(C_v\). The backward pass does not require an
\(O(r^3)\) Cholesky derivative and does not need to materialize an adjoint for
the dense matrix power \(A_{\rm w}^K\).

The algebraic cancellation is the same structural phenomenon used in the
double-sided propagation identity: once the input is already whitened by \(L\),
the intermediate \(L\)-factors cancel exactly. Therefore the forward pass may
still use whitened variables for numerical stability, while the backward pass
uses the equivalent unwhitened recurrence
\[
    X_i=\alpha G^{-1}MX_{i-1}.
\]

\subsection{Parallel scans for positive rank-1 updates}
\label{app:scan}

The sequential presentation of Algorithm~\ref{alg:update} admits an exact scan reformulation. Let $u=L^{-1}z$, $S_0=1$, and $S_i=1+\sum_{j=1}^i u_j^2$. Since
\[
 G+zz^\top=L(I+uu^\top)L^\top,
\]
write the lower Cholesky factor of $I+uu^\top$ as $C$. Its diagonal entries are $C_{ii}=\sqrt{S_i/S_{i-1}}$, and its subdiagonal entries are $C_{ij}=u_i u_j/\sqrt{S_{j-1}S_j}$ for $i>j$; multiplication verifies $CC^\top=I+uu^\top$. Hence $L^+=LC$. Before rotation $i$, the augmented column at the pivot is $L_{ii}u_i/\sqrt{S_{i-1}}$, giving
\[
 c_i=\sqrt{S_{i-1}/S_i},\qquad s_i=u_i/\sqrt{S_i}.
\]
Once $u$ is available, one prefix sum computes all $S_i$ in $O(r)$ work and $O(\log r)$ parallel depth. Computing $u$ remains part of the update cost: it requires a triangular solve, or a matrix--vector product when $L^{-1}$ is maintained.

For one column in the left sweep, let $x_i$ be its as-yet untouched entry and $p_{i-1}$ the current padded entry. Rotation $i$ gives
\[
 y_i=c_i x_i+s_i p_{i-1},\qquad p_i=c_i p_{i-1}-s_i x_i,\qquad p_0=0.
\]
Represent the map $p\mapsto ap+b$ by $(a,b)$. Composition in sweep order is
\[
 (a_2,b_2)\circ(a_1,b_1)=(a_2a_1,a_2b_1+b_2),
\]
which is associative. A prefix scan of $(c_i,-s_i x_i)$ therefore supplies every $p_{i-1}$, after which all $y_i$ are independent. Each of the $r+1$ columns is a separate left scan; each row is similarly a right scan, initialized with its padded value after the left sweep (which need not be zero). The two sweeps retain $O(r^2)$ work while exposing parallelism within the sweep index. Tiled implementations scan boundary descriptors and apply the local transforms inside tiles.

The scan reformulation preserves all rotations and is equivalent to the sequential sweep in exact arithmetic. Floating-point reassociation changes rounding, motivating precision-specific numerical validation. The depth bound applies to the scans; the complete update also includes the solve or matrix--vector product used to obtain $u$.

\section{Refresh-Schedule Sensitivity}
\label{app:refresh-sensitivity}

This appendix has math and proofs for two schedule parameters that control different phenomena.  The
\emph{chart-refresh threshold} is denoted by $\tau_{\mathrm{ref}}\in[0,1]$; it decides
when an ambient curvature direction is admitted into a rank-$r$ chart.  The
\emph{refactorization period} is denoted by $N\in\mathbb N$; it decides when the
incrementally maintained Cholesky factor and whitened operator are recomputed from
scratch to reset floating-point drift.  The first parameter controls approximation of
the ambient curvature stream.  The second controls only numerical accumulation in an
otherwise exact algebraic update.

We also fix the roles of the two rank-one directions used below.  The vector $z$ is the
arriving direction: it updates the metric and supplies the left factor of the operator
edit.  The vector $w$ is an independent partner direction that supplies the right
factor of the operator edit.  Thus
\[
  G^+=G+zz^\top,
  \qquad
  M^+=M+zw^\top,
\]
and $w=z$ only in the symmetric special case.

\subsection{Exact transported update and independence from both schedules}
\label{app:refresh-exact}

Let $G\in\mathbb R^{r\times r}$ be symmetric positive definite, let
$G=LL^\top$ be its Cholesky factorization with positive diagonal, and let
\[
  A=L^{-1}ML^{-\top}
\]
for an arbitrary, not necessarily symmetric, matrix $M\in\mathbb R^{r\times r}$.
For a positive rank-one update, let
\[
  G^+=G+zz^\top=L^+(L^+)^\top.
\]
A standard augmented Givens sweep produces an orthogonal
$Q\in\mathbb R^{(r+1)\times(r+1)}$ satisfying
\begin{equation}
  [\,L\mid z\,]Q=[\,L^+\mid 0\,].
  \label{eq:app-augmented-givens}
\end{equation}
Define
\[
  E_r=\begin{bmatrix}I_r\\0\end{bmatrix}\in\mathbb R^{(r+1)\times r},
  \qquad
  \operatorname{TL}_r(X)=E_r^\top X E_r,
  \qquad
  \widehat A=\begin{bmatrix}A&0\\0&0\end{bmatrix}.
\]
The augmented relation itself can be constructed without any factorization beyond the
current Cholesky factor.

\begin{lemma}[Construction of the augmented Givens factor]
\label{lem:app-givens-construction}
Set $[\,L^{(0)}\mid z^{(0)}\,]=[\,L\mid z\,]$.  For
$k=1,\ldots,r$, let $\ell_k=L^{(k-1)}_{kk}$ and
$\zeta_k=z^{(k-1)}_k$, and define
\[
  \gamma_k=\sqrt{\ell_k^2+\zeta_k^2},
  \qquad
  c_k=\frac{\ell_k}{\gamma_k},
  \qquad
  s_k=\frac{\zeta_k}{\gamma_k}.
\]
Let $Q_k$ be the identity except on coordinates $\{k,r+1\}$, where its active block is
\[
  \begin{bmatrix}c_k&-s_k\\s_k&c_k\end{bmatrix},
\]
and set
$[\,L^{(k)}\mid z^{(k)}\,]=[\,L^{(k-1)}\mid z^{(k-1)}\,]Q_k$.
Then $Q=Q_1\cdots Q_r$ is orthogonal and satisfies
\[
  [\,L\mid z\,]Q=[\,L^+\mid0\,],
\]
where $L^+$ is the unique lower-triangular matrix with positive diagonal such that
$L^+(L^+)^\top=G+zz^\top$.
\end{lemma}

\begin{proof}
At step $k$, the first $k-1$ entries of the augmented last column are already zero, and
no earlier rotation has touched column $k$.  In row $k$, the active pair is therefore
$[\ell_k,\zeta_k]$.  Right multiplication by the active block gives
\[
  [\ell_k,\zeta_k]
  \begin{bmatrix}c_k&-s_k\\s_k&c_k\end{bmatrix}
  =[\gamma_k,0].
\]
Only column $k$ and the last column are mixed.  Since column $k$ is zero above its
diagonal and the last column is zero in rows $1,\ldots,k-1$, the first $r$ columns
remain lower triangular and the new zero in the last column is permanent.  Induction
therefore gives
$[\,L\mid z\,]Q=[\,\widetilde L\mid0\,]$ for a lower-triangular
$\widetilde L$ whose diagonal entries $\gamma_k$ are positive.  Orthogonality of $Q$
gives
\[
  \widetilde L\widetilde L^\top
  =[\,L\mid z\,]QQ^\top[\,L\mid z\,]^\top
  =LL^\top+zz^\top=G+zz^\top.
\]
It remains only to verify uniqueness.  If $A$ and $B$ are lower triangular with
positive diagonal and $AA^\top=BB^\top$, then $C=B^{-1}A$ is lower triangular and
$CC^\top=I$.  The first row of a lower-triangular orthogonal matrix has only its first
entry nonzero, so that entry is $\pm1$; orthogonality with the remaining rows forces
the first column below it to vanish.  Repeating this argument on the trailing principal
block shows that $C$ is diagonal with entries $\pm1$.  Its positive diagonal implies
$C=I$, hence $A=B$.  Thus $\widetilde L=L^+$.
\end{proof}

The next result re-derives the complete transported update from
\eqref{eq:app-augmented-givens}.

\begin{theorem}[Exact double-sided propagation]
\label{thm:app-exact-propagation}
Partition
\[
  Q=
  \begin{bmatrix}
    P & q\\
    h^\top & \eta
  \end{bmatrix},
  \qquad P\in\mathbb R^{r\times r},\quad q,h\in\mathbb R^r.
\]
Then
\[
  P^\top=(L^+)^{-1}L,
  \qquad
  h=(L^+)^{-1}z,
\]
and
\begin{equation}
  \operatorname{TL}_r\!\left(Q^\top\widehat A Q\right)
  =(L^+)^{-1}M(L^+)^{-\top}.
  \label{eq:app-core-transport}
\end{equation}
Consequently, with
\[
  v_z=(L^+)^{-1}z,
  \qquad
  v_w=(L^+)^{-1}w,
\]
the full metric-and-operator update is
\begin{equation}
  A^+
  :=(L^+)^{-1}(M+zw^\top)(L^+)^{-\top}
  =\operatorname{TL}_r\!\left(Q^\top\widehat A Q\right)+v_zv_w^\top.
  \label{eq:app-full-transport}
\end{equation}
Moreover, $v_z$ is the vector formed by the first $r$ entries of
$Q^\top e_{r+1}$.
\end{theorem}

\begin{proof}
Multiplying \eqref{eq:app-augmented-givens} on the right by $Q^\top$ gives
\[
  [\,L\mid z\,]=[\,L^+\mid0\,]Q^\top.
\]
Since
\[
  Q^\top=
  \begin{bmatrix}
    P^\top & h\\
    q^\top & \eta
  \end{bmatrix},
\]
comparison of the first $r$ columns and the last column yields
\[
  L=L^+P^\top,
  \qquad
  z=L^+h.
\]
Because $L^+$ is invertible,
\[
  P^\top=(L^+)^{-1}L,
  \qquad
  h=(L^+)^{-1}z.
\]
A direct block multiplication gives
\[
  Q^\top\widehat A Q
  =
  \begin{bmatrix}
    P^\top & h\\ q^\top & \eta
  \end{bmatrix}
  \begin{bmatrix}
    A&0\\0&0
  \end{bmatrix}
  \begin{bmatrix}
    P&q\\h^\top&\eta
  \end{bmatrix}
  =
  \begin{bmatrix}
    P^\top A P & P^\top A q\\
    q^\top A P & q^\top A q
  \end{bmatrix}.
\]
Therefore
\[
  \operatorname{TL}_r\!\left(Q^\top\widehat A Q\right)=P^\top A P.
\]
Substituting $A=L^{-1}ML^{-\top}$ and
$P^\top=(L^+)^{-1}L$ gives
\begin{align*}
  P^\top A P
  &=(L^+)^{-1}L\,L^{-1}ML^{-\top}L^\top(L^+)^{-\top}\\
  &=(L^+)^{-1}M(L^+)^{-\top},
\end{align*}
which proves \eqref{eq:app-core-transport}.  Expanding the edited operator gives
\begin{align*}
  (L^+)^{-1}(M+zw^\top)(L^+)^{-\top}
  &=(L^+)^{-1}M(L^+)^{-\top}
    +(L^+)^{-1}z\,w^\top(L^+)^{-\top}\\
  &=\operatorname{TL}_r\!\left(Q^\top\widehat A Q\right)+v_zv_w^\top,
\end{align*}
which is \eqref{eq:app-full-transport}.  Finally,
$Q^\top e_{r+1}=[h^\top,\eta]^\top$, so its first $r$ entries equal
$h=v_z$.
\end{proof}

Theorem~\ref{thm:app-exact-propagation} contains no schedule parameter.  In exact
arithmetic, every admitted rank-one update is transported exactly for every choice of
$\tau_{\mathrm{ref}}$ and every choice of $N$.  The threshold
$\tau_{\mathrm{ref}}$ decides which ambient directions are represented by the chart;
$N$ decides how often finite-precision state is reset.  Neither changes the algebra in
\eqref{eq:app-full-transport}.

\begin{proposition}[The exact transported map is nonexpansive]
\label{prop:app-nonexpansive}
For fixed $Q$ and a fixed additive correction $R\in\mathbb R^{r\times r}$, define
\[
  \Phi(A)=\operatorname{TL}_r\!\left(
  Q^\top\begin{bmatrix}A&0\\0&0\end{bmatrix}Q\right)+R.
\]
Then, for all $A,B\in\mathbb R^{r\times r}$,
\[
  \lVert\Phi(A)-\Phi(B)\rVert_2\le \lVert A-B\rVert_2.
\]
\end{proposition}

\begin{proof}
The additive term cancels, and therefore
\[
  \Phi(A)-\Phi(B)
  =E_r^\top Q^\top
  \begin{bmatrix}A-B&0\\0&0\end{bmatrix}
  QE_r.
\]
Because $E_r$ has orthonormal columns and $Q$ is orthogonal,
$\lVert E_r\rVert_2=\lVert Q\rVert_2=1$.  Submultiplicativity gives
\begin{align*}
  \lVert\Phi(A)-\Phi(B)\rVert_2
  &\le
  \left\lVert\begin{bmatrix}A-B&0\\0&0\end{bmatrix}\right\rVert_2\\
  &=\lVert A-B\rVert_2.
\end{align*}
\end{proof}

\subsection{Finite-precision drift and a correct choice of the reset period}
\label{app:refresh-drift}

The preceding nonexpansiveness gives a complete drift argument once a local numerical
defect is specified.  Let $\Phi_t$ denote the exact update at step $t$ and let
$\widetilde\Phi_t$ denote its implementation.  Assume that, on the set of matrices
visited by the algorithm,
\begin{equation}
  \sup_X\lVert\widetilde\Phi_t(X)-\Phi_t(X)\rVert_2\le\delta_t.
  \label{eq:app-local-defect}
\end{equation}
This $\delta_t$ includes errors from the computed rotations, triangular solve, and
rank-one correction.

\begin{lemma}[Rotation error implies a local transport defect]
\label{lem:app-rotation-defect}
Let $Q$ be orthogonal and let $\widetilde Q$ satisfy
$\lVert\widetilde Q-Q\rVert_2\le\varepsilon_Q$.  Then, for every
$A\in\mathbb R^{r\times r}$,
\begin{align}
 &\left\lVert
 \operatorname{TL}_r\!\left(
 \widetilde Q^\top
 \begin{bmatrix}A&0\\0&0\end{bmatrix}
 \widetilde Q
 \right)
 -
 \operatorname{TL}_r\!\left(
 Q^\top
 \begin{bmatrix}A&0\\0&0\end{bmatrix}
 Q
 \right)
 \right\rVert_2
 \nonumber\\
 &\hspace{6em}\le (2\varepsilon_Q+\varepsilon_Q^2)\lVert A\rVert_2.
 \label{eq:app-rotation-defect-bound}
\end{align}
If $Q=Q_1\cdots Q_r$, $\widetilde Q=\widetilde Q_1\cdots\widetilde Q_r$, and
$\lVert\widetilde Q_k-Q_k\rVert_2\le c_Gu$ for every $k$, where each factor is
orthogonal, then
\[
  \varepsilon_Q\le rc_Gu.
\]
\end{lemma}

\begin{proof}
Write $E=\widetilde Q-Q$ and
$\widehat A=\begin{bmatrix}A&0\\0&0\end{bmatrix}$.  Expanding gives
\[
  \widetilde Q^\top\widehat A\widetilde Q-Q^\top\widehat A Q
  =E^\top\widehat A Q+Q^\top\widehat A E+E^\top\widehat A E.
\]
The truncation $X\mapsto E_r^\top X E_r$ has operator norm at most one, so
\begin{align*}
  \text{left-hand side of \eqref{eq:app-rotation-defect-bound}}
  &\le
  \lVert E\rVert_2\lVert\widehat A\rVert_2\lVert Q\rVert_2
  +\lVert Q\rVert_2\lVert\widehat A\rVert_2\lVert E\rVert_2
  +\lVert E\rVert_2^2\lVert\widehat A\rVert_2\\
  &\le(2\varepsilon_Q+\varepsilon_Q^2)\lVert A\rVert_2.
\end{align*}
For the product bound, insert and subtract one factor at a time:
\begin{align*}
  \widetilde Q_1\cdots\widetilde Q_r-Q_1\cdots Q_r
  =\sum_{k=1}^r
  Q_1\cdots Q_{k-1}
  (\widetilde Q_k-Q_k)
  \widetilde Q_{k+1}\cdots\widetilde Q_r.
\end{align*}
Every exact and computed factor in this expression is orthogonal, hence has spectral
norm one.  Taking norms yields
\[
  \lVert\widetilde Q-Q\rVert_2
  \le\sum_{k=1}^r\lVert\widetilde Q_k-Q_k\rVert_2
  \le rc_Gu.
\]
\end{proof}

Thus the transport part of one step has defect $O(ru)\lVert A\rVert_2$ whenever the
individual computed rotations have $O(u)$ error.  The next theorem does not require a
particular floating-point model; it uses only the explicit local bound
\eqref{eq:app-local-defect}.

\begin{theorem}[Accumulated drift between resets]
\label{thm:app-drift}
Let exact and computed iterates satisfy
\[
  A_{t+1}=\Phi_t(A_t),
  \qquad
  \widetilde A_{t+1}=\widetilde\Phi_t(\widetilde A_t),
\]
where every exact map $\Phi_t$ is nonexpansive as in
Proposition~\ref{prop:app-nonexpansive}, and suppose
\eqref{eq:app-local-defect} holds.  Then, for every $n\ge1$,
\begin{equation}
  \lVert\widetilde A_n-A_n\rVert_2
  \le \lVert\widetilde A_0-A_0\rVert_2+
  \sum_{t=0}^{n-1}\delta_t.
  \label{eq:app-drift-sum}
\end{equation}
In particular, a reset that makes $\widetilde A_0=A_0$ followed by at most $N$ steps
with $\delta_t\le\delta$ guarantees
\[
  \lVert\widetilde A_n-A_n\rVert_2\le N\delta.
\]
\end{theorem}

\begin{proof}
By the triangle inequality, the local-defect bound, and nonexpansiveness,
\begin{align*}
  \lVert\widetilde A_{t+1}-A_{t+1}\rVert_2
  &=\lVert\widetilde\Phi_t(\widetilde A_t)-\Phi_t(A_t)\rVert_2\\
  &\le
  \lVert\widetilde\Phi_t(\widetilde A_t)-\Phi_t(\widetilde A_t)\rVert_2
  +\lVert\Phi_t(\widetilde A_t)-\Phi_t(A_t)\rVert_2\\
  &\le\delta_t+\lVert\widetilde A_t-A_t\rVert_2.
\end{align*}
Iterating this scalar inequality proves \eqref{eq:app-drift-sum}.
\end{proof}

Suppose one incremental step costs $c_2r^2$ and one full reset costs $c_3r^3$.
Ignoring a vanishing end effect for a finite run, resetting every $N$ steps has
amortized cost
\begin{equation}
  c_2r^2+\frac{c_3r^3}{N}.
  \label{eq:app-reset-cost}
\end{equation}
The drift and cost requirements impose opposite inequalities on $N$.

\begin{proposition}[Feasible reset periods]
\label{prop:app-reset-choice}
Fix a drift tolerance $\varepsilon>0$, a uniform local bound $\delta_t\le\delta$
with $\delta>0$, and an allowed reset-overhead fraction $\theta>0$, meaning that the
second term of \eqref{eq:app-reset-cost} may be at most $\theta c_2r^2$.  Both
requirements are met by every integer $N$ satisfying
\begin{equation}
  \frac{c_3}{\theta c_2}r\le N\le\frac{\varepsilon}{\delta}.
  \label{eq:app-N-interval}
\end{equation}
An admissible integer exists precisely when
\begin{equation}
  \left\lceil\frac{c_3r}{\theta c_2}\right\rceil
  \le
  \left\lfloor\frac{\varepsilon}{\delta}\right\rfloor.
  \label{eq:app-N-integer-feasibility}
\end{equation}
When \eqref{eq:app-N-integer-feasibility} holds, the largest admissible integer
$N=\lfloor\varepsilon/\delta\rfloor$ minimizes the reset contribution to the
amortized cost.
\end{proposition}

\begin{proof}
Theorem~\ref{thm:app-drift} gives $N\delta\le\varepsilon$, which is the upper bound in
\eqref{eq:app-N-interval}.  The overhead requirement is
\[
  \frac{c_3r^3}{N}\le\theta c_2r^2,
\]
which rearranges to the lower bound in \eqref{eq:app-N-interval}.  Applying a ceiling
to the lower endpoint and a floor to the upper endpoint gives the exact integer
condition \eqref{eq:app-N-integer-feasibility}.  Finally, $c_3r^3/N$ is strictly
decreasing in $N$, so the largest tolerance-feasible period gives the smallest reset
overhead.
\end{proof}

This proposition corrects a common sign confusion: quadratic amortized complexity
requires $N=\Omega(r)$, whereas a drift tolerance requires $N=O(\varepsilon/\delta)$.
The two requirements are compatible only when the interval
\eqref{eq:app-N-interval} is nonempty.

\subsection{What the chart threshold actually approximates}
\label{app:refresh-chart-error}

We now analyze the separate chart-refresh threshold.  Let
$U\in\mathbb R^{d\times r}$ have orthonormal columns and decompose an arriving
curvature direction $g\in\mathbb R^d$ as
\[
  a=U^\top g,
  \qquad
  u=Ua,
  \qquad
  r_g=g-u,
  \qquad
  \rho=\lVert r_g\rVert_2.
\]
Then $u\perp r_g$, $\lVert u\rVert_2=\lVert a\rVert_2$, and
\[
  \beta=\frac{\rho^2}{\lVert g\rVert_2^2}\in[0,1]
\]
whenever $g\ne0$.  On a non-refresh step, the chart replaces the full rank-one
increment $gg^\top$ by its in-chart increment $uu^\top=Uaa^\top U^\top$.

\begin{lemma}[Exact local error of rejecting a residual direction]
\label{lem:app-local-chart-error}
Let
\[
  E(g,U)=gg^\top-Uaa^\top U^\top.
\]
Then
\begin{equation}
  E(g,U)=u r_g^\top+r_g u^\top+r_g r_g^\top.
  \label{eq:app-local-error-decomp}
\end{equation}
If $\alpha=\lVert a\rVert_2$ and $\rho=\lVert r_g\rVert_2$, the only possibly nonzero
eigenvalues of $E(g,U)$ are
\[
  \lambda_{\pm}
  =\frac{\rho^2\pm\sqrt{\rho^4+4\alpha^2\rho^2}}{2},
\]
and therefore
\begin{equation}
  \lVert E(g,U)\rVert_2
  =\frac{\rho^2+\sqrt{\rho^4+4\alpha^2\rho^2}}{2}.
  \label{eq:app-exact-local-spectral}
\end{equation}
Equivalently, for $g\ne0$,
\begin{equation}
  \lVert E(g,U)\rVert_2
  =\varphi(\beta)\lVert g\rVert_2^2,
  \qquad
  \varphi(\beta)
  :=\frac{\beta+\sqrt{4\beta-3\beta^2}}{2}.
  \label{eq:app-phi-definition}
\end{equation}
Moreover,
\begin{equation}
  \operatorname{tr}E(g,U)=\rho^2=\beta\lVert g\rVert_2^2.
  \label{eq:app-local-trace}
\end{equation}
\end{lemma}

\begin{proof}
Since $g=u+r_g$,
\[
  gg^\top-uu^\top
  =(u+r_g)(u+r_g)^\top-uu^\top
  =u r_g^\top+r_g u^\top+r_g r_g^\top,
\]
which is \eqref{eq:app-local-error-decomp}.  The matrix vanishes on the orthogonal
complement of $\operatorname{span}\{u,r_g\}$.  When $\alpha\rho>0$, use the orthonormal
basis $e_1=u/\alpha$, $e_2=r_g/\rho$ of this two-dimensional subspace.  In this basis,
$E(g,U)$ is represented by
\[
  \begin{bmatrix}
    0&\alpha\rho\\
    \alpha\rho&\rho^2
  \end{bmatrix}.
\]
Its characteristic polynomial is
$\lambda^2-\rho^2\lambda-\alpha^2\rho^2$, whose roots are $\lambda_\pm$ above.
The positive root has magnitude at least that of the negative root because
$\lambda_+-|\lambda_-|=\rho^2$.  This proves
\eqref{eq:app-exact-local-spectral}; the degenerate cases $\alpha=0$ or $\rho=0$ follow
by direct substitution.  Since
$\alpha^2+\rho^2=\lVert g\rVert_2^2$ and
$\rho^2=\beta\lVert g\rVert_2^2$, division by $\lVert g\rVert_2^2$ gives
\eqref{eq:app-phi-definition}.  Finally, the two cross terms in
\eqref{eq:app-local-error-decomp} have zero trace because $u^\top r_g=0$, while
$\operatorname{tr}(r_gr_g^\top)=\rho^2$.
\end{proof}

Equation~\eqref{eq:app-local-trace} is the precise sense in which the unexplained
\emph{energy} is linear in the threshold.  The spectral error is generally of order
$\sqrt{\tau_{\mathrm{ref}}}$ for small thresholds because of the two cross terms in
\eqref{eq:app-local-error-decomp}; treating the spectral error itself as linear in
$\tau_{\mathrm{ref}}$ would be incorrect.

For a refresh step, the current rank-$r$ approximation plus one full rank-one arrival
has rank at most $r+1$.  The next lemma gives the exact truncation loss without invoking
any external approximation theorem.

\begin{lemma}[Exact loss from truncating an augmented positive semidefinite core]
\label{lem:app-truncation-loss}
Let $K\succeq0$ have rank at most $r+1$ and eigen-decomposition
\[
  K=\sum_{i=1}^{r+1}\lambda_i x_ix_i^\top,
  \qquad
  \lambda_1\ge\cdots\ge\lambda_{r+1}\ge0,
\]
where zero eigenvalues may be appended if necessary.  Define the retained rank-$r$
part
\[
  \Pi_r(K)=\sum_{i=1}^r\lambda_i x_ix_i^\top.
\]
Then
\[
  K-\Pi_r(K)=\lambda_{r+1}x_{r+1}x_{r+1}^\top,
  \qquad
  \lVert K-\Pi_r(K)\rVert_2=\lambda_{r+1}.
\]
\end{lemma}

\begin{proof}
Subtracting the two displayed eigen-expansions leaves only the final term.  The rank-one
matrix $x_{r+1}x_{r+1}^\top$ has eigenvalues $1,0,\ldots,0$, so multiplication by
$\lambda_{r+1}$ gives spectral norm $\lambda_{r+1}$.
\end{proof}

We can now give a global error ledger for the chart itself.  A common damping term
$\lambda I$ may be omitted because it is represented exactly on both sides and cancels
from the error.  The statement is for an additive positive rank-one stream; a
nonnegative weight $\omega_t$ is included by replacing $g_t$ with
$\sqrt{\omega_t}g_t$.

\begin{theorem}[Self-contained chart-error decomposition]
\label{thm:app-chart-decomposition}
Let
\[
  S_{t+1}=S_t+g_tg_t^\top
\]
be the exact ambient curvature accumulator.  Let the rank-$r$ chart approximation be
$\widehat S_t=U_tC_tU_t^\top$, with $U_t^\top U_t=I_r$ and $C_t\succeq0$.
At step $t$, write
\[
  a_t=U_t^\top g_t,
  \quad
  u_t=U_ta_t,
  \quad
  r_t=g_t-u_t,
  \quad
  \beta_t=\frac{\lVert r_t\rVert_2^2}{\lVert g_t\rVert_2^2},
\]
with $\beta_t=0$ when $g_t=0$.  For a threshold
$\tau_{\mathrm{ref}}\in[0,1]$, update the chart by
\[
  \widehat S_{t+1}=
  \begin{cases}
    \widehat S_t+u_tu_t^\top,
      & \beta_t\le\tau_{\mathrm{ref}},\\[2mm]
    \Pi_r\!\left(\widehat S_t+g_tg_t^\top\right),
      & \beta_t>\tau_{\mathrm{ref}}.
  \end{cases}
\]
Let
\[
  \mathcal R=\{t:\beta_t>\tau_{\mathrm{ref}}\},
  \qquad
  K_t=\widehat S_t+g_tg_t^\top\quad(t\in\mathcal R),
\]
and let $\lambda_{r+1}(K_t)$ denote the discarded eigenvalue at refresh $t$.  Then,
for every horizon $T$,
\begin{align}
  \lVert S_T-\widehat S_T\rVert_2
  &\le \lVert S_0-\widehat S_0\rVert_2
  +\sum_{\substack{t<T\\t\notin\mathcal R}}
     \varphi(\beta_t)\lVert g_t\rVert_2^2
  +\sum_{\substack{t<T\\t\in\mathcal R}}
     \lambda_{r+1}(K_t)
  \label{eq:app-global-chart-exact}\\
  &\le \lVert S_0-\widehat S_0\rVert_2
  +\left(\sqrt{\tau_{\mathrm{ref}}}
        +\frac{\tau_{\mathrm{ref}}}{2}\right)
     \sum_{\substack{t<T\\t\notin\mathcal R}}
       \lVert g_t\rVert_2^2
  +\sum_{\substack{t<T\\t\in\mathcal R}}
     \lambda_{r+1}(K_t).
  \label{eq:app-global-chart-threshold}
\end{align}
The scalar residual-energy ledger obeys the sharper linear bound
\begin{equation}
  \sum_{\substack{t<T\\t\notin\mathcal R}}\lVert r_t\rVert_2^2
  \le
  \tau_{\mathrm{ref}}
  \sum_{t<T}\lVert g_t\rVert_2^2.
  \label{eq:app-residual-energy-linear}
\end{equation}
\end{theorem}

\begin{proof}
Set $D_t=S_t-\widehat S_t$.  On a non-refresh step,
\begin{align*}
  D_{t+1}
  &=S_t+g_tg_t^\top-\widehat S_t-u_tu_t^\top\\
  &=D_t+E(g_t,U_t).
\end{align*}
On a refresh step, define
$R_t=K_t-\Pi_r(K_t)$.  Then
\begin{align*}
  D_{t+1}
  &=S_t+g_tg_t^\top-\Pi_r(K_t)\\
  &=S_t-\widehat S_t+
    \widehat S_t+g_tg_t^\top-\Pi_r(K_t)\\
  &=D_t+R_t.
\end{align*}
Repeated substitution, the triangle inequality,
Lemma~\ref{lem:app-local-chart-error}, and
Lemma~\ref{lem:app-truncation-loss} give
\eqref{eq:app-global-chart-exact}.  If $t\notin\mathcal R$, then
$\beta_t\le\tau_{\mathrm{ref}}$.  From
\eqref{eq:app-phi-definition},
\[
  \varphi(\beta_t)
  =\frac{\beta_t+\sqrt{4\beta_t-3\beta_t^2}}{2}
  \le\frac{\beta_t+2\sqrt{\beta_t}}{2}
  \le\frac{\tau_{\mathrm{ref}}}{2}
      +\sqrt{\tau_{\mathrm{ref}}},
\]
which proves \eqref{eq:app-global-chart-threshold}.  Finally, each non-refresh step
satisfies
$\lVert r_t\rVert_2^2=\beta_t\lVert g_t\rVert_2^2
\le\tau_{\mathrm{ref}}\lVert g_t\rVert_2^2$; summing and extending the sum to all
$t<T$ proves \eqref{eq:app-residual-energy-linear}.
\end{proof}

Theorem~\ref{thm:app-chart-decomposition} cleanly separates the two chart losses:
rejected residual directions contribute the first sum, while rank-$r$ compression at
actual refreshes contributes the discarded-eigenvalue sum.  These losses would be
present even if the whitened core were recomputed from scratch after every step.  They
are therefore distinct from the roundoff drift controlled by $N$.

\subsection{Refresh count, cost envelope, and staircase sensitivity}
\label{app:refresh-cost}

First fix a realized score sequence $\beta_0,\ldots,\beta_{T-1}$.  This may be a
recorded trajectory used for a counterfactual threshold calculation, or the score
sequence within one run.  Define
\[
  \mathcal R(\tau)=\{t<T:\beta_t>\tau\},
  \qquad
  q(\tau)=\frac{|\mathcal R(\tau)|}{T},
  \qquad
  \overline\beta=\frac1T\sum_{t<T}\beta_t.
\]
Let the steady-state chart/core work be $c_2r^2$ per step and let the
\emph{additional} work incurred by a chart refresh be
\[
  A_{\mathrm{ref}}=c_d\,d\,r^2+c_3r^3,
\]
where the first term covers the ambient basis rotation and the second covers the small
core decomposition.

\begin{theorem}[Compute envelope]
\label{thm:app-compute-envelope}
For every $\tau>0$,
\begin{equation}
  q(\tau)\le\min\!\left\{1,\frac{\overline\beta}{\tau}\right\},
  \label{eq:app-markov-refresh}
\end{equation}
and the exact average cost over the horizon is
\begin{equation}
  c_2r^2+q(\tau)A_{\mathrm{ref}}.
  \label{eq:app-exact-average-cost}
\end{equation}
Consequently, a sufficient condition for the refresh overhead to be at most a fraction
$\theta>0$ of the steady-state cost is
\begin{equation}
  \tau
  \ge
  \frac{\overline\beta\,(c_d\,d+c_3r)}{\theta c_2}.
  \label{eq:app-safe-threshold}
\end{equation}
If the right-hand side exceeds one, the bound
\eqref{eq:app-markov-refresh} alone cannot certify the requested overhead.
\end{theorem}

\begin{proof}
For every $t\in\mathcal R(\tau)$, $\beta_t>\tau$.  Therefore
\[
  \tau|\mathcal R(\tau)|
  <\sum_{t\in\mathcal R(\tau)}\beta_t
  \le\sum_{t<T}\beta_t=T\overline\beta.
\]
Dividing by $T\tau$ proves \eqref{eq:app-markov-refresh}; the additional upper bound
$q(\tau)\le1$ is immediate.  There are $T$ steady-state steps and
$|\mathcal R(\tau)|$ refreshes, so division of the total work by $T$ gives
\eqref{eq:app-exact-average-cost}.  Using
$q(\tau)\le\overline\beta/\tau$, the sufficient overhead condition is
\[
  \frac{\overline\beta}{\tau}
  (c_d\,d\,r^2+c_3r^3)
  \le\theta c_2r^2.
\]
Canceling $r^2$ and rearranging gives \eqref{eq:app-safe-threshold}.
\end{proof}

In an adaptive sweep, changing $\tau_{\mathrm{ref}}$ changes the future
basis $U_t$ and therefore may change the future scores $\beta_t$.  The bound
\eqref{eq:app-markov-refresh} remains valid pointwise for each run when
$\overline\beta$ is computed from that run, but monotonicity across independently
rerun thresholds is not implied.  The next proposition is deliberately conditional on
a fixed score sequence.

\begin{proposition}[Conditional empirical staircase and its possible jump sizes]
\label{prop:app-staircase}
The function $q(\tau)$ is nonincreasing, right-continuous, and piecewise constant, with
jumps only at observed values of $\beta_t$.  If a value $b$ occurs with multiplicity
$m_b$, then the jump in $q$ at $b$ is $m_b/T$, and the corresponding jump in average
compute is $m_bA_{\mathrm{ref}}/T$.

The omitted residual-energy ledger
\[
  H(\tau)=\sum_{\substack{t<T\\\beta_t\le\tau}}\lVert r_t\rVert_2^2
\]
is nondecreasing, right-continuous, and piecewise constant.  Its jump at $b$ is
$\sum_{t:\beta_t=b}\lVert r_t\rVert_2^2$.  Thus there is no analytic singularity in
the threshold response, but a data set with many tied scores or highly concentrated
curvature energy can still produce a large empirical jump.
\end{proposition}

\begin{proof}
Both claims follow by writing the functions as finite sums of indicators:
\[
  q(\tau)=\frac1T\sum_{t<T}\mathbf 1\{\beta_t>\tau\},
  \qquad
  H(\tau)=\sum_{t<T}\lVert r_t\rVert_2^2\mathbf 1\{\beta_t\le\tau\}.
\]
Each summand changes only when $\tau$ crosses its associated value $\beta_t$.  The
strict inequality in the first indicator and the non-strict inequality in the second
make both sums right-continuous.  Summing all terms with the same value $b$ gives the
stated jump sizes.
\end{proof}

For a fixed score sequence, this staircase is the precise threshold response.  When
all scores are distinct, a compute jump changes the duty cycle by exactly $1/T$; ties
can combine several such jumps.  Across full adaptive reruns, the score sequence itself
is part of the dynamics, so the empirical sweep should be reported rather than assumed
to be monotone.

\subsection{Calibrating the threshold from a duty-cycle budget}
\label{app:refresh-quantile}

A raw threshold does not directly specify runtime because the distribution of
$\beta_t$ may change with the problem, rank, or training phase.  A refresh duty cycle is
more directly interpretable.  The following finite-window statement is exact and makes
all tie handling explicit.

\begin{proposition}[Exact finite-window duty cycle]
\label{prop:app-duty-cycle}
Consider a calibration window containing scores $\beta_1,\ldots,\beta_m$ and choose an
integer budget $B\in\{0,\ldots,m\}$.  Attach fixed, distinct tie-breaking numbers
$\xi_1,\ldots,\xi_m$ and order the pairs $(\beta_t,\xi_t)$ lexicographically, first by
larger $\beta_t$ and then by larger $\xi_t$.  Refresh exactly on the first $B$ pairs in
this order.  Then the realized duty cycle on the window is exactly
$\overline q=B/m$, and the average cost is exactly
\[
  c_2r^2+\overline q A_{\mathrm{ref}}.
\]
The rule is equivalent to an empirical quantile threshold together with a deterministic
tie rule at the threshold value.
\end{proposition}

\begin{proof}
The lexicographic ordering is strict because all tie breakers are distinct, so it
selects exactly $B$ indices.  Dividing by the window length gives duty cycle $B/m$.
The cost formula follows by counting $m$ steady-state steps and $B$ refreshes.  The
cases $B=0$ and $B=m$ are immediate.  For $0<B<m$, let $b$ be the $B$th ordered score.
Every score strictly larger than $b$ is selected, every score strictly smaller than
$b$ is rejected, and the tie breakers select the required number among scores equal to
$b$; this is precisely a quantile threshold with a tie rule.
\end{proof}

In an online implementation, this rule may be applied to a preceding calibration window
and the resulting threshold used on the next window.  Exact transfer to a future window
requires stability of both the score distribution and the chart dynamics.  Without such
an assumption, future scores could all fall on either side of the calibrated threshold,
so past observations alone cannot guarantee an exact future refresh count.  For a desired refresh-overhead fraction $\theta$, the duty-cycle budget itself
should satisfy
\[
  \overline q\le\frac{\theta c_2r^2}{A_{\mathrm{ref}}}
  =\frac{\theta c_2}{c_d\,d+c_3r}.
\]
This separates the systems budget, expressed by $\overline q$, from the data-dependent
conversion of that budget into a threshold.

\subsection{A local information budget for truncation}
\label{app:refresh-kl}

A second calibration expresses a local truncation in information units.  We first
derive the required Gaussian divergence formula so that the result is self-contained.

\begin{lemma}[Zero-mean Gaussian divergence in precision form]
\label{lem:app-gaussian-kl}
Let $P,Q\in\mathbb R^{m\times m}$ be symmetric positive definite precisions.  Then
\begin{equation}
  \operatorname{KL}\!\left(
  \mathcal N(0,P^{-1})\,\middle\|\,\mathcal N(0,Q^{-1})
  \right)
  =\frac12\left[
    \operatorname{tr}(QP^{-1})-m+\log\det P-\log\det Q
  \right].
  \label{eq:app-gaussian-kl-general}
\end{equation}
\end{lemma}

\begin{proof}
The density with precision $P$ is
\[
  p(x)=(2\pi)^{-m/2}(\det P)^{1/2}
  \exp\!\left(-\frac12x^\top Px\right),
\]
and similarly for $q(x)$ with precision $Q$.  Therefore
\[
  \log\frac{p(x)}{q(x)}
  =\frac12(\log\det P-\log\det Q)
   -\frac12x^\top(P-Q)x.
\]
For $x\sim\mathcal N(0,P^{-1})$,
$\mathbb E[xx^\top]=P^{-1}$ and hence
\[
  \mathbb E[x^\top(P-Q)x]
  =\operatorname{tr}((P-Q)P^{-1})
  =m-\operatorname{tr}(QP^{-1}).
\]
Taking the expectation of the log-density ratio gives
\eqref{eq:app-gaussian-kl-general}.
\end{proof}

\begin{theorem}[Exact local information cost of discarded whitened directions]
\label{thm:app-kl-truncation}
Suppose an exact and a truncated precision agree in all retained directions and, in
$k$ discarded orthonormal directions, have precision ratios $1+\lambda_i$ versus $1$,
where $\lambda_i>-1$.  Then
\begin{align}
  \operatorname{KL}(\text{truncated}\,\|\,\text{exact})
  &=\frac12\sum_{i=1}^k
    \left[\lambda_i-\log(1+\lambda_i)\right],
  \label{eq:app-kl-forward}\\
  \operatorname{KL}(\text{exact}\,\|\,\text{truncated})
  &=\frac12\sum_{i=1}^k
    \left[(1+\lambda_i)^{-1}-1+\log(1+\lambda_i)\right].
  \label{eq:app-kl-reverse}
\end{align}
For one small discarded direction,
\[
  \operatorname{KL}(\text{truncated}\,\|\,\text{exact})
  =\frac{\lambda^2}{4}+O(\lambda^3),
  \qquad
  \operatorname{KL}(\text{exact}\,\|\,\text{truncated})
  =\frac{\lambda^2}{4}+O(\lambda^3).
\]
If $\lambda\ge0$, the first orientation also satisfies
\begin{equation}
  \frac{\lambda^2}{4(1+\lambda)}
  \le
  \frac12[\lambda-\log(1+\lambda)]
  \le
  \frac{\lambda^2}{4}.
  \label{eq:app-kl-quadratic-bounds}
\end{equation}
\end{theorem}

\begin{proof}
Work in the common orthonormal eigenbasis.  Directions on which the precisions agree
contribute zero to \eqref{eq:app-gaussian-kl-general}.  In a discarded direction, the
truncated precision is $1$ and the exact precision is $1+\lambda_i$.  Substituting
$P=1$, $Q=1+\lambda_i$ into \eqref{eq:app-gaussian-kl-general} gives the summand in
\eqref{eq:app-kl-forward}.  Reversing $P$ and $Q$ gives the summand in
\eqref{eq:app-kl-reverse}.  Because the matrices are diagonal in this basis, the trace
and log-determinant contributions add over directions.

The Taylor expansions
\[
  \log(1+\lambda)
  =\lambda-\frac{\lambda^2}{2}+\frac{\lambda^3}{3}+O(\lambda^4),
  \qquad
  (1+\lambda)^{-1}
  =1-\lambda+\lambda^2-\lambda^3+O(\lambda^4)
\]
give the two quadratic expansions.  Finally, for $\lambda\ge0$,
\[
  \lambda-\log(1+\lambda)
  =\int_0^\lambda\frac{t}{1+t}\,dt.
\]
On $0\le t\le\lambda$,
$t/(1+\lambda)\le t/(1+t)\le t$.  Integrating and multiplying by $1/2$ proves
\eqref{eq:app-kl-quadratic-bounds}.
\end{proof}

At a refresh, the discarded whitened eigenvalues can therefore be converted into an
exact local divergence.  Summing these local values gives an additive
\emph{bookkeeping ledger}.  It should not be identified with the KL divergence between
the final global models unless additional composition assumptions are imposed; its
value is that every local truncation is measured in the same dimensionless unit.

\subsection{A free leverage and log-determinant certificate from the Givens cosines}
\label{app:refresh-certificate}

Use the Givens sign convention in which the $k$th active block of $Q_k$ is
\[
  \begin{bmatrix}c_k&-s_k\\s_k&c_k\end{bmatrix},
  \qquad c_k^2+s_k^2=1,
\]
and $Q=Q_1\cdots Q_r$ satisfies \eqref{eq:app-augmented-givens}.  The update chooses
$c_k>0$ because both Cholesky diagonals are positive.  Define
\[
  \eta=\prod_{k=1}^r c_k,
  \qquad
  \ell=z^\top G^{-1}z.
\]

\begin{lemma}[Free leverage from the cosine product]
\label{lem:app-free-leverage}
The cosine product satisfies
\begin{equation}
  \eta=\frac{\det L}{\det L^+},
  \qquad
  \eta^{-2}=1+\ell.
  \label{eq:app-eta-leverage}
\end{equation}
Furthermore, for $v_z=(L^+)^{-1}z$,
\begin{equation}
  \lVert v_z\rVert_2^2=\frac{\ell}{1+\ell}=1-\eta^2.
  \label{eq:app-vz-leverage}
\end{equation}
\end{lemma}

\begin{proof}
Before rotation $k$, earlier rotations have touched only columns
$1,\ldots,k-1$ and the final augmented column; they have not touched column $k$.
Thus the active diagonal entry is $L_{kk}$.  Rotation $k$ maps the active pair to
$[L^+_{kk},0]$, so
\[
  c_k=\frac{L_{kk}}{L^+_{kk}}.
\]
Multiplying over $k$ gives
$\eta=\det L/\det L^+$.

Let $y=L^{-1}z$.  Then $z=Ly$ and
\[
  G+zz^\top=L(I+yy^\top)L^\top.
\]
The matrix $I+yy^\top$ has eigenvalue $1+\lVert y\rVert_2^2$ in the direction $y$
and eigenvalue $1$ on $y^\perp$, so
\[
  \frac{\det(G+zz^\top)}{\det G}
  =\det(I+yy^\top)
  =1+\lVert y\rVert_2^2.
\]
Because
$\lVert y\rVert_2^2=z^\top L^{-\top}L^{-1}z=z^\top G^{-1}z=\ell$, and because
$\det G=(\det L)^2$ and
$\det(G+zz^\top)=(\det L^+)^2$, this ratio is also $\eta^{-2}$.  This proves
\eqref{eq:app-eta-leverage}.

To compute $z^\top(G+zz^\top)^{-1}z$ without invoking an inverse-update formula, set
$x=G^{-1}z$.  Since $z^\top x=\ell$,
\[
  (G+zz^\top)\frac{x}{1+\ell}
  =\frac{Gx+z(z^\top x)}{1+\ell}
  =\frac{z+\ell z}{1+\ell}
  =z.
\]
Hence $(G+zz^\top)^{-1}z=x/(1+\ell)$, and
\[
  \lVert v_z\rVert_2^2
  =z^\top(G+zz^\top)^{-1}z
  =\frac{\ell}{1+\ell}.
\]
Using $\eta^2=(1+\ell)^{-1}$ gives \eqref{eq:app-vz-leverage}.
\end{proof}

Thus the scalar increment
\[
  -2\log\eta=\log(1+\ell)
\]
is available from coefficients already produced by the Givens sweep.

\begin{theorem}[Exact log-determinant staleness ledger]
\label{thm:app-logdet-ledger}
Let $G_0=L_0L_0^\top$, and let positive arrivals
$z_0,\ldots,z_{j-1}$ produce
\[
  G_j=G_0+\sum_{s=0}^{j-1}z_sz_s^\top.
\]
Let $\eta_s$ be the cosine product for update $s$, computed relative to the current
metric, and define
\[
  Z_j=[\,z_0\ \cdots\ z_{j-1}\,],
  \qquad
  Y_j=L_0^{-1}Z_j,
  \qquad
  D_j=-2\sum_{s=0}^{j-1}\log\eta_s.
\]
Then
\begin{equation}
  D_j=\log\det(I+Y_jY_j^\top).
  \label{eq:app-D-exact}
\end{equation}
If
$\Lambda_j=\lVert Y_jY_j^\top\rVert_2$, then
\begin{equation}
  e^{D_j/r}-1\le\Lambda_j\le e^{D_j}-1.
  \label{eq:app-D-bracket}
\end{equation}
\end{theorem}

\begin{proof}
Lemma~\ref{lem:app-free-leverage} gives the exact one-step determinant ratio
\[
  \frac{\det G_{s+1}}{\det G_s}=\eta_s^{-2}.
\]
Multiplying these ratios telescopes:
\[
  \frac{\det G_j}{\det G_0}
  =\prod_{s=0}^{j-1}\eta_s^{-2}
  =e^{D_j}.
\]
On the other hand, $Z_j=L_0Y_j$, so
\[
  G_j
  =L_0L_0^\top+L_0Y_jY_j^\top L_0^\top
  =L_0(I+Y_jY_j^\top)L_0^\top.
\]
Taking determinants gives
\[
  \frac{\det G_j}{\det G_0}
  =\det(I+Y_jY_j^\top),
\]
which proves \eqref{eq:app-D-exact}.

Let $\mu_1\ge\cdots\ge\mu_r\ge0$ be the eigenvalues of
$Y_jY_j^\top$.  Then $\Lambda_j=\mu_1$ and
\[
  D_j=\sum_{i=1}^r\log(1+\mu_i).
\]
Because every term is nonnegative and no term exceeds
$\log(1+\mu_1)$,
\[
  \log(1+\mu_1)\le D_j\le r\log(1+\mu_1).
\]
Exponentiating and rearranging proves \eqref{eq:app-D-bracket}.
\end{proof}

The quantity $D_j$ exactly measures how stale the \emph{old} whitening factor $L_0$
would be after $j$ positive arrivals.  It is invariant under the simultaneous rescaling
$G_0\mapsto cG_0$ and $z_s\mapsto\sqrt{c}\,z_s$ for any $c>0$.  It is not, by itself, an upper bound on floating-point drift
of the transported method, and it does not replace the ambient residual score
$\beta_t$ used for chart enlargement.  Rather, it is a free, data-dependent certificate
for metric change and a principled alternative to a purely clock-based inverse-refresh
schedule.

\subsection{Lazy staleness versus transported numerical drift}
\label{app:refresh-staleness}

Below we show the distinction between a stale inverse and an incrementally transported state. 

\begin{proposition}[Exact lazy-whitening defect]
\label{prop:app-lazy-defect}
Under the notation of Theorem~\ref{thm:app-logdet-ledger}, let
$P_0=L_0^{-1}$ be held fixed for $j$ arrivals.  Then
\begin{equation}
  P_0G_jP_0^\top=I+Y_jY_j^\top,
  \qquad
  \lVert P_0G_jP_0^\top-I\rVert_2=\Lambda_j.
  \label{eq:app-lazy-exact}
\end{equation}
Moreover,
\begin{equation}
  \Lambda_j
  \ge \max_{0\le s<j}\lVert L_0^{-1}z_s\rVert_2^2,
  \qquad
  \Lambda_j
  \ge \frac1r\sum_{s=0}^{j-1}\lVert L_0^{-1}z_s\rVert_2^2.
  \label{eq:app-lazy-lower-bounds}
\end{equation}
In contrast, an exact updated factor $L_j$ satisfies
$L_j^{-1}G_jL_j^{-\top}=I$, while the transported operator has numerical error bounded
by the sum in \eqref{eq:app-drift-sum}.
\end{proposition}

\begin{proof}
From
$G_j=G_0+Z_jZ_j^\top$ and $P_0G_0P_0^\top=I$,
\[
  P_0G_jP_0^\top
  =I+(P_0Z_j)(P_0Z_j)^\top
  =I+Y_jY_j^\top,
\]
which proves \eqref{eq:app-lazy-exact}.  Since
$Y_jY_j^\top=\sum_s y_sy_s^\top$ with
$y_s=L_0^{-1}z_s$, its largest eigenvalue is at least
$y_s^\top(Y_jY_j^\top)y_s/\lVert y_s\rVert_2^2\ge\lVert y_s\rVert_2^2$ for every
nonzero $y_s$, proving the first lower bound.  Also,
\[
  \Lambda_j=\lambda_{\max}(Y_jY_j^\top)
  \ge\frac1r\operatorname{tr}(Y_jY_j^\top)
  =\frac1r\sum_s\lVert y_s\rVert_2^2,
\]
which proves the second.  The identity for $L_j$ follows directly from
$G_j=L_jL_j^\top$, and the transported-operator error statement is
Theorem~\ref{thm:app-drift}.
\end{proof}

Thus a lazy method accumulates an $O(1)$, data-dependent curvature defect, whereas the
transported method is exact in exact arithmetic and accumulates only its local numerical
defects.  A universal ratio between the two refresh periods cannot be asserted without
a model for the arrival sequence and the implementation constants; the exact quantities
to compare are $\Lambda_j$ and $\sum_s\delta_s$.

% ---------------------------------------------------------------
\subsection{Empirical sensitivity to the refresh threshold}
\label{app:refresh-tau-sweep}

We swept
$\tau\in\{0.01,0.02,0.05,0.1,0.2,0.5\}$ in natural-gradient training with the
$O(r^2)$ update and a rank-$r$ chart at $r\in\{256,1024\}$, with ten seeds per
configuration. We ensured that within a seed, all six thresholds share the model state and the
mini-batch order, so differences between thresholds come exclusively from $\tau$.

These runs use UCI Protein with a fixed 80/20 train/test
split (split seed 42) and normalization fitted on the training partition, and
train an FP32 MLP $9\to512\to512\to128\to1$ whose first layer alone is
preconditioned, for ten epochs with batch size 256, learning rate 0.1, damping
1.0, momentum 0.9, an exact reset every 50 steps, and ten CPU threads. We followed the architecture of Setup~B
(Section~\ref{sec:ng-scaling}), but, as it was a later run, it does not reproduce Setup~B's absolute test MSE, so the MSE values in
Table~\ref{tab:tau-sweep} support comparisons across thresholds. In particular, these results are not directly
comparable with Table~\ref{tab:ng-scale}. Table~\ref{tab:tau-sweep} reports the refresh fraction (which does not depend on hardware) and the final test MSE.

\begin{table}[h]
  \centering
  \caption{Refresh-threshold sweep for the $O(r^2)$ update in natural-gradient
  training, ten seeds per configuration. The refresh fraction is the fraction of
  steps that trigger a chart refresh. Runs use UCI Protein; entries are means
  $\pm$ sample standard deviations over seeds.}
  \label{tab:tau-sweep}
  \smallskip
  \begin{tabular}{rrcc}
    \toprule
    $r$ & $\tau$ & Refresh fraction & Final test MSE \\
    \midrule
    256  & 0.01 & $0.6414 \pm 0.0215$ & $0.5549 \pm 0.0118$ \\
    256  & 0.02 & $0.4606 \pm 0.0249$ & $0.5558 \pm 0.0102$ \\
    256  & 0.05 & $0.2608 \pm 0.0188$ & $0.5561 \pm 0.0153$ \\
    256  & 0.10 & $0.1549 \pm 0.0092$ & $0.5603 \pm 0.0118$ \\
    256  & 0.20 & $0.0893 \pm 0.0076$ & $0.5614 \pm 0.0166$ \\
    256  & 0.50 & $0.0254 \pm 0.0027$ & $0.5703 \pm 0.0125$ \\
    \midrule
    1024 & 0.01 & $0.4329 \pm 0.0182$ & $0.5531 \pm 0.0091$ \\
    1024 & 0.02 & $0.3324 \pm 0.0153$ & $0.5514 \pm 0.0088$ \\
    1024 & 0.05 & $0.2152 \pm 0.0084$ & $0.5535 \pm 0.0109$ \\
    1024 & 0.10 & $0.1371 \pm 0.0063$ & $0.5562 \pm 0.0136$ \\
    1024 & 0.20 & $0.0739 \pm 0.0069$ & $0.5574 \pm 0.0132$ \\
    1024 & 0.50 & $0.0195 \pm 0.0028$ & $0.5644 \pm 0.0147$ \\
    \bottomrule
  \end{tabular}
\end{table}

As $\tau$ increases the chart refreshes less often, while the final test MSE
changes little until $\tau=0.5$. Raising $\tau$ from $0.1$ to $0.5$ increases the
MSE by $0.0101$ at $r=256$ (95\% interval $[0.0033, 0.0169]$), which is
significant, and by $0.0082$ at $r=1024$ (95\% interval $[-0.0005, 0.0170]$),
which is not. Both are paired two-sided Student-$t$ intervals over
the ten seeds. The range $\tau\in[0.05,0.1]$ refreshes on 13.7\%--26.1\% of
steps, against 33.2\%--64.1\% for $\tau\in[0.01,0.02]$, and stays below the
threshold at which accuracy degrades. Because the refresh fraction is hardware
independent, this range transfers across machines, and the wall-clock optimum
within it can be tuned on each machine.
\section{Additional Experiments}
\label{app:additional-experiments}

\subsection{Dense-output crossover against one-sided propagation}
\label{app:crossover}

For $M=BC^\top$ with $B,C\in\mathbb R^{r\times p}$, we apply a metric-only edit $G^+=G+zz^\top$ and require the dense output $(L^+,A_w^+)$. The transported method begins from stored $(L,A_w)$. Drag propagates stored $V_B=L^{-1}B$ and $V_C=L^{-1}C$ with the factor, then materializes $V_B^+V_C^{+\top}$. Fresh recomputes the Cholesky factor and both thin solves before the same materialization. Initial conversion and allocation are excluded; all three paths return the same dense output.

The experiment uses FP64 on one physical Intel Xeon Platinum 8480C thread, ten independent seeds (76001--76010), five warmups and 30 timed calls per method per cell. A balanced cyclic order includes the three reported paths and three ablations. State restoration and caller-owned workspaces are outside timing. Table~\ref{tab:crossover} reports selected widths from the tested range; times are means of seed-level medians, and ratios are means of paired seed-level ratios with two-sided Student-$t_9$ 95\% intervals.

\begin{table}[htbp]
\centering\small
\caption{Dense-output crossover. Ratios are alternative/transported, so values above one favor the double-sided update. Update time is in milliseconds.}
\label{tab:crossover}
\begin{tabular}{@{}rrrcc@{}}
\toprule
$r$ & $p$ & Update (ms) & Drag+materialize [95\% CI] & Fresh+materialize [95\% CI] \\
\midrule
256 & 1 & 0.2287 & 0.403 [0.400, 0.406] & 2.580 [2.534, 2.627] \\
256 & 32 & 0.2340 & 0.558 [0.553, 0.563] & 2.974 [2.942, 3.006] \\
256 & 64 & 0.2330 & 0.779 [0.775, 0.783] & 3.470 [3.453, 3.487] \\
256 & 128 & 0.2305 & 1.197 [1.183, 1.211] & 4.421 [4.372, 4.470] \\
256 & 256 & 0.2285 & 2.089 [2.068, 2.111] & 6.709 [6.643, 6.774] \\
\midrule
1024 & 1 & 3.8538 & 0.736 [0.736, 0.737] & 6.527 [6.519, 6.536] \\
1024 & 32 & 3.8526 & 0.958 [0.957, 0.958] & 6.976 [6.966, 6.985] \\
1024 & 64 & 3.8489 & 1.148 [1.146, 1.150] & 7.367 [7.360, 7.374] \\
1024 & 128 & 3.8501 & 1.271 [1.093, 1.450] & 7.322 [6.704, 7.940] \\
1024 & 256 & 3.8510 & 2.233 [2.231, 2.234] & 9.983 [9.968, 9.998] \\
\bottomrule
\end{tabular}
\end{table}

Every seed has the same first tested crossover against Drag+materialize: $p=128$ at $r=256$, bracketed by $(64,128]$, and $p=64$ at $r=1024$, bracketed by $(32,64]$. Fresh+materialize is slower from the first tested width $p=1$. The widest interval, at $(r,p)=(1024,128)$, reflects bimodality in the BLAS timings. Across all 200 seed--rank--width cells and six paths, the maximum relative discrepancy from fresh FP64 reference is $1.11\times10^{-15}$.

If a consumer retains thin factors without forming $A_w$, Drag is faster throughout the tested ladder, up to $p=2r$; this is a different output contract. The dense update costs $O(r^2)$ independently of $p$, whereas materialization adds $O(r^2p)$ to one-sided propagation. The observed width brackets depend on hardware and implementation, and do not measure the initial cost of constructing either maintained representation.
% Evidence: e3-drag-fair-confirm-v1/result.json and audit_summary.json; source 23632e9c.

\subsection{Matched-rank test-MSE equivalence}
\label{app:tost}

We assess test-MSE equivalence using two one-sided tests (TOST) at fixed $r=1024$. Both methods use the same number of natural-gradient training epochs, FP32 arithmetic, ten CPU threads, and 20 paired seeds. The experiment follows the training protocol of Appendix~\ref{app:refresh-tau-sweep} with $\tau=0.1$, on UCI Protein with a preregistered 80/20 development/test split. Features are min--max scaled and targets standardized using statistics fitted on the development partition; test MSE is therefore measured in units of the training-target variance.

\begin{table}[h]
  \centering
  \caption{Matched-rank test MSE of the $O(r^2)$ update and full $O(r^3)$
  refactorization at $r=1024$ (FP32, ten CPU threads, 20 paired seeds; mean
  $\pm$ sample standard deviation).}
  \label{tab:tost}
  \smallskip
  \begin{tabular}{lc}
    \toprule
    Quantity & Test MSE \\
    \midrule
    Ours & $0.5415 \pm 0.0152$ \\
    Refact & $0.5430 \pm 0.0142$ \\
    Difference (ours $-$ Refact) & $-0.0015 \pm 0.0115$ \\
    \bottomrule
  \end{tabular}
\end{table}

The 90\% confidence interval of the paired difference is $[-0.0060, 0.0029]$,
which lies inside $[-0.01, 0.01]$, so the test MSEs of the two methods are
equivalent within the prespecified margin at $r=1024$.
% TODO Person B/C: reconcile the across-rank MSE results in Table~\ref{tab:ng-scale} with the original run configuration and raw outputs. The matched-rank TOST uses a separate protocol; do not use it to substantiate the across-rank trend.

\subsection{Large-rank B200 protocol and results}
\label{app:b200}

\paragraph{Data and maintained state.}
We use scenario 4 (\texttt{torus\_MBH\_10}) of The Well's post-neutron-star-merger dataset~\citep{ohana2024well}. Twelve physical channels are standardized using snapshots 0--63, transformed by an orthonormal three-dimensional DCT-II, and interleaved in frequency order. Rank $r$ uses the first $r$ entries of the same FP32 trace, scaled to unit mean squared norm on the 64 calibration snapshots. Adjacent snapshots supply $z$ and $w$, so the cross-moment is generally asymmetric. The common starting state is $G_0=I+\sum_{t=0}^{63}z_tz_t^\top$ and $M_0=\sum_{t=0}^{63}z_tw_t^\top$. The incremental path maintains $L^{-1}$ and $A_w$; the fresh path computes a Cholesky factor and re-whitens the updated $M$.

\paragraph{Timing.}
Ten predeclared transitions, with indices $80,91,102,113,124,135,146,157,168,179$, are each evaluated independently from the restored common starting state. Transition 64 is used for warmup. Both timed paths include $G\leftarrow G+zz^\top$ and $M\leftarrow M+zw^\top$. Feature loading, transfers, initial state construction, restoration, and correctness checks are excluded. CUDA events measure device time; method order alternates between transitions. We take a median over repeated calls within each transition, then report medians across transitions; speedups are medians of paired transition ratios and need not equal ratios of the displayed time medians.

The experiment uses one NVIDIA B200, Python 3.12.3, PyTorch 2.8.0+cu128, Triton 3.4.0, CUDA 12.8, driver 595.91.07, and source revision \texttt{c24a9d2}. It uses 64-bit addressing for large layouts. Table~\ref{tab:b200-timing} reports the tiled asymmetric implementation.

\begin{table}[htbp]
\centering\small
\caption{B200 measurements on The Well in FP32. Ten transitions per rank; $n$ is timed calls per method per transition. Times are milliseconds.}
\label{tab:b200-timing}
\begin{tabular}{@{}rrrrr@{}}
\toprule
$r$ & $n$ & Tiled update & Fresh & Paired speedup \\
\midrule
2,048 & 10 & 0.752 & 2.050 & $2.73\times$ \\
4,096 & 10 & 1.569 & 6.700 & $4.27\times$ \\
8,192 & 10 & 5.076 & 32.316 & $6.37\times$ \\
16,384 & 5 & 11.932 & 197.695 & $16.57\times$ \\
32,768 & 5 & 31.068 & 1,377.211 & $44.33\times$ \\
49,152 & 3 & 57.310 & 4,439.225 & $77.46\times$ \\
65,536 & 3 & 90.597 & 10,273.646 & $113.40\times$ \\
\bottomrule
\end{tabular}
\end{table}
At $r=65{,}536$, transition ratios range from $113.36\times$ to $113.42\times$; this range is not a confidence interval over independent datasets. The separately measured in-place asymmetric implementation reaches $80.04\times$ at that rank (128.352 versus 10,273.943\,ms).

\paragraph{Correctness and conditioning.}
Full dense factor/operator comparisons are performed through $r=32{,}768$. All ranks additionally use the same 16 normalized Rademacher probe vectors (seed 29421) for factor identities, operator identities, and cross-method actions. Above $r=32{,}768$, validation uses these probes and full-state finiteness checks. The spectrum of the small calibration Gram matrix gives $\kappa_2(G)$ exactly for the constructed ridge-plus-low-rank metric. Table~\ref{tab:b200-correctness} summarizes the tiled implementation. All checks pass the $10^{-3}$ threshold; the largest recorded diagnostic is $1.12\times10^{-4}$. Conditioning stress tests are reported separately in Appendix~\ref{app:stability:guards}.

\begin{table}[htbp]
\centering\small
\caption{Well correctness: extrema over the ten transitions. Cross-$A_w$ is the maximum relative error of a probed incremental-versus-fresh operator action. The last column is the maximum factor/operator identity diagnostic over both methods and all probes.}
\label{tab:b200-correctness}
\begin{tabular}{@{}rrcc@{}}
\toprule
$r$ & $\kappa_2(G)$ range & Cross-$A_w$ & Largest diagnostic \\
\midrule
2,048 & 57.69--57.99 & $4.17\times10^{-5}$ & $5.30\times10^{-5}$ \\
4,096 & 56.45--56.75 & $4.59\times10^{-5}$ & $6.50\times10^{-5}$ \\
8,192 & 55.12--55.41 & $3.62\times10^{-5}$ & $6.14\times10^{-5}$ \\
16,384 & 53.73--54.02 & $3.10\times10^{-5}$ & $7.81\times10^{-5}$ \\
32,768 & 52.36--52.64 & $2.98\times10^{-5}$ & $9.71\times10^{-5}$ \\
49,152 & 51.57--51.84 & $3.04\times10^{-5}$ & $1.08\times10^{-4}$ \\
65,536 & 51.01--51.28 & $2.82\times10^{-5}$ & $1.12\times10^{-4}$ \\
\bottomrule
\end{tabular}
\end{table}

\paragraph{Separate symmetric synthetic benchmark.}
With $G=rI$, $M=I$, and $w=z$ (seed 0), the packed symmetric implementation at $r=65{,}536$ takes 43.559\,ms, versus 10,439.062\,ms for fresh Cholesky plus two triangular solves, a ratio of medians of $239.65\times$. Both paths include their $G,M$ edits; preparation is excluded. Timings use three repetitions after two warmups at source revision \texttt{b07b0e2}. Separate implementation validation comprises 73 passing tests and 22 passing snapshot comparisons on the tested configurations.
% Provenance: the validation suite includes the large-rank overflow regression. These timings supersede the older packed-factor measurements affected by 32-bit address overflow; timing and validation records are separate artifacts.

\paragraph{Operator-phase profiling.}
A separate CUDA profile on synthetic input at $r=65{,}536$ measures the operator phases with 64-bit addressing. Padding a 64-float shared-memory stride to 65 reduces descriptor and apply time (Table~\ref{tab:b200-phases}), consistent with removing bank conflicts. The reported timings cover the operator phases only.
% Provenance: this profile is independent of the packed-factor overflow and uses a different synthetic input from the Well experiment. It is not a decomposition of Table~\ref{tab:b200-timing} or an end-to-end before/after measurement.

\begin{table}[htbp]
\centering\small
\caption{Operator-only phase profile on synthetic input in milliseconds; shared-memory stride 64 versus 65. The total reduction is $2.03\times$.}
\label{tab:b200-phases}
\begin{tabular}{@{}lrr@{}}
\toprule
Phase & Stride 64 & Stride 65 \\
\midrule
Descriptor & 9.768 & 4.056 \\
North scan & 0.488 & 0.488 \\
West scan & 4.164 & 4.164 \\
Apply & 18.142 & 7.309 \\
Total & 32.562 & 16.017 \\
\bottomrule
\end{tabular}
\end{table}
% Evidence: results/reproduced/b200-20261010, protocol blackhole_s4_ladder_v1.
% Well source c24a9d2; symmetric source b07b0e2. Do not substitute the older 20-repetition claim.

\subsection{Direct compact positive \texorpdfstring{rank-$k$}{rank-k} CPU benchmark}
\label{app:rankk-cpu}

We compare the direct compact recurrence of Appendix~\ref{app:rankk} with fresh factorization and full re-whitening for $G^+=G+ZZ^\top$, $M^+=M+ZW^\top$, at $r\in\{256,1024\}$ and $k\in\{1,2,4,8,16,32\}$. All paths return the same dense $(L^+,A_w^+)$, although the incremental path begins from maintained $(L,A_w)$ and Fresh begins from $(G,M)$. Compact includes both triangular solves, the correction, parameter construction, factor update, and both operator applications. Fresh includes the $G,M$ edits, Cholesky, and re-whitening. Two dense reusable buffers and state preparation are allocated outside timing.

The FP64 benchmark uses one physical CPU thread, ten independent seeds (88001--88010), two warmups, and 30 timed calls per method. All six permutations of Compact, Fresh, and a sequential rank-1 ablation occur five times per cell. Table~\ref{tab:rankk-cpu} reports means and sample standard deviations of the ten seed medians. Speedups are means of paired Fresh/Compact seed-level ratios with two-sided Student-$t_9$ 95\% intervals. Repeated calls within a seed are not independent statistical replicates.

\begin{table}[htbp]
\centering\small
\caption{Positive rank-$k$ CPU benchmark. Times in milliseconds are mean $\pm$ sample SD over ten seed medians; speedup is paired Fresh/Compact mean [95\% CI].}
\label{tab:rankk-cpu}
\begin{tabular}{@{}rrccc@{}}
\toprule
$r$ & $k$ & Compact (ms) & Fresh (ms) & Speedup [95\% CI] \\
\midrule
256 & 1 & $0.414\pm0.008$ & $1.180\pm0.019$ & 2.853 [2.825, 2.881] \\
256 & 2 & $0.473\pm0.004$ & $1.180\pm0.019$ & 2.495 [2.463, 2.527] \\
256 & 4 & $0.520\pm0.003$ & $1.183\pm0.022$ & 2.275 [2.246, 2.304] \\
256 & 8 & $0.638\pm0.045$ & $1.210\pm0.075$ & 1.897 [1.879, 1.916] \\
256 & 16 & $0.779\pm0.091$ & $1.223\pm0.124$ & 1.573 [1.556, 1.590] \\
256 & 32 & $1.149\pm0.017$ & $1.247\pm0.020$ & 1.085 [1.075, 1.094] \\
\midrule
1024 & 1 & $7.007\pm0.208$ & $58.974\pm2.296$ & 8.416 [8.282, 8.551] \\
1024 & 2 & $7.974\pm0.209$ & $57.023\pm2.235$ & 7.150 [7.052, 7.247] \\
1024 & 4 & $8.844\pm0.231$ & $58.472\pm2.223$ & 6.615 [6.400, 6.830] \\
1024 & 8 & $10.286\pm0.233$ & $57.337\pm2.761$ & 5.572 [5.447, 5.698] \\
1024 & 16 & $12.973\pm0.233$ & $56.936\pm1.760$ & 4.389 [4.309, 4.469] \\
1024 & 32 & $18.326\pm0.139$ & $57.213\pm1.909$ & 3.122 [3.061, 3.182] \\
\bottomrule
\end{tabular}
\end{table}

Every tested cell favors Compact and every paired interval lies above one. The smallest margin is $1.085\times$ at $(r,k)=(256,32)$. Across 120 seed--cell results, the maximum relative errors are $6.87\times10^{-16}$ for $A_w$ and $1.71\times10^{-16}$ for $L$. These results cover well-conditioned synthetic positive updates with $k\leq32$ in FP64 on one CPU thread.
% Provenance: this direct compact benchmark supersedes the sequential rank-1-call prototype and its earlier crossover claims. Signed updates, CUDA rank-k benchmarks, and k>32 are outside this experiment.
% Evidence: e6-compact-direct-confirm-v2/summary.json and audit_summary.json; source b111469b.

\subsection{Additional hardware: AMD portability}
\label{app:hardware}

An asymmetric FP32 Triton implementation was evaluated on an AMD Radeon Pro V520 (Navi 12, \texttt{gfx1011}, 7.84\,GiB device memory). The recorded environment uses Ubuntu 26.04, ROCm 7.1, PyTorch 2.6.0+rocm6.2.4, and Triton 3.2.0. The port maintains $L^{-1}$ and $A_w$ and uses two-right-hand-side matrix--vector products, prefix coefficients, tile descriptors, boundary scans, and tile-local application with 64-bit indexing.

At $r=28{,}672$, the recorded median update time is 624.674\,ms over five repetitions. Timing uses a host monotonic clock with GPU synchronization. Small-rank one-step checks at $r=129,257,1025$ report operator errors below $8\times10^{-8}$, and a 100-update trajectory at $r=129$ reaches $1.05\times10^{-6}$.

The large-rank measurement assesses portability and per-update latency on the AMD device.
% TODO Person B: obtain a compatible fresh-refactorization GPU baseline and a full dense correctness comparison at r=28672 before reporting comparative speedups. The recorded PyTorch/rocBLAS baseline failed with an unsupported-device kernel error on gfx1011; no CPU fallback was used. GPU events returned zero, so timings use a synchronized host clock. Two dense FP32 states exceed device memory at r=32768; that rank was not tested.
% TODO Person B: recover original report.md, aggregate.json/csv, environment.json, correctness.json, and source hashes from amd_triton/final_20260727T054333Z before submission.
% TODO Person B: Intel GPU device, source, and wall-clock evidence remain unavailable; no Intel GPU result is asserted here.

%%%%%%%%%%%%%%%%%%%%%%%%%%%%%%%%%%%%%%%%%%%%%%%%%%%%%%%%%%%%

%\newpage
%\input{checklist.tex}

\end{document}